\pdfoutput=1
\documentclass{article}

\makeatletter\disable@package@load{algorithmic}{}\makeatother

\usepackage{microtype}
\usepackage{hyperref}

\let\origaddcontentsline\addcontentsline

\newif\ifarxiv
\arxivtrue
\ifarxiv
  \usepackage[preprint]{icml2027}
\else
  \usepackage{icml2027}
\fi

\usepackage{amsmath,amsfonts,bm}

\def\eqref#1{equation~\ref{#1}}
\def\1{\bm{1}}

\newcommand{\test}{\mathcal{D_{\mathrm{test}}}}

\DeclareMathAlphabet{\mathsfit}{\encodingdefault}{\sfdefault}{m}{sl}
\SetMathAlphabet{\mathsfit}{bold}{\encodingdefault}{\sfdefault}{bx}{n}

\newcommand{\corpus}{\mathcal{D}}
\newcommand{\bench}{\mathcal{B}}
\newcommand{\metrics}{\mathcal{M}}
\newcommand{\port}{\mathcal{P}}
\newcommand{\hist}{\mathcal{H}}
\newcommand{\repA}{R^{\mathrm{A}}}
\newcommand{\repS}{R^{\mathrm{S}}}
\newcommand{\rmax}{r_{\max}}
\newcommand{\val}{\mathrm{val}}
\renewcommand{\test}{\mathrm{test}}
\newcommand{\ens}{\mathrm{ens}}

\newcommand{\FT}{\mathrm{FT}}

\newcommand{\gen}{f_{\theta}}
\newcommand{\spec}[1]{f_{\theta_{#1}}}
\newcommand{\conf}[1]{c_{#1}}
\newcommand{\hport}[1]{P^{\mathrm{h}}_{\mathrm{#1}}}
\newcommand{\refport}{P_{\mathrm{ref}}}
\newcommand{\best}{P^{\star}}
\newcommand{\wbar}{\bar{w}}
\newcommand{\route}{\boldsymbol{W}}
\newcommand{\skill}[3]{S_{#1}\big(#2 \,\big|\, #3\big)}
\newcommand{\ovs}{\Omega_{\mathrm{specialist}}}
\newcommand{\ovd}{\Omega_{\mathrm{dataset}}}
\newcommand{\ovt}{\Omega_{\mathrm{task}}}
\newcommand{\mker}{\kappa}
\newcommand{\mass}{v}
\newcommand{\series}{\boldsymbol{Y}}

\newcommand{\fc}{\hat{\boldsymbol{Y}}}
\newcommand{\sset}{\mathcal{S}}

\newcommand{\appendixcover}{%
  \clearpage
  \let\addcontentsline\origaddcontentsline
  \setcounter{tocdepth}{2}%
  \begingroup
    \renewcommand{\contentsname}{Appendix Contents}%
    \tableofcontents
  \endgroup
  \clearpage
}
\usepackage{url}
\usepackage{graphicx}
\usepackage{booktabs,multirow,longtable,array,float}
\usepackage{placeins}
\usepackage{algorithm}
\usepackage{algpseudocode}
\usepackage[most]{tcolorbox}
\usepackage{tabularx}
\usepackage{enumitem}
\definecolor{analystcol}{HTML}{1F77B4}
\definecolor{strategistcol}{HTML}{9467BD}
\definecolor{colC4M}{HTML}{1F77B4}\definecolor{colBolt}{HTML}{FF7F0E}\definecolor{colC2S}{HTML}{2CA02C}
\tcbset{scaffoldstyle/.style={enhanced, breakable, arc=1.5pt, left=5pt, right=5pt, top=2pt, bottom=2pt,
    fonttitle=\small\bfseries, fontupper=\fontsize{8}{9}\selectfont,
    before upper={\setlength{\parskip}{2pt}\setlength{\parindent}{0pt}}},
  prompt/.style={scaffoldstyle, boxrule=0.6pt, colframe=#1, colback=#1!6!white,
    colbacktitle=#1, coltitle=white},
  report/.style={scaffoldstyle, boxrule=0.6pt, colframe=#1, colback=white,
    colbacktitle=#1!15!white, coltitle=#1!70!black, titlerule=0.4pt, titlerule style={#1}}}

\newcommand{\boxtt}[1]{{\fontsize{7}{9}\selectfont\ttfamily #1}}
\newcommand{\boxtag}[1]{\hfill{\normalfont\footnotesize\scshape #1}}
\newtcolorbox[auto counter, number within=section]{scaffoldbox}[2][]{title={Box~\thetcbcounter: #2}, #1}
\newcommand{\boxheading}[1]{\par\vspace{3pt}\noindent\textbf{#1}\par\vspace{1pt}}
\newcommand{\boxsubheading}[1]{\par\vspace{2pt}\noindent\textit{#1}\par\vspace{1pt}}
\newcommand{\elision}{\par\noindent\textcolor{black!50}{[\ldots]}\par}
\newcommand{\elin}{\textcolor{black!50}{[\ldots]}}
\lstdefinestyle{cmdstyle}{basicstyle=\scriptsize\ttfamily, breaklines=true, breakatwhitespace=true,
    columns=fullflexible, keepspaces=true, frame=none, xleftmargin=0pt, aboveskip=2pt, belowskip=2pt}

\icmltitlerunning{Auto-Chroma: Automating the Design of Test-Time Time-Series Model Portfolios}

\begin{document}

\twocolumn[
  \icmltitle{Auto-Chroma: Automating the Design of Test-Time Time-Series Model Portfolios with Memory-Augmented LLM Agents}

  \icmlsetsymbol{intern}{$\dagger$}

  \begin{icmlauthorlist}
    \icmlauthor{Quang Truong}{msu,intern}
    \icmlauthor{Jiliang Tang}{msu}
    \icmlauthor{Liang Wu}{nokia}
  \end{icmlauthorlist}

  \icmlaffiliation{msu}{Department of Computer Science and Engineering, Michigan State University, East Lansing, MI, USA}
  \icmlaffiliation{nokia}{Nokia, Sunnyvale, CA, USA}

  \icmlcorrespondingauthor{Quang Truong}{truongc4@msu.edu}

  \icmlkeywords{Time Series Forecasting, Foundation Models, LLM Agents}

  \vskip 0.3in
]

\printAffiliationsAndNotice{\textsuperscript{$\dagger$}Work conducted during an internship at Nokia. }

\begin{abstract}
Time series foundation models (TSFMs) deliver strong zero-shot forecasts, but their size makes inference costly at scale. Chroma instead builds a portfolio of small specialists post-trained on data subsets, matching models orders of magnitude larger with only a few active at inference. However, the portfolio is designed heuristically by partitioning the data once by sampling frequency or domain. We present \textbf{Auto-Chroma}, an agentic framework that casts portfolio design as search over specialist configurations, with memory-augmented large language model (LLM) agents diagnosing evaluated portfolios and proposing new ones from search history. Under the same budget, Auto-Chroma outperforms both heuristics on validation, leads greedy and evolutionary search, and surpasses random search in a fraction of the rounds while post-training far fewer specialists. On \texttt{CB-II} and \texttt{fev-bench-mini} across three univariate and multivariate generalists (4M--28M), its portfolios achieve modest test gains over the frequency heuristic in five of six settings and remain competitive with large TSFMs. Evaluating all search candidates further shows that validation gains carry over reliably on tasks with many forecasts. On smaller tasks, this analysis clarifies how fitting ensemble weights and searching on the same validation split inflates scores and offers practical guidance for model selection.
\end{abstract}

\section{Introduction}

\begin{figure*}[t]
    \centering
    \includegraphics[width=5.5in]{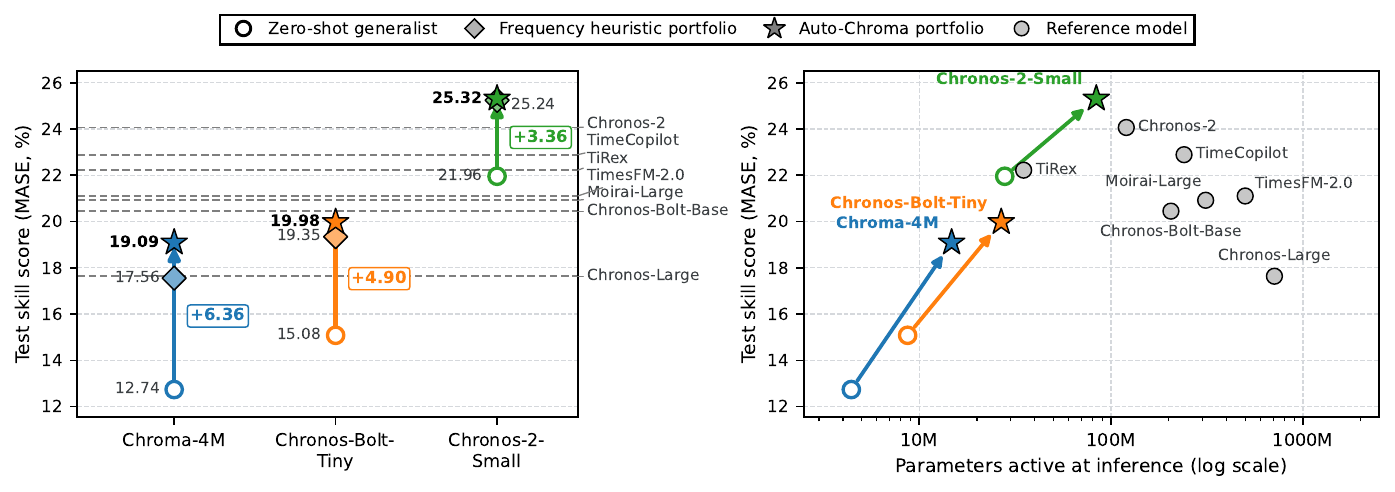}
    \caption{Auto-Chroma on \texttt{CB-II}. Colors mark the forecasting model: \textcolor{colC4M}{Chroma-4M}, \textcolor{colBolt}{Chronos-Bolt-Tiny}, and \textcolor{colC2S}{Chronos-2-Small}. Left: Test skill score (MASE, \%, vs.\ Seasonal Naive) per model: zero-shot generalist, frequency heuristic portfolio, and Auto-Chroma portfolio; boxed numbers give the gain over zero-shot, and dashed lines mark reference models. Right: Test skill score vs.\ parameters active at inference (log scale).}
    \label{fig:hook}
\end{figure*}

Pretrained time series models have become a practical tool for forecasting at scale: a single model produces zero-shot forecasts for thousands of heterogeneous series, as in business and IT observability \citep{palaskar_automixer_2024, woo_pushing_2023}. This success has motivated scaling-law studies that report zero-shot accuracy improving with parameters, data, and compute \citep{yao_towards_2025, edwards2025scalinglawslargetimeseriesmodels, shi2024scaling}. The field has largely answered this evidence with a rapid succession of time series foundation models (TSFMs): one general model for all series \citep{ansari_chronos_2024, das_decoder-only_2024, woo_unified_2024, auer_tirex_2025, ansari_chronos-2_2025, khwaja2026toto20timeseries}.

However, a growing body of evidence indicates that a TSFM uses only part of its capacity. Leading TSFMs leave up to half of their parameters inactive on a downstream task, and the active subnetwork varies across datasets \citep{zhao_less_2025}. A further share of heads and layers is redundant regardless of dataset \citep{bao_universal_2026}, and the low-rank structure of time series embeddings makes attention layers compressible while maintaining full accuracy at a fraction of the memory \citep{yu2026understanding}. A TSFM therefore pays for capacity that the series at hand does not use.

Chroma \citep{kayaalp2026testtime} turns this observation into a design principle. Instead of one large \emph{generalist} TSFM, it builds a \emph{portfolio} of small \emph{specialists}, each post-trained from a smaller generalist on a subset of the post-training corpus. During inference, greedy ensemble selection on validation windows activates only a few specialists per task, matching or surpassing TSFMs orders of magnitude larger at a fraction of the cost.

This raises a natural question: \textbf{how should the portfolio be designed?} \citet{kayaalp2026testtime} partition the corpus by a dataset-level heuristic, such as domain or sampling frequency. This design has two limitations. First, the heuristic restricts the design space because one specialist per frequency or domain fixes both the number of specialists and the grouping of datasets, so no specialist can combine datasets across groups. Second, it never evaluates the contribution of a dataset, so a dataset that matches the rule can still degrade its specialist, and adding data to the corpus does not necessarily improve the portfolio. Designing the portfolio from evaluation feedback is therefore preferable, yet the search space is combinatorial because any subset of the corpus can define a specialist and any set of specialists a portfolio. LLM-free search strategies such as random, greedy, or evolutionary search are limited in this space because they use at most the score of each candidate portfolio, so they either explore blindly or refine only locally.

In this work, we present \textbf{Auto-Chroma}, which addresses these limitations by treating the partition of the post-training corpus as a search problem and handing the search to large language model (LLM) agents. LLMs can read the per-task results and training logs of each candidate and reason about which datasets a specialist needs. As Figure~\ref{fig:workflow} illustrates, in each round an \emph{analyst} agent diagnoses the latest portfolio against past ones, and a \emph{strategist} agent proposes the next portfolio with its rationale and per-task predictions. A persistent database keeps every portfolio, score, and report, so each proposal is a hypothesis checked against all past outcomes rather than a guess from a fixed prompt. Auto-Chroma is compatible with univariate and multivariate data and, in principle, with any generalist and any LLM. More specifically, we make the following contributions.

\textbf{Memory-augmented agentic portfolio search.~} We build a memory-augmented agentic system that searches over specialist configurations end to end, with validation performance as the objective; to our knowledge, this is the first work to cast the construction of a model portfolio as an agentic search. Without manual design, Auto-Chroma outperforms both heuristic partitions on validation, including on an expanded corpus where fixed heuristics degrade (Figure~\ref{fig:val-trajectories}), leads greedy and evolutionary search under the same budget, and surpasses random search within a quarter of the rounds while post-training about $5\times$ fewer specialists (Figure~\ref{fig:search-chroma}). On test, its portfolios achieve modest gains over the frequency heuristic in five of six settings and remain competitive with large TSFM baselines (Figure~\ref{fig:hook}).

\textbf{Validation optimism and cross-benchmark transfer.~} Evaluating all search candidates on test reveals that validation gains carry over reliably on tasks with many forecasts but diminish on smaller tasks (Section~\ref{sec:val-to-test}). Our analysis separates how fitting ensemble weights and searching on the same validation split both inflate validation scores on small tasks, offering practical guidance for time series model selection. We further show that learned specialists transfer across benchmarks through ensemble-weight refitting alone, with no retraining.

\textbf{Analysis of the agentic search.~} Ablating the loop confirms that persistent memory is essential for the search, while analyst reports provide an auditable diagnosis of each round (Section~\ref{sec:what-drives}). Across three orchestrator LLMs, every model surpasses both heuristics on validation while discovering structurally distinct portfolios, showing that Auto-Chroma is robust to the choice of LLM and that many effective partitions exist.

\section{Background and Related Work}
\label{sec:background}

\textbf{Problem formulation.~} Formally, let $\series_{1:T} \in \mathbb{R}^{T \times D}$ denote a time series with context length $T$ and $D$ target variates. A forecaster $f$ predicts the future $\series_{T+1:T+H}$ over a horizon $H$ and returns a forecast $\fc_{T+1:T+H}$, given as a set of quantiles with the median as point forecast. A task $\tau$ fixes a dataset, a horizon $H_{\tau}$, a set of series, and a metric $m$, and a benchmark $\bench$ is a finite set of tasks. Each task holds out the last $H_{\tau}$ observations of every series as the test split. Following Chroma \citep{kayaalp2026testtime} and \texttt{AutoGluon} \citep{agtimeseries}, we use the $H_{\tau}$ observations before the test split as the validation split, which is the standard temporal holdout of time series modeling \citep{hyndman2021forecasting}. We write $\bench^{\val}$ and $\bench^{\test}$ for the benchmark under the two splits. Following \texttt{fev-bench} \citep{shchur_fev-bench_2025}, $e_m(f, \tau)$ is the error of $f$ on $\tau$ under $m$, and $\skill{m}{f}{b, \bench}$ is its skill score over $\bench$ against a reference $b$, in percent, higher is better.

\textbf{Time series foundation models.~} TSFMs are trained once on a corpus of many datasets and forecast unseen series zero-shot. Representative families include Chronos \citep{ansari_chronos_2024, ansari_chronos-2_2025}, TimesFM \citep{das_decoder-only_2024}, Moirai \citep{woo_unified_2024, liu_moirai_2025}, MOMENT \citep{goswami_moment_2024}, TiRex \citep{auer_tirex_2025}, Sundial \citep{liu_sundial_2025}, and TOTO \citep{cohen_this_2025,khwaja2026toto20timeseries}. However, inference latency and cost often take priority in deployment, motivating lightweight alternatives. Tiny Time Mixers \citep{ekambaram_tiny_2024} pretrain a mixer of about $1$M parameters with adaptive patching so that one small model serves many resolutions. Chroma \citep{kayaalp2026testtime} goes one step further by replacing one large model with a portfolio of small specialists, of which only a few are active per task, so it is at once a family of small TSFMs and an ensemble of them.

\textbf{Mixtures and ensembles of forecasters.~} The ensemble side of Chroma follows a long line of forecast combination \citep{wang2023forecast}. Two recent designs bring it to pretrained forecasters. Time-MoE \citep{shi_time-moe_2025} builds the mixture into one network, where a learned router activates a few experts per token. Synapse \citep{das2026synapse} combines independently trained TSFMs at inference, with weights set by their recent errors. In contrast, Auto-Chroma searches over specialist configurations rather than reweighting fixed models, enabling portfolios beyond any static set of forecasters.

\textbf{Chroma.~} A pretrained generalist $\gen$ is post-trained into specialists, each on a slice of a post-training corpus $\corpus$. Specialist $k$ is defined by a configuration $\conf{k} = (\corpus_k, \eta_k, s_k)$ with dataset subset $\corpus_k \subseteq \corpus$, learning rate $\eta_k$, and step count $s_k$, and its parameters are $\theta_k = \FT(\theta;\, \conf{k})$, where $\FT$ runs $s_k$ post-training steps on $\corpus_k$ at rate $\eta_k$ from $\theta$. A portfolio $P = \{\conf{1}, \dots, \conf{K}\}$ is a set of $K$ specialist configurations, and the generalist is always member $0$ with $\theta_0 = \theta$. Chroma partitions the corpus by a dataset-level heuristic, one specialist per sampling frequency ($\hport{freq}$) or per domain ($\hport{dom}$). On each task $\tau$, greedy ensemble selection \citep{caruana2004ensemble} fits weights $\boldsymbol{w}^{\tau}$ on the validation split. Only members with $w^{\tau}_k > 0$ run at inference, and the rows $\boldsymbol{w}^{\tau}$ over $\tau \in \bench$ form the routing matrix $\route \in \mathbb{R}^{|\bench| \times (K+1)}$. Further details on ensemble selection and test-time forecasting are given in Appendix~\ref{app:ensemble}.

\textbf{Agentic time series forecasting.~} LLMs enter forecasting in two roles. As forecasters, LLMs generate forecasts directly from the series \citep{gruver2023large, jin_time-llm_2024} or through a team of agents that reason over textual context, as in Nexus \citep{das2026nexusagenticframework}. As routers, LLMs operate at inference over fixed pretrained forecasters, where TimeCopilot \citep{garza_timecopilot_2025} selects and ensembles foundation models, and MoiraiAgent \citep{yan_moiraiagent_2026} picks one TSFM per query and adjusts its forecast from textual context. In contrast, Auto-Chroma acts at training time, where the agent decides which specialists to post-train and on which slice of the corpus. Similar propose-evaluate-revise loops drive architecture and algorithm search in other fields \citep{chen2023evoprompting,novikov2025alphaevolvecodingagentscientific}; to our knowledge, no such search exists for portfolios of time series specialists, where the search object is the partition of the post-training corpus rather than the model architecture.

\section{Auto-Chroma}
\label{sec:method}

In this section, we introduce Auto-Chroma, an autonomous agentic framework that constructs a portfolio of specialists. We formalize the search problem in Section~\ref{sec:problem}, and describe the memory of the search (Section~\ref{sec:memory}) and the search loop with its two agents (Section~\ref{sec:loop}).

\begin{figure*}[t]
\centering
\includegraphics[width=5.5in]{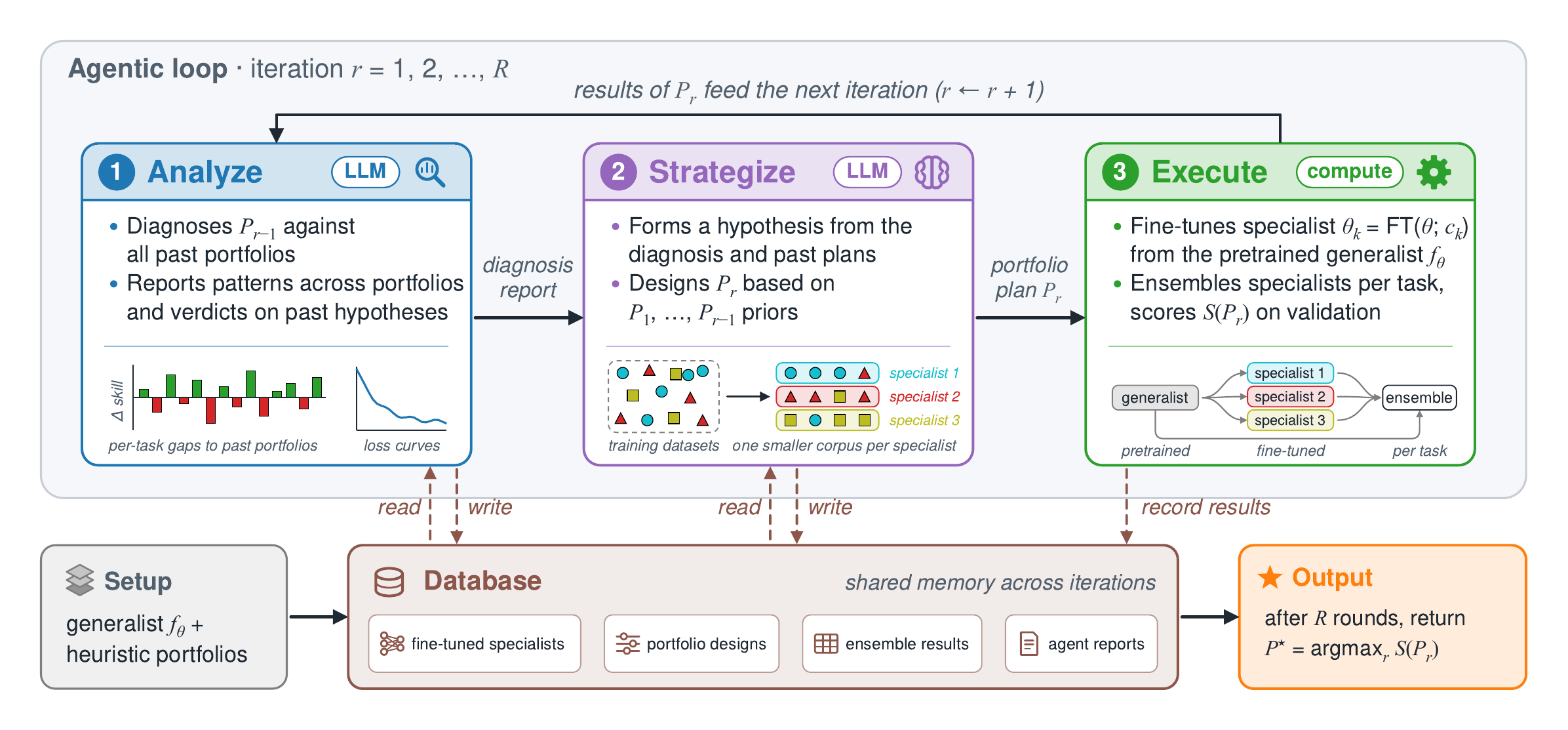}
\caption{The Auto-Chroma iteration. \textbf{Setup}: the two heuristic portfolios are post-trained from the frozen generalist $\gen$, scored, and written to the database. \textbf{Round $r$}: the analyst call $\pi_{\mathrm{A}}$ diagnoses the latest portfolio $P_{r-1}$ against the past portfolios; the strategist call $\pi_{\mathrm{S}}$ forms a hypothesis from the diagnosis and the history and designs $P_r$; the execute step post-trains each specialist $\theta_k = \FT(\theta;\, \conf{k})$ from $\gen$, ensembles the members per task, and scores $S(P_r)$. \textbf{Database}: an immutable memory of specialists, portfolio designs, ensemble results, and agent reports, read by both agents and written by every phase. \textbf{Output}: after $\rmax$ rounds the run returns $\best = \arg\max_r S(P_r)$.}
\label{fig:workflow}
\end{figure*}

\subsection{Problem Statement}
\label{sec:problem}
Section~\ref{sec:background} defines a specialist by its configuration $\conf{k} = (\corpus_k, \eta_k, s_k)$ and a portfolio $P$ by its set of configurations. Auto-Chroma treats $P$ as the decision variable. Formally, the portfolio space is
\begin{equation}
\begin{aligned}
\port = \Big\{ & P = \{\conf{1}, \dots, \conf{K}\} \;:\; \conf{k} = (\corpus_k, \eta_k, s_k),\\
& \emptyset \neq \corpus_k \subseteq \corpus,\ 1 \le K \le K_{\max} \Big\},
\end{aligned}
\label{eq:space}
\end{equation}
where we cap the portfolio size at $K_{\max}$ to limit the search space, and the generalist $\gen$ is member $0$ of every portfolio. Exhaustive search over $\port$ is infeasible, since a single specialist already ranges over $2^{|\corpus|}-1$ dataset subsets before $\eta_k$ and $s_k$ are chosen, and evaluating one candidate post-trains up to $K_{\max}$ specialists. We therefore cast portfolio construction as maximizing the validation skill score,
\begin{equation}
\begin{aligned}
\best &= \arg\max_{1 \le r \le \rmax} S(P_r), \\
S(P) &= \sum_{m \in \metrics} \skill{m}{P}{\refport, \bench^{\val}},
\end{aligned}
\label{eq:objective}
\end{equation}
where a run proposes $\rmax$ candidate portfolios and returns the best, and $S$ sums the \texttt{fev-bench} skill score \citep{shchur_fev-bench_2025} over the leaderboard metrics $\metrics$, measuring average relative error reduction over a fixed reference portfolio $\refport$ on $\bench^{\val}$. On each validation task $\tau$, greedy ensemble selection fits $\boldsymbol{w}^{\tau}$ over the $K+1$ members, scoring $P$ via the weighted forecast $\sum_{k=0}^{K} w^{\tau}_k \fc_{k,\tau}$, where $\fc_{k,\tau}$ is member $k$'s forecast. Because skill scores normalize all metrics to a common scale, their sum forms a well-scaled multi-metric objective.

\subsection{Memory}
\label{sec:memory}
An LLM that proposes portfolios from a fixed prompt has no access to past outcomes, so it may retry a design that already failed, and it cannot check whether its expectations for a design held. Auto-Chroma therefore records every artifact of the search in an append-only database. Each candidate portfolio $P_i$ logs five artifacts: its specialist configurations, its validation score $S(P_i)$ and routing matrix $\route_i$, and training logs for any newly post-trained specialists. It also records the strategist report $\repS_i$ (design rationale and per-task predictions) and the subsequent analyst diagnosis $\repA_i$. When the $r$-th candidate is proposed, the database holds
\begin{equation}
\hist_r = \big\{(P_i, S(P_i), \route_i, \repS_i)\big\}_{i<r} \cup \big\{\repA_i\big\}_{i<r-1},
\label{eq:history}
\end{equation}
where $\repA_{r-1}$ is written during round $r$. Persisting both reports turns each proposal into a testable hypothesis, since $\repA_i$ verifies the predictions of $\repS_i$ against measured outcomes so agents can inspect past diagnoses rather than re-deriving them.

\subsection{Search Loop}
\label{sec:loop}
Figure~\ref{fig:workflow} summarizes the search loop. A run is initialized by post-training and scoring the two heuristic portfolios $\hport{freq}$ and $\hport{dom}$. Each round $r$ then consists of three steps. The analyst $\pi_{\mathrm{A}}$ evaluates the latest portfolio $P_{r-1}$ by comparing it per task with the strongest competing portfolio, inspecting the training logs of its specialists, extracting leaderboard win and loss patterns, and verifying the previous strategist's hypotheses against measured outcomes to leave an auditable diagnosis for every candidate. The strategist $\pi_{\mathrm{S}}$ reads this diagnosis and the analyst reports of the strongest past portfolios, and proposes a candidate $P_r$ together with a rationale and per-task predictions. The orchestrator post-trains the specialists of $P_r$ from $\gen$, fits the ensemble weights on the validation split, and scores $S(P_r)$. Formally, with the state $\hist_r$ of Eq.~\ref{eq:history}, one round is
\begin{equation}
\repA_{r-1} = \pi_{\mathrm{A}}(\hist_r), \quad
(P_r, \repS_r) = \pi_{\mathrm{S}}\big(\repA_{r-1},\, \hist_r\big).
\label{eq:loop}
\end{equation}
Two properties of the loop are central to the design. First, the LLM enters only through $\pi_{\mathrm{A}}$ and $\pi_{\mathrm{S}}$; post-training, ensemble selection, and scoring remain strictly deterministic. Second, post-trained specialists are cached by configuration $\conf{k}$, so previously trained specialists are reused and evaluation cost scales with unique new specialists rather than portfolio size $K$. The loop terminates after $\rmax$ rounds and returns the best accepted candidate as $\best$.

\section{Experiments}
\label{sec:experiments}

\begin{figure*}[t]
\centering
\includegraphics[width=5.5in]{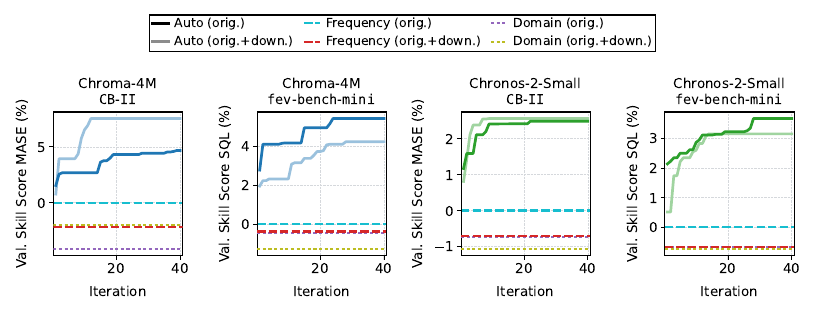}
\caption{Best validation performance found up to each round, as the skill score against $\hport{freq}$ on the original corpus. Solid lines: Auto-Chroma with \textcolor{colC4M}{Chroma-4M} or \textcolor{colC2S}{Chronos-2-Small} on the original corpus, lighter (\textcolor[HTML]{9AC1DD}{Chroma-4M}, \textcolor[HTML]{A0D4A0}{Chronos-2-Small}) on the original + downsampled corpus. Dashed lines: the \textcolor[HTML]{17BECF}{frequency} and \textcolor[HTML]{9467BD}{domain} heuristic portfolios on the original corpus, and the \textcolor[HTML]{D62728}{frequency} and \textcolor[HTML]{BCBD22}{domain} ones on the original + downsampled corpus.}
\label{fig:val-trajectories}
\end{figure*}

\begin{figure*}[t]
    \centering
    \includegraphics[width=5.5in]{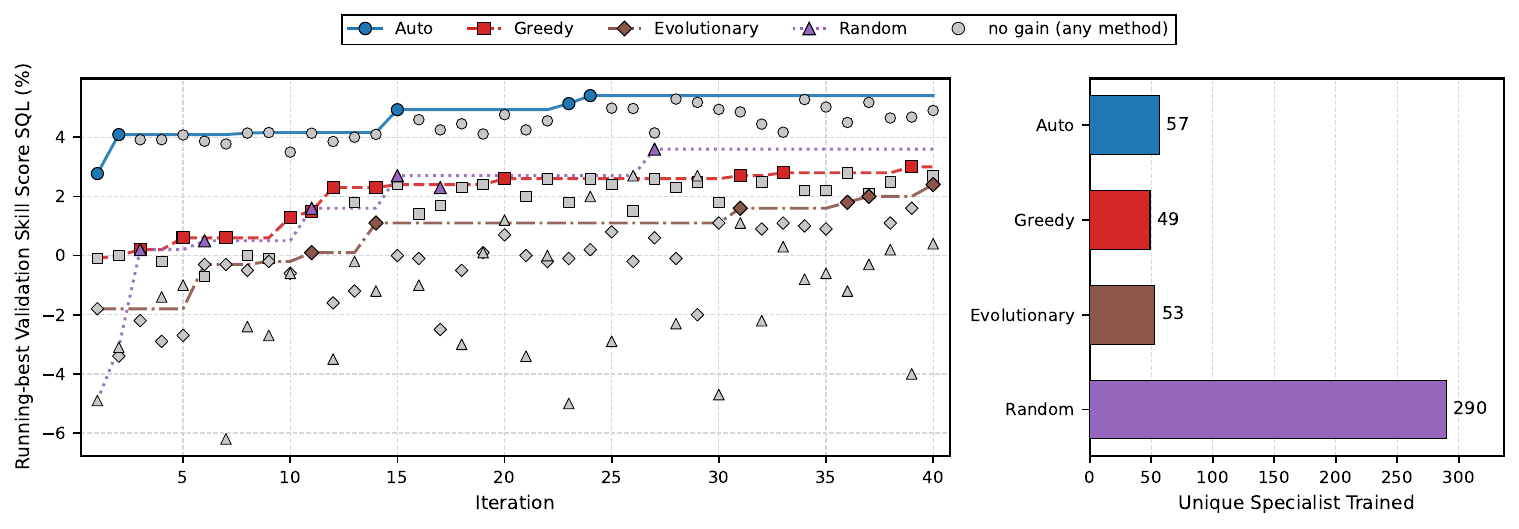}
    \caption{Auto-Chroma against greedy, evolutionary, and random search for Chroma-4M on \texttt{fev-bench-mini}. Left: best validation skill score found up to each round (SQL, vs.\ $\hport{freq}$); colored markers are running-best portfolios, and gray markers are portfolios with no gain. Right: search cost as the number of unique specialists trained.}
    \label{fig:search-chroma}
\end{figure*}

In this section, we evaluate Auto-Chroma around three questions. First, how effectively does it optimize its validation objective (Eq.~\ref{eq:objective}) relative to heuristic portfolios and LLM-free search (Section~\ref{sec:search-effectiveness})? Second, how well do these validation gains carry over to the test split and across benchmarks, and what limits transfer (Section~\ref{sec:val-to-test})? Third, which components of the loop drive the search (Section~\ref{sec:what-drives})? Because the search observes only the validation split, Section~\ref{sec:search-effectiveness} centers on validation performance before Section~\ref{sec:val-to-test} turns to test evaluation. Appendix~\ref{app:additional} details run-to-run stability, memory utilization, and compute cost.

\textbf{Setup.~} We consider three generalists: Chroma-4M \citep{kayaalp2026testtime} (4M parameters), Chronos-Bolt-Tiny \citep{ansari_chronos_2024} (9M), and the multivariate Chronos-2-Small \citep{ansari_chronos-2_2025} (28M). Specialists are post-trained on either the \emph{original} corpus $\corpus$ of 44 datasets (see Appendix~\ref{app:datasets}) or the \emph{original + downsampled} corpus, which adds 168 downsampled datasets derived from 36 of them by mean aggregation to coarser frequencies. Each run starts from an empty database and proposes $\rmax = 40$ portfolios of at most $K_{\max} = 10$ specialists, with $\refport = \hport{freq}$ built on the original corpus and DeepSeek V4 Flash Preview \citep{deepseekai2026deepseekv4} as the orchestrator LLM unless stated otherwise. We evaluate zero-shot on Chronos Benchmark II (\texttt{CB-II}) \citep{ansari_chronos_2024}, scored by mean absolute scaled error (MASE) and weighted quantile loss (WQL), and \texttt{fev-bench-mini} \citep{shchur_fev-bench_2025}, scored by scaled quantile loss (SQL) and MASE. Performance is measured by the skill score \citep{shchur_fev-bench_2025}, computed against $\hport{freq}$ on the validation split and against Seasonal Naive \citep{hyndman2021forecasting} on the test split. Further setup details are provided in Appendix~\ref{app:setup}, and computational cost is reported in Appendix~\ref{app:cost}.

\subsection{Search Effectiveness on the Validation Objective}
\label{sec:search-effectiveness}\label{sec:benchmark-results}\label{sec:search-dynamics}
\textbf{Against heuristic portfolios.~} A heuristic portfolio partitions the corpus by a fixed prior, such as frequency or domain, without accounting for the contribution of each post-training dataset, so a dataset that is consistent with the prior of a specialist can still degrade it. To examine this pitfall, we add downsampled data to the original corpus, which both priors assign without ambiguity, since every downsampled dataset has a frequency and inherits the domain of its source. Figure~\ref{fig:val-trajectories} shows that the additional data degrades the validation performance of the frequency heuristic in all four panels, by $0.4$ to $2.1$ points of skill score, and that of the domain heuristic in three of four. More data thus does not reliably help a fixed partition rule, which confirms the pitfall for the portfolio design of Chroma \citep{kayaalp2026testtime}. In contrast, Auto-Chroma assigns datasets to specialists from validation feedback rather than from a fixed prior, so it can exclude or reassign a dataset that degrades performance. Accordingly, it improves with the number of rounds on either corpus and ends above all four heuristic portfolios in every panel. Appendix~\ref{app:heuristics} extends this comparison to both metrics of each benchmark, to the test split where Auto-Chroma likewise shows lower sensitivity to corpus composition, and to Chronos-Bolt-Tiny.

\textbf{Against LLM-free search.~} We compare Auto-Chroma with three LLM-free baselines under the same budget and objective, namely random search, greedy search, and evolutionary search \citep{eiben2015introduction}. Random search samples a fresh portfolio in each round, greedy search mutates one specialist of the current best portfolio and keeps improvements, and evolutionary search recombines and mutates a population of portfolios. For Chroma-4M in Figure~\ref{fig:search-chroma}, random and greedy search fail in opposite ways. Random search explores without memory, post-training 290 unique specialists while most candidates fall below $\hport{freq}$ and spread from about $-6\%$ to $4\%$. Greedy search post-trains only 49 specialists and stays within a narrow score range, but single-specialist mutations make only small local steps and finish well below Auto-Chroma after 40 rounds. Evolutionary search ends below both because weak initial members in its population are replaced only one at a time. Auto-Chroma combines broad exploration with informed refinement by proposing structurally diverse portfolios conditioned on verified past outcomes. As a result, it post-trains only 57 unique specialists (about $5\times$ fewer than random search), keeps every candidate above $\hport{freq}$ within a narrow score range, and leads all three baselines on validation across all 40 rounds. Further algorithm details and the corresponding Chronos-2-Small experiment are provided in Appendix~\ref{app:search}.

\subsection{From Validation to Test}
\label{sec:val-to-test}\label{sec:test-transfer}\label{sec:where-gain-goes}\label{sec:transfer}

\begin{figure}[t]
\centering
\includegraphics[width=2.9in]{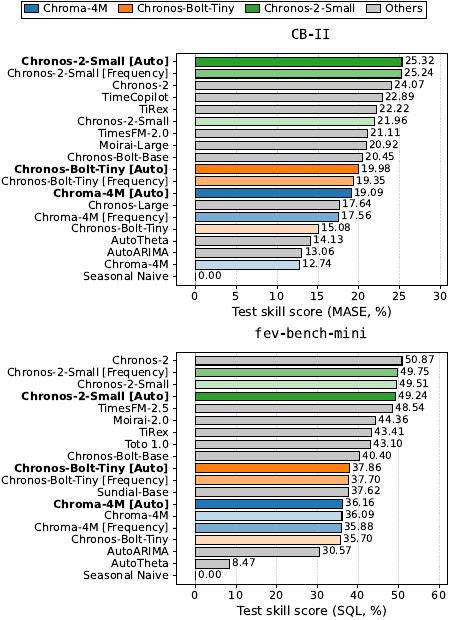}
\caption{Test leaderboards on \texttt{CB-II} and \texttt{fev-bench-mini} (higher is better). For each model, [Auto] is the Auto-Chroma portfolio, [Frequency] is the frequency heuristic portfolio, and the bar without a tag is the zero-shot generalist.}
\label{fig:leaderboard}
\end{figure}

\textbf{Test performance.~} Across the two zero-shot benchmarks in Figure~\ref{fig:leaderboard}, Auto-Chroma outperforms both its frequency heuristic portfolio $\hport{freq}$ and its generalist in five of the six settings, matching or modestly surpassing the stronger manual partition without hand-crafted rules. On \texttt{CB-II}, Chroma-4M and Chronos-Bolt-Tiny gain about $6$ and $5$ points of MASE skill score over their generalists, while Chronos-2-Small with Auto-Chroma tops the leaderboard above the larger Chronos-2. Margins over $\hport{freq}$ remain modest, and on \texttt{fev-bench-mini} the three Chronos-2-Small variants lie within one point of one another, which is the only setting where Auto-Chroma trails $\hport{freq}$. Further results on both metrics, comparisons against $\hport{dom}$, and bootstrap confidence intervals are provided in Appendix~\ref{app:leaderboards}.

\begin{figure*}[t]
\centering
\includegraphics[width=0.94\textwidth]{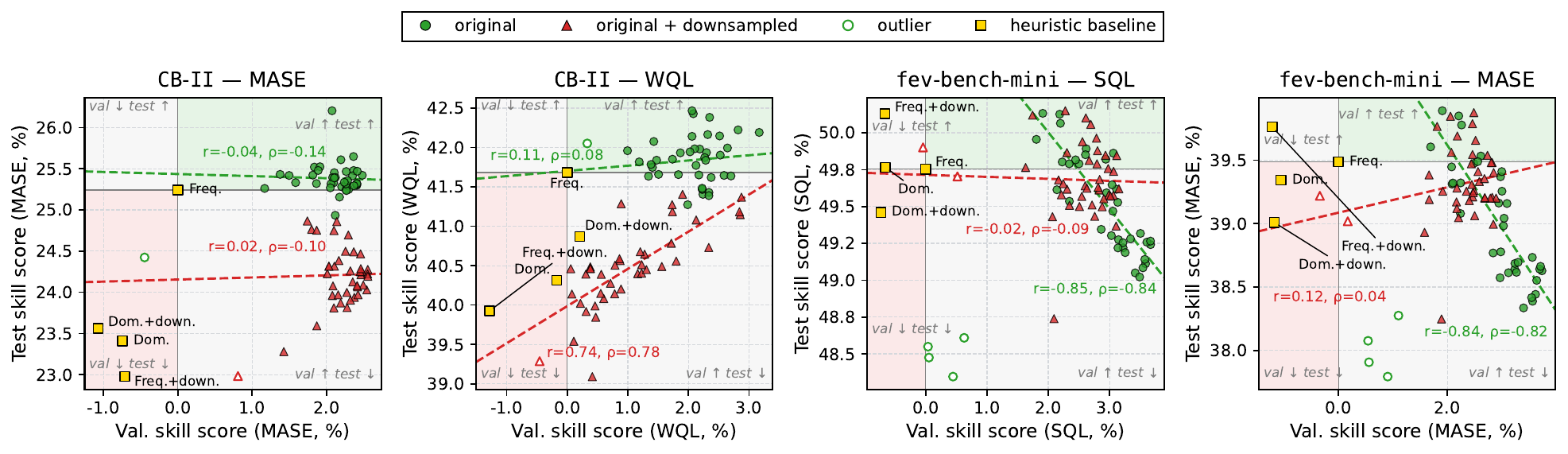}
\caption{Validation performance against test performance for every candidate portfolio of the two Chronos-2-Small runs, with Pearson $r$ and Spearman $\rho$ per run. Outliers are excluded from the fits.}
\label{fig:val-test-scatter}
\end{figure*}

\textbf{When the validation gain carries over.~} Although Auto-Chroma achieves clear validation gains in Section~\ref{sec:search-effectiveness}, those gains translate into far more modest margins on test. For example, Chronos-2-Small gains about $3.7$ points of validation skill score over $\hport{freq}$ on \texttt{fev-bench-mini} in Figure~\ref{fig:val-trajectories}, yet trails $\hport{freq}$ slightly on test. To examine when validation gains carry over, Figure~\ref{fig:val-test-scatter} evaluates every candidate portfolio from both Chronos-2-Small runs on test, where upper-right candidates outperform $\hport{freq}$ on both splits. On the original corpus, every non-outlier candidate exceeds $\hport{freq}$ on validation, and on \texttt{CB-II} nearly every candidate also remains above $\hport{freq}$ on test. On \texttt{fev-bench-mini}, however, only 12 of 36 non-outlier candidates stay in the upper-right quadrant on SQL, and validation and test scores correlate negatively at $r = -0.85$. The difference comes down to task size. Grouping tasks by their number of forecasts reveals that negative correlation concentrates on tasks with few forecasts across both benchmarks and fades as forecast count grows, leaving \texttt{CB-II} less affected so its full-benchmark gain carries over. Further breakdown by task size is given in Appendix~\ref{app:val-test-subsets}.

\begin{table}[t]
\caption{Validation skill score minus test skill score, both against $\hport{freq}$ (mean $\pm$ std), of the random-search portfolios for Chronos-2-Small on \texttt{fev-bench-mini}, by number of specialists $K$ and task group (forecasts per task).}\label{tab:gap-random}
\begin{center}
\fontsize{8}{9.5}\selectfont
\setlength{\tabcolsep}{3.5pt}
\begin{tabular}{@{}cc ccc@{}}
\toprule
 & & \multicolumn{3}{c}{Task group} \\
\cmidrule(l){3-5}
 & & 8 tasks & 6 tasks & 6 tasks \\
$K$ & Portfolios & 20--160 & 240--420 & 700--11,150 \\
\midrule
\multicolumn{5}{@{}l}{SQL} \\
\midrule
4 & 8 & $-2.79 \pm 1.61$ & $-0.18 \pm 1.67$ & $-1.22 \pm 0.48$ \\
5 & 1 & $-2.05$ & $3.33$ & $1.21$ \\
6 & 5 & $0.38 \pm 2.62$ & $3.15 \pm 1.31$ & $-0.62 \pm 1.01$ \\
7 & 9 & $-0.92 \pm 1.22$ & $2.48 \pm 2.31$ & $-0.27 \pm 0.54$ \\
8 & 6 & $0.66 \pm 1.75$ & $4.40 \pm 1.95$ & $0.70 \pm 1.22$ \\
9 & 5 & $1.01 \pm 3.08$ & $5.14 \pm 3.13$ & $0.36 \pm 1.14$ \\
10 & 6 & $1.45 \pm 0.97$ & $4.81 \pm 0.83$ & $-0.17 \pm 0.47$ \\
\midrule
\multicolumn{5}{@{}l}{MASE} \\
\midrule
4 & 8 & $-3.28 \pm 1.86$ & $-0.12 \pm 1.96$ & $-1.11 \pm 0.92$ \\
5 & 1 & $-3.15$ & $3.64$ & $1.06$ \\
6 & 5 & $0.04 \pm 2.89$ & $3.32 \pm 1.41$ & $-0.28 \pm 0.77$ \\
7 & 9 & $-1.51 \pm 1.26$ & $2.34 \pm 2.58$ & $0.11 \pm 0.90$ \\
8 & 6 & $0.06 \pm 1.73$ & $4.47 \pm 2.24$ & $1.22 \pm 1.15$ \\
9 & 5 & $0.82 \pm 3.61$ & $5.29 \pm 3.08$ & $0.90 \pm 1.07$ \\
10 & 6 & $1.38 \pm 1.08$ & $4.93 \pm 1.08$ & $0.43 \pm 0.51$ \\
\bottomrule
\end{tabular}
\end{center}
\end{table}

\begin{table}[t]
\caption{Validation skill score minus test skill score, both against $\hport{freq}$ (SQL, mean $\pm$ std), of the $n$ candidates with $K = 10$ specialists of each search, for Chronos-2-Small on \texttt{fev-bench-mini}, by task group (forecasts per task).}\label{tab:gap-search}
\begin{center}
\fontsize{8}{9.5}\selectfont
\setlength{\tabcolsep}{1.8pt}
\begin{tabular}{@{}lc cccc@{}}
\toprule
 & & \multicolumn{3}{c}{Task group} & \\
\cmidrule(lr){3-5}
 & & 8 tasks & 6 tasks & 6 tasks & All \\
Search & $n$ & 20--160 & 240--420 & 700--11,150 & 20 tasks \\
\midrule
Random & 6 & $1.45{\pm}0.97$ & $4.81{\pm}0.83$ & $-0.17{\pm}0.47$ & $1.96{\pm}0.42$ \\
Greedy & 7 & $4.77{\pm}1.75$ & $5.62{\pm}0.49$ & $-0.67{\pm}0.32$ & $3.38{\pm}0.84$ \\
Evolutionary & 5 & $6.58{\pm}0.19$ & $6.22{\pm}0.22$ & $0.38{\pm}0.15$ & $4.60{\pm}0.10$ \\
Auto-Chroma & 40 & $4.55{\pm}2.17$ & $3.97{\pm}0.94$ & $1.13{\pm}0.32$ & $3.36{\pm}1.11$ \\
\bottomrule
\end{tabular}
\end{center}
\end{table}

\textbf{Sources of the validation optimism.~} Two distinct mechanisms inflate validation skill scores on small tasks, namely \emph{ensemble-weight optimism} within each portfolio and \emph{search optimism} across rounds. To separate them, we evaluate all candidate portfolios from the four searches of Section~\ref{sec:search-effectiveness} on the \texttt{fev-bench-mini} test split for Chronos-2-Small and measure the \emph{optimism gap}, defined as validation skill score minus test skill score against $\hport{freq}$. The first source, \emph{ensemble-weight optimism}, arises without any search because ensemble weights are fit on the same validation window used for scoring. Across the unoptimized random-search portfolios in Table~\ref{tab:gap-random}, the gap grows by $4$ to $5$ points from $K = 4$ to $K = 10$ specialists on the two smaller task groups while remaining within about $1.2$ points of zero on the largest tasks. The second source, \emph{search optimism}, arises from repeatedly selecting portfolios that maximize this validation score. Holding portfolio size fixed at $K = 10$ in Table~\ref{tab:gap-search}, all three optimizing searches widen the gap beyond random search, mainly on the smallest tasks, with Auto-Chroma matching greedy search and staying below evolutionary search. These results align with prior findings that small validation samples make ensemble selection \citep{caruana2006getting_the_most} and model selection \citep{cawley2010on_overfitting} unreliable, whereas tasks with many series provide a stable signal \citep{tashman2000out_of_sample}. Full test scatter plots and best-portfolio test scores across all four strategies are provided in Appendix~\ref{app:val-test-search}.

\textbf{Transfer across benchmarks.~} Specialists discovered on one benchmark transfer cleanly to the other without retraining. Table~\ref{tab:benchmark-transfer} evaluates each run's best portfolio on the held-out benchmark with fixed specialists, refitting only the ensemble weights on the target validation split. Direct and transferred portfolios stay within one point on every metric, and the transferred portfolio scores higher in five of eight comparisons, including all four on \texttt{fev-bench-mini}. Specialists therefore generalize across benchmarks, and refitting ensemble weights without retraining suffices to adapt a portfolio to a new benchmark.

\begin{table}[t]
\small
\setlength{\tabcolsep}{2.5pt}
\caption{Test skill score against Seasonal Naive, in percent, on each benchmark, of the portfolio searched on that benchmark and of the portfolio transferred from the other benchmark, with its specialists fixed and its ensemble weights refitted on the target validation split.}\label{tab:benchmark-transfer}
\begin{center}
\fontsize{8}{9.5}\selectfont
\begin{tabular}{@{}ll cc cc@{}}
\toprule
 & Evaluated on & \multicolumn{2}{c}{\texttt{CB-II}} & \multicolumn{2}{c}{\texttt{fev-bench-mini}} \\
\cmidrule(lr){3-4}\cmidrule(lr){5-6}
 & Portfolio & MASE & WQL & SQL & MASE \\
\midrule
\multirow{2}{*}{Chroma-4M}
 & Searched & 19.09 & 35.39 & 36.16 & 23.16 \\
 & Transferred & 18.55 & 36.04 & 36.62 & 23.66 \\
\cmidrule{1-6}
\multirow{2}{*}{\shortstack[l]{Chronos-\\2-Small}}
 & Searched & 25.32 & 42.19 & 49.24 & 38.63 \\
 & Transferred & 25.16 & 42.09 & 49.39 & 38.78 \\
\bottomrule
\end{tabular}
\end{center}
\end{table}

\subsection{What Drives the Search}
\label{sec:what-drives}\label{sec:ablations}\label{sec:analyst}\label{sec:robustness}
\textbf{Memory and analyst.~} Iterative memory is essential for effective search, whereas richer reports contribute interpretability more reliably than consistent score gains. Table~\ref{tab:memory-ablation} ablates both components on \texttt{fev-bench-mini} under the same orchestrator LLM. \emph{Without memory} sees only the two heuristic portfolios and proposes once per seed over ten seeds. The \emph{minimal strategist} runs 40 rounds seeing only past compositions and scores, with no routing matrices, raw outputs, reports, or analyst. \emph{Without analyst} keeps routing matrices, raw outputs, and strategist reports $\repS_i$, omitting only $\pi_{\mathrm{A}}$ and its diagnoses $\repA_i$. Single-shot proposals vary widely and fall short of Auto-Chroma on both models. On Chronos-2-Small, past compositions and scores already exceed Auto-Chroma, whereas on Chroma-4M the minimal strategist falls well short and validation performance rises steadily as richer memory and the analyst are added. Analyst reports verify each hypothesis against measured outcomes for later rounds to cite. Extended memory traces and analyst ablations across both benchmarks, where removing the analyst yields comparable overall scores, appear in Appendix~\ref{app:memory}.

\begin{table}[t]
\caption{Ablation of memory and the analyst on \texttt{fev-bench-mini}: validation skill score (SQL, against $\hport{freq}$, in percent). ``Without memory'' makes one proposal per seed over 10 seeds; all other rows report the best of 40 rounds.}\label{tab:memory-ablation}
\begin{center}
\fontsize{8}{9.5}\selectfont
\begin{tabular}{@{}ll cc@{}}
\toprule
 & & Chroma-4M & Chronos-2-Small \\
\midrule
\multirow{4}{*}{Without memory}
 & Min & 1.96 & 0.40 \\
 & Max & 3.94 & 3.00 \\
 & Mean & 2.66 & 1.76 \\
 & Std & 0.69 & 0.73 \\
\midrule
\multicolumn{2}{@{}l}{Minimal strategist} & 3.54 & 4.20 \\
\multicolumn{2}{@{}l}{Without analyst} & 4.29 & 3.86 \\
\multicolumn{2}{@{}l}{Auto-Chroma} & 5.41 & 3.67 \\
\bottomrule
\end{tabular}
\end{center}
\end{table}

\begin{figure}[t]
    \centering
    \includegraphics[width=0.85\columnwidth]{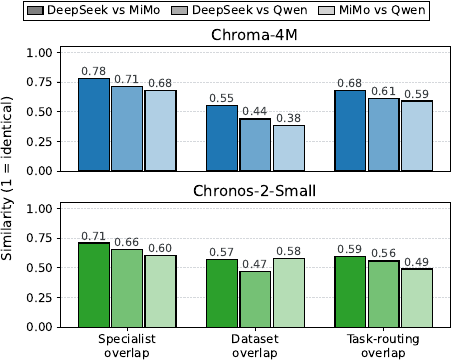}
    \caption{Pairwise similarity of the best portfolios of three orchestrator LLMs on \texttt{fev-bench-mini}, for Chroma-4M (top) and Chronos-2-Small (bottom), in specialist ($\ovs$), dataset ($\ovd$), and task-routing ($\ovt$) overlap.}
    \label{fig:llm-diversity}
\end{figure}

\textbf{Orchestrator LLM.~} Auto-Chroma is robust to the orchestrator LLM while discovering distinct partitions under each one. Replacing DeepSeek V4 Flash on \texttt{fev-bench-mini} with MiMo v2.5 \citep{xiaomimimoteam2026mimov25} or Qwen3.5-27B-FP8 \citep{qwen3.5} keeps every orchestrator well above both heuristics in validation with comparable test performance on both forecasting models. Figure~\ref{fig:llm-diversity} compares their best portfolios along three similarity metrics. Specifically, \emph{specialist overlap} measures whether two portfolios group datasets into the same weighted specialists, \emph{dataset overlap} measures whether they weight the same datasets regardless of grouping, and \emph{task-routing overlap} measures whether they assign the same weighted specialists to each individual task rather than only on average. Although all three LLMs perform comparably, their portfolios stay distinct across every metric, with DeepSeek V4 Flash and MiMo v2.5 closest in five of six comparisons. Formal similarity definitions and full validation and test scores appear in Appendices~\ref{app:similarity} and~\ref{app:llm}.

\section{Conclusion, Limitations, and Future Work}
\label{sec:conclusion}

In this work, we introduced Auto-Chroma, to our knowledge the first agentic search over post-training corpus partitions for time series model portfolios, replacing Chroma's fixed heuristics with memory-augmented LLM agents. Across \texttt{CB-II} and \texttt{fev-bench-mini}, Auto-Chroma outperforms heuristic partitions, leads LLM-free search on validation, and delivers test portfolios competitive with large TSFMs. We believe that Auto-Chroma marks a first step toward automated portfolio construction, and that our holdout analysis informs model selection beyond Chroma.

\textbf{Limitations and future work.~} Auto-Chroma inherits Chroma's holdout protocol, whose validation signal is most stable on tasks with many forecasts (Section~\ref{sec:where-gain-goes}); searching on this holdout adds optimism, leaving better validation tasks, a separate selection split, or nested validation to future work. Although each run starts from an empty database to isolate its outcome, the memory of Section~\ref{sec:memory} natively supports reusing specialists and reports across runs; persisting it across models and benchmarks, like coding-agent harnesses such as Claude Code\footnote{\url{https://code.claude.com/docs/en/memory}}, is a promising direction. Finally, all generalists here come from the Chronos family; extending the pipeline beyond \texttt{AutoGluon}-compatible models \citep{agtimeseries} to portfolios combining multiple generalists is an important next step.

\section*{AI Use Statement}

In this work, we used generative AI tools to partially design experiments, to implement code for the methods, and to partially interpret results; the research ideas and the method are ours. We have not used generative AI tools for ideation, proposing hypotheses, executing experiments (pre-training, post-training, or evaluation), or the bibliography; synthetic data generation, mathematical claims and proofs, translation, and qualitative analysis are not applicable. Additionally, we used generative AI tools to aid and polish the writing under the authors' high-level supervision, to create result visualizations, to find and curate public datasets, and to assist in finding related work, although the literature survey was largely performed by the authors. We have reviewed all AI-assisted work: code was tested by the authors, all reported numbers come from our own runs, and all text was revised by the authors. We take responsibility for the final content of this work, including text, claims or artifacts produced with the aid of generative AI.

\section*{Impact Statement}

This paper presents work whose goal is to advance the field of Machine Learning. There are many potential societal consequences of our work, none which we feel must be specifically highlighted here.

\bibliography{main}

@article{das2026synapse,
 author = {Sarkar Snigdha Sarathi Das and
                  Palash Goyal and
                  Mihir Parmar and
                  Yiwen Song and
                  Long T. Le and
                  Lesly Miculicich and
                  Jinsung Yoon and
                  Rui Zhang and
                  Hamid Palangi and
                  Tomas Pfister},
 journal = {TMLR},
 title = {Synapse: Adaptive Arbitration of Complementary Expertise in Time Series
                  Foundational Models},
 volume = {2026},
 year = {2026}
}

@misc{garza_timecopilot_2025,
      title={{TimeCopilot}}, 
      author={Azul Garza and Renée Rosillo},
      year={2025},
      eprint={2509.00616},
      archivePrefix={arXiv},
      primaryClass={cs.LG},
      url={https://arxiv.org/abs/2509.00616}, 
}

@inproceedings{bao_universal_2026,
 author = {Anthony Bao and Venkata Hasith Vattikuti and Jeffrey B. Lai and William Gilpin},
 booktitle = {Proc. of ICML},
 title = {Universal Redundancies in Time Series Foundation Models},
 year = {2026}
}

@inproceedings{zhao_less_2025,
 author = {Lifan Zhao and
                  Yanyan Shen and
                  Zhaoyang Liu and
                  Xue Wang and
                  Jiaji Deng},
 booktitle = {Proc. of NeurIPS},
 title = {Less is More: Unlocking Specialization of Time Series Foundation Models
                  via Structured Pruning},
 year = {2025}
}

@inproceedings{shi_time-moe_2025,
 archiveprefix = {arXiv},
 author = {Xiaoming Shi and
                  Shiyu Wang and
                  Yuqi Nie and
                  Dianqi Li and
                  Zhou Ye and
                  Qingsong Wen and
                  Ming Jin},
 booktitle = {Proc. of ICLR},
 eprint = {2409.16040},
 publisher = {OpenReview.net},
 title = {{Time-MoE}: Billion-Scale Time Series Foundation Models with Mixture
                  of Experts},
 year = {2025}
}

@inproceedings{ekambaram_tiny_2024,
 archiveprefix = {arXiv},
 author = {Vijay Ekambaram and
                  Arindam Jati and
                  Pankaj Dayama and
                  Sumanta Mukherjee and
                  Nam Nguyen and
                  Wesley M. Gifford and
                  Chandra Reddy and
                  Jayant Kalagnanam},
 booktitle = {Proc. of NeurIPS},
 eprint = {2401.03955},
 title = {Tiny Time Mixers ({TTMs}): Fast Pre-trained Models for Enhanced Zero/Few-Shot
                  Forecasting of Multivariate Time Series},
 year = {2024}
}

@inproceedings{auer_tirex_2025,
 archiveprefix = {arXiv},
 author = {Andreas Auer and
                  Patrick Podest and
                  Daniel Klotz and
                  Sebastian B{\"{o}}ck and
                  G{\"{u}}nter Klambauer and
                  Sepp Hochreiter},
 booktitle = {Proc. of NeurIPS},
 eprint = {2505.23719},
 title = {{TiRex}: Zero-shot Forecasting Across Long and Short Horizons with Enhanced In-context Learning},
 year = {2025}
}

@inproceedings{das_decoder-only_2024,
 author = {Abhimanyu Das and
                  Weihao Kong and
                  Rajat Sen and
                  Yichen Zhou},
 booktitle = {Proc. of ICML},
 publisher = {OpenReview.net},
 title = {A decoder-only foundation model for time-series forecasting},
 year = {2024}
}

@inproceedings{woo_unified_2024,
 author = {Gerald Woo and
                  Chenghao Liu and
                  Akshat Kumar and
                  Caiming Xiong and
                  Silvio Savarese and
                  Doyen Sahoo},
 booktitle = {Proc. of ICML},
 publisher = {OpenReview.net},
 title = {Unified Training of Universal Time Series Forecasting Transformers},
 year = {2024}
}

@misc{liu_moirai_2025,
      title={Moirai 2.0: {When} Less Is More for Time Series Forecasting}, 
      author={Chenghao Liu and Taha Aksu and Juncheng Liu and Xu Liu and Hanshu Yan and Quang Pham and Silvio Savarese and Doyen Sahoo and Caiming Xiong and Junnan Li},
      year={2026},
      eprint={2511.11698},
      archivePrefix={arXiv},
      primaryClass={cs.LG},
      url={https://arxiv.org/abs/2511.11698}, 
}

@inproceedings{goswami_moment_2024,
 archiveprefix = {arXiv},
 author = {Mononito Goswami and
                  Konrad Szafer and
                  Arjun Choudhry and
                  Yifu Cai and
                  Shuo Li and
                  Artur Dubrawski},
 booktitle = {Proc. of ICML},
 eprint = {2402.03885},
 publisher = {OpenReview.net},
 title = {{MOMENT:} {A} Family of Open Time-series Foundation Models},
 year = {2024}
}

@inproceedings{kayaalp2026testtime,
 author = {Mert Kayaalp and Ali Caner Turkmen and Oleksandr Shchur and Pedro Mercado and Abdul Fatir Ansari and Michael Bohlke-Schneider and Bernie Wang},
 booktitle = {Proc. of ICLR},
 title = {Test-Time Efficient Pretrained Model Portfolios for Time Series Forecasting},
 year = {2026}
}

@inproceedings{shchur_fev-bench_2025,
 author = {Oleksandr Shchur and Abdul Fatir Ansari and Caner Turkmen and Lorenzo Stella and Nick Erickson and Pablo Guerron and Michael Bohlke-Schneider and Yuyang Wang},
 booktitle = {Proc. of NeurIPS},
 title = {fev-bench: {A} realistic benchmark for time series forecasting},
 year = {2026}
}

@inproceedings{yu2026understanding,
 author = {Annan Yu and Danielle C. Maddix and Boran Han and Xiyuan Zhang and Abdul Fatir Ansari and Oleksandr Shchur and Christos Faloutsos and Andrew Gordon Wilson and Michael W. Mahoney and Bernie Wang},
 booktitle = {Proc. of ICLR},
 title = {Understanding Transformers for Time Series: Rank Structure, Flow-of-ranks, and Compressibility},
 year = {2026}
}

@misc{ansari_chronos-2_2025,
      title={{Chronos-2}: {From} Univariate to Universal Forecasting}, 
      author={Abdul Fatir Ansari and Oleksandr Shchur and Jaris Küken and Andreas Auer and Boran Han and Pedro Mercado and Syama Sundar Rangapuram and Huibin Shen and Lorenzo Stella and Xiyuan Zhang and Mononito Goswami and Shubham Kapoor and Danielle C. Maddix and Pablo Guerron and Tony Hu and Junming Yin and Nick Erickson and Prateek Mutalik Desai and Hao Wang and Huzefa Rangwala and George Karypis and Yuyang Wang and Michael Bohlke-Schneider},
      year={2025},
      eprint={2510.15821},
      archivePrefix={arXiv},
      primaryClass={cs.LG},
      url={https://arxiv.org/abs/2510.15821}, 
}

@article{ansari_chronos_2024,
 archiveprefix = {arXiv},
 author = {Abdul Fatir Ansari and
                  Lorenzo Stella and
                  Ali Caner T{\"{u}}rkmen and
                  Xiyuan Zhang and
                  Pedro Mercado and
                  Huibin Shen and
                  Oleksandr Shchur and
                  Syama Sundar Rangapuram and
                  Sebastian Pineda{-}Arango and
                  Shubham Kapoor and
                  Jasper Zschiegner and
                  Danielle C. Maddix and
                  Hao Wang and
                  Michael W. Mahoney and
                  Kari Torkkola and
                  Andrew Gordon Wilson and
                  Michael Bohlke{-}Schneider and
                  Bernie Wang},
 eprint = {2403.07815},
 journal = {TMLR},
 title = {Chronos: Learning the Language of Time Series},
 volume = {2024},
 year = {2024}
}

@inproceedings{cohen_this_2025,
 archiveprefix = {arXiv},
 author = {Ben Cohen and
                  Emaad Khwaja and
                  Youssef Doubli and
                  Salahidine Lemaachi and
                  Chris Lettieri and
                  Charles Masson and
                  Hugo Miccinilli and
                  Elise Ram{\'{e}} and
                  Qiqi Ren and
                  Afshin Rostamizadeh and
                  Jean Ogier du Terrail and
                  Anna{-}Monica Toon and
                  Kan Wang and
                  Stephan Xie and
                  Zongzhe Xu and
                  Viktoriya Zhukova and
                  David Asker and
                  Ameet Talwalkar and
                  Othmane Abou{-}Amal},
 booktitle = {Proc. of NeurIPS},
 eprint = {2505.14766},
 title = {This Time is Different: An Observability Perspective on Time Series
                  Foundation Models},
 year = {2025}
}

@inproceedings{yao_towards_2025,
 archiveprefix = {arXiv},
 author = {Qingren Yao and
                  Chao{-}Han Huck Yang and
                  Renhe Jiang and
                  Yuxuan Liang and
                  Ming Jin and
                  Shirui Pan},
 booktitle = {Proc. of ICLR},
 eprint = {2410.12360},
 publisher = {OpenReview.net},
 title = {Towards Neural Scaling Laws for Time Series Foundation Models},
 year = {2025}
}

@misc{edwards2025scalinglawslargetimeseriesmodels,
      title={Scaling-laws for Large Time-series Models}, 
      author={Thomas D. P. Edwards and James Alvey and Justin Alsing and Nam H. Nguyen and Benjamin D. Wandelt},
      year={2025},
      eprint={2405.13867},
      archivePrefix={arXiv},
      primaryClass={cs.LG},
      url={https://arxiv.org/abs/2405.13867}, 
}

@inproceedings{shi2024scaling,
 author = {Jingzhe Shi and
                  Qinwei Ma and
                  Huan Ma and
                  Lei Li},
 booktitle = {Proc. of NeurIPS},
 title = {Scaling Law for Time Series Forecasting},
 year = {2024}
}

@inproceedings{palaskar_automixer_2024,
 author = {Santosh Palaskar and
                  Vijay Ekambaram and
                  Arindam Jati and
                  Neelamadhav Gantayat and
                  Avirup Saha and
                  Seema Nagar and
                  Nam H. Nguyen and
                  Pankaj Dayama and
                  Renuka Sindhgatta and
                  Prateeti Mohapatra and
                  Harshit Kumar and
                  Jayant Kalagnanam and
                  Nandyala Hemachandra and
                  Narayan Rangaraj},
 booktitle = {Thirty-Eighth {AAAI} Conference on Artificial Intelligence, {AAAI}
                  2024, Thirty-Sixth Conference on Innovative Applications of Artificial
                  Intelligence, {IAAI} 2024, Fourteenth Symposium on Educational Advances
                  in Artificial Intelligence, {EAAI} 2014, February 20-27, 2024, Vancouver,
                  Canada},
 doi = {10.1609/AAAI.V38I21.30336},
 pages = {22962--22968},
 publisher = {{AAAI} Press},
 title = {{AutoMixer} for Improved Multivariate Time-Series Forecasting on Business
                  and {IT} Observability Data},
 year = {2024}
}

@misc{woo_pushing_2023,
      title={Pushing the Limits of Pre-training for Time Series Forecasting in the {CloudOps} Domain}, 
      author={Gerald Woo and Chenghao Liu and Akshat Kumar and Doyen Sahoo},
      year={2023},
      eprint={2310.05063},
      archivePrefix={arXiv},
      primaryClass={cs.LG},
      url={https://arxiv.org/abs/2310.05063}, 
}

@inproceedings{jin_time-llm_2024,
 archiveprefix = {arXiv},
 author = {Ming Jin and
                  Shiyu Wang and
                  Lintao Ma and
                  Zhixuan Chu and
                  James Y. Zhang and
                  Xiaoming Shi and
                  Pin{-}Yu Chen and
                  Yuxuan Liang and
                  Yuan{-}Fang Li and
                  Shirui Pan and
                  Qingsong Wen},
 booktitle = {Proc. of ICLR},
 eprint = {2310.01728},
 publisher = {OpenReview.net},
 title = {{Time-LLM}: Time Series Forecasting by Reprogramming Large Language
                  Models},
 year = {2024}
}

@inproceedings{liu_sundial_2025,
 archiveprefix = {arXiv},
 author = {Yong Liu and
                  Guo Qin and
                  Zhiyuan Shi and
                  Zhi Chen and
                  Caiyin Yang and
                  Xiangdong Huang and
                  Jianmin Wang and
                  Mingsheng Long},
 booktitle = {Proc. of ICML},
 eprint = {2502.00816},
 publisher = {{PMLR} / OpenReview.net},
 series = {Proceedings of Machine Learning Research},
 title = {Sundial: {A} Family of Highly Capable Time Series Foundation Models},
 volume = {267},
 year = {2025}
}

@misc{khwaja2026toto20timeseries,
      title={Toto 2.0: Time Series Forecasting Enters the Scaling Era}, 
      author={Emaad Khwaja and Chris Lettieri and Gerald Woo and Eden Belouadah and Marc Cenac and Guillaume Jarry and Enguerrand Paquin and Xunyi Zhao and Viktoriya Zhukov and Othmane Abou-Amal and Chenghao Liu and Ameet Talwalkar and David Asker},
      year={2026},
      eprint={2605.20119},
      archivePrefix={arXiv},
      primaryClass={cs.LG},
      url={https://arxiv.org/abs/2605.20119}, 
}

@inproceedings{caruana2004ensemble,
 author = {Rich Caruana and
               Alexandru Niculescu{-}Mizil and
               Geoff Crew and
               Alex Ksikes},
 booktitle = {Proc. of ICML},
 doi = {10.1145/1015330.1015432},
 publisher = {{ACM}},
 series = {{ACM} International Conference Proceeding Series},
 title = {Ensemble selection from libraries of models},
 volume = {69},
 year = {2004}
}

@misc{das2026nexusagenticframework,
      title={{Nexus} : {An} Agentic Framework for Context-Aware Time Series Forecasting}, 
      author={Sarkar Snigdha Sarathi Das and Palash Goyal and Mihir Parmar and Nanyun Peng and Vishy Tirumalashetty and Chun-Liang Li and Rui Zhang and Jinsung Yoon and Tomas Pfister},
      year={2026},
      eprint={2605.14389},
      archivePrefix={arXiv},
      primaryClass={cs.AI},
      url={https://arxiv.org/abs/2605.14389}, 
}

@inproceedings{gruver2023large,
 author = {Nate Gruver and
                  Marc Finzi and
                  Shikai Qiu and
                  Andrew Gordon Wilson},
 booktitle = {Proc. of NeurIPS},
 title = {Large Language Models Are Zero-shot Time Series Forecasters},
 year = {2023}
}

@inproceedings{agtimeseries,
 author = {Shchur, Oleksandr and Turkmen, Caner and Erickson, Nick and Shen, Huibin and Shirkov, Alexander and Hu, Tony and Wang, Yuyang},
 booktitle = {Proc. of AutoML},
 title = {{AutoGluon-TimeSeries}: {AutoML} for Probabilistic Time Series Forecasting},
 year = {2023}
}

@book{hyndman2021forecasting,
 author = {Hyndman, R.J. and Athanasopoulos, G.},
 isbn = {9780987507136},
 publisher = {OTexts},
 title = {Forecasting: Principles and Practice},
 year = {2021}
}

@misc{yan_moiraiagent_2026,
 author = {Yan, Hanshu and Pham, Hong-Quang and Aksu, Ibrahim Taha and Liew, Jun Hao and Xiong, Caiming and Savarese, Silvio and Sahoo, Doyen and Li, Junnan},
 howpublished = {Salesforce AI Research Blog},
 note = {Blog post, January 14, 2026},
 title = {{MoiraiAgent}: An Agentic Framework for Context-Aware Time-Series Forecasting},
 year = {2026},
 url={https://www.salesforce.com/blog/moiraiagent/}
}

@article{wang2023forecast,
 author = {Wang, Xiaoqian and Hyndman, Rob J and Li, Feng and Kang, Yanfei},
 journal = {International Journal of Forecasting},
 number = {4},
 pages = {1518--1547},
 publisher = {Elsevier},
 title = {Forecast combinations: An over 50-year review},
 volume = {39},
 year = {2023}
}

@inproceedings{chen2023evoprompting,
 author = {Angelica Chen and
                  David Dohan and
                  David R. So},
 booktitle = {Proc. of NeurIPS},
 title = {{EvoPrompting}: Language Models for Code-Level Neural Architecture Search},
 year = {2023}
}

@misc{novikov2025alphaevolvecodingagentscientific,
      title={{AlphaEvolve}: A coding agent for scientific and algorithmic discovery}, 
      author={Alexander Novikov and Ngân Vũ and Marvin Eisenberger and Emilien Dupont and Po-Sen Huang and Adam Zsolt Wagner and Sergey Shirobokov and Borislav Kozlovskii and Francisco J. R. Ruiz and Abbas Mehrabian and M. Pawan Kumar and Abigail See and Swarat Chaudhuri and George Holland and Alex Davies and Sebastian Nowozin and Pushmeet Kohli and Matej Balog},
      year={2025},
      eprint={2506.13131},
      archivePrefix={arXiv},
      primaryClass={cs.AI},
      url={https://arxiv.org/abs/2506.13131}, 
}

@misc{deepseekai2026deepseekv4,
      author = {DeepSeek-AI},
      title = {{DeepSeek-V4}: Towards Highly Efficient Million-Token Context Intelligence},
      year={2026},
      eprint={2606.19348},
      archivePrefix={arXiv},
      primaryClass={cs.CL},
      url={https://arxiv.org/abs/2606.19348},
}

@misc{xiaomimimoteam2026mimov25,
 archiveprefix = {arXiv},
 author = {{Xiaomi MiMo Team} and Anqi Liu and Aoxin Ma and Bo Chen and Bo Yang and Chen Wang and Chen Zhang and Chengda Tang and Chengwei Wang and Chiheng Lou and Depeng Yan and Fuli Luo and Gang Wang and Hailin Zhang and Jiale Sun and Kang Zhou and Rui Huang and Shaohui Liu and Shen Huang and Shijie Cao and Shuaishuai Fan and Tianling Zhou and Xiangwei Deng and Xueyang Xie and Xuli Wang and Yingchun Lai and Yu Yang and Yuan Zhang and Zhen Tang and Zhonghua Deng and Zihan Jiang},
 title = {Full-Pipeline Inference Optimization for {MiMo-V2}.5 Series: Pushing Hybrid {SWA} Efficiency to the Limit},
      year={2026},
      eprint={2607.13095},
      archivePrefix={arXiv},
      primaryClass={cs.AR},
      url={https://arxiv.org/abs/2607.13095}, 
}

@misc{qwen3.5,
 author = {{Qwen Team}},
 title = {{Qwen3.5}: Towards Native Multimodal Agents},
 year = {2026},
 url = {https://qwen.ai/blog?id=qwen3.5}
}

@inproceedings{ioffe2010improved,
 address = {USA},
 author = {Ioffe, Sergey},
 booktitle = {Proceedings of the 2010 IEEE International Conference on Data Mining},
 doi = {10.1109/ICDM.2010.80},
 isbn = {9780769542560},
 numpages = {10},
 pages = {246–255},
 publisher = {IEEE Computer Society},
 series = {ICDM '10},
 title = {Improved Consistent Sampling, Weighted Minhash and {L1} Sketching},
 year = {2010}
}

@article{gower1971general,
 author = {J. C. Gower},
 issn = {0006341X, 15410420},
 journal = {Biometrics},
 number = {4},
 pages = {857--871},
 publisher = {International Biometric Society},
 title = {A General Coefficient of Similarity and Some of Its Properties},
 volume = {27},
 year = {1971}
}

@inproceedings{vllm,
 author = {Woosuk Kwon and Zhuohan Li and Siyuan Zhuang and Ying Sheng and Lianmin Zheng and Cody Hao Yu and Joseph E. Gonzalez and Hao Zhang and Ion Stoica},
 booktitle = {Proceedings of the ACM SIGOPS 29th Symposium on Operating Systems Principles},
 title = {Efficient Memory Management for Large Language Model Serving with {PagedAttention}},
 year = {2023}
}

@article{cawley2010on_overfitting,
 author = {Gavin C. Cawley and Nicola L. C. Talbot},
 journal = {JMLR},
 number = {70},
 pages = {2079--2107},
 title = {On Over-fitting in Model Selection and Subsequent Selection Bias in Performance Evaluation},
 volume = {11},
 year = {2010}
}

@inproceedings{caruana2006getting_the_most,
 author = {Caruana, Rich and Munson, Art and Niculescu-Mizil, Alexandru},
 booktitle = {Sixth International Conference on Data Mining (ICDM'06)},
 doi = {10.1109/ICDM.2006.76},
 number = {},
 pages = {828-833},
 title = {Getting the Most Out of Ensemble Selection},
 volume = {},
 year = {2006}
}

@article{tashman2000out_of_sample,
 author = {Leonard J. Tashman},
 doi = {https://doi.org/10.1016/S0169-2070(00)00065-0},
 issn = {0169-2070},
 journal = {International Journal of Forecasting},
 note = {The M3- Competition},
 number = {4},
 pages = {437-450},
 title = {Out-of-sample tests of forecasting accuracy: An analysis and review},
 volume = {16},
 year = {2000}
}

@article{hyndman2008automatic,
 author = {Hyndman, Rob J. and Khandakar, Yeasmin},
 doi = {10.18637/jss.v027.i03},
 journal = {Journal of Statistical Software},
 number = {3},
 pages = {1-22},
 title = {Automatic Time Series Forecasting: The forecast Package for {R}},
 volume = {27},
 year = {2008}
}

@article{fiorucci2016models_for_optimising,
 author = {Jose A. Fiorucci and Tiago R. Pellegrini and Francisco Louzada and Fotios Petropoulos and Anne B. Koehler},
 doi = {https://doi.org/10.1016/j.ijforecast.2016.02.005},
 issn = {0169-2070},
 journal = {International Journal of Forecasting},
 number = {4},
 pages = {1151-1161},
 title = {Models for optimising the theta method and their relationship to state space models},
 volume = {32},
 year = {2016}
}

@inproceedings{godahewa2021monash,
 author = {Godahewa, Rakshitha and Bergmeir, Christoph and Webb, Geoffrey I. and Hyndman, Rob J. and Montero-Manso, Pablo},
 booktitle = {Proc. of NeurIPS},
 title = {Monash Time Series Forecasting Archive},
 year = {2021}
}

@misc{kelly2023uci,
 author = {Kelly, Markelle and Longjohn, Rachel and Nottingham, Kolby},
 howpublished = {\url{https://archive.ics.uci.edu}},
 title = {The {UCI} {Machine Learning Repository}},
 year = {2023}
}

@inbook{goldberger1991heartrate,
 address = {New York, NY},
 author = {Goldberger, Ary L.
  and Rigney, David R.},
 booktitle = {Theory of Heart: Biomechanics, Biophysics, and Nonlinear Dynamics of Cardiac Function},
 doi = {10.1007/978-1-4612-3118-9_22},
 isbn = {978-1-4612-3118-9},
 pages = {583--605},
 publisher = {Springer New York},
 title = {Nonlinear Dynamics at the Bedside},
 year = {1991}
}

@article{miller2020bdg2,
 author = {Miller, Clayton and Kathirgamanathan, Anjukan and Picchetti, Bianca and Arjunan, Pandarasamy and Park, June Young and Nagy, Zoltan and Raftery, Paul and Hobson, Brodie W. and Shi, Zixiao and Meggers, Forrest},
 doi = {10.1038/s41597-020-00712-x},
 issn = {2052-4463},
 journal = {Scientific Data},
 number = {1},
 publisher = {Springer Science and Business Media LLC},
 title = {The Building Data Genome Project 2, energy meter data from the {ASHRAE} Great Energy Predictor {III} competition},
 volume = {7},
 year = {2020}
}

@inproceedings{su2019omnianomaly,
 author = {Ya Su and
               Youjian Zhao and
               Chenhao Niu and
               Rong Liu and
               Wei Sun and
               Dan Pei},
 booktitle = {Proceedings of the 25th {ACM} {SIGKDD} International Conference on
               Knowledge Discovery {\&} Data Mining, {KDD} 2019, Anchorage, AK, USA,
               August 4-8, 2019},
 doi = {10.1145/3292500.3330672},
 pages = {2828--2837},
 publisher = {{ACM}},
 title = {Robust Anomaly Detection for Multivariate Time Series through Stochastic
               Recurrent Neural Network},
 year = {2019}
}

@misc{newman2015camels,
 author = {Newman, Andrew J. and
                  Sampson, Kevin and
                  Clark, Martyn and
                  Bock, A. and
                  Viger, Roland and
                  Blodgett, D. and
                  Addor, Nans and
                  Mizukami, M.},
 doi = {10.5065/D6MW2F4D},
 publisher = {Zenodo},
 title = {{CAMELS}: {Catchment Attributes} and {MEteorology} for
                   {Large-sample Studies}
                  },
 version = {1.2},
 year = {2022},
 howpublished={Zenodo},
 url={https://doi.org/10.5065/D6MW2F4D}
}

@article{addor2017camels,
 author = {Addor, Nans and Newman, Andrew J. and Mizukami, Naoki and Clark, Martyn P.},
 doi = {10.5194/hess-21-5293-2017},
 journal = {Hydrology and Earth System Sciences},
 number = {10},
 pages = {5293--5313},
 title = {The {CAMELS} data set: catchment attributes and meteorology for large-sample studies},
 volume = {21},
 year = {2017}
}

@misc{rieth2017tep,
 author = {Rieth, Cory A. and Amsel, Ben D. and Tran, Randy and Cook, Maia B.},
 doi = {10.7910/DVN/6C3JR1},
 publisher = {Harvard Dataverse},
 title = {Additional {Tennessee Eastman} Process Simulation Data for Anomaly Detection Evaluation},
 version = {V1},
 year = {2017},
 howpublished={Harvard Dataverse},
 url={https://doi.org/10.7910/DVN/6C3JR1}
}

@misc{mbouopda2023groundwater,
 author = {Mbouopda, Michael Franklin and
                  Guyet, Thomas and
                  Labroche, Nicolas and
                  Henriot, Abel},
 doi = {10.5281/zenodo.7193812},
 publisher = {Zenodo},
 title = {{FrenchPiezo}: the {French} mainland groundwater level multivariate time series},
 year = {2022},
 howpublished={Zenodo},
 url={https://doi.org/10.5281/zenodo.7193812}
}

@misc{clerc2026towie,
 author = {Clerc, Alex and
                  Lingkan, Elizabeth},
 doi = {10.5281/zenodo.20204946},
 publisher = {Zenodo},
 title = {{Hill of Towie} wind farm open dataset},
 version = {2.0.0},
 year = {2026},
 howpublished={Zenodo},
 url={https://doi.org/10.5281/zenodo.20204946}
}

@misc{ntafalias2024greekwind,
 author = {Ntafalias, Aristotelis and
                  Visvardi, Sofia and
                  Weißenfeld, Axel},
 doi = {10.5281/zenodo.14546480},
 publisher = {Zenodo},
 title = {Six-Month Monitoring Dataset from a 10-Turbine
                   Onshore Wind Farm in {Greece}
                  },
 year = {2024},
 url={https://doi.org/10.5281/zenodo.14546480},
 howpublished={Zenodo}
}

@misc{duc2022smarteole,
 author = {Thomas Duc and
                  Eric Simley},
 doi = {10.5281/zenodo.7342466},
 publisher = {Zenodo},
 title = {{SMARTEOLE} Wind Farm Control open dataset},
 version = {1.0},
 year = {2022},
 url={https://doi.org/10.5281/zenodo.7342466},
 howpublished={Zenodo}
}

@misc{bashir2023mesadelsol,
 author = {Bashir, A and Leap, C and Blumenthal, A and Estrada, T and Bidram, A and Martinez-Ramon, M and Abdullah, M},
 journal = {Dryad},
 title = {Power, voltage, frequency and temperature dataset from {Mesa Del Sol} microgrid},
 year = {2023},
 url={https://doi.org/10.5061/dryad.fqz612jzb},
 howpublished={Dryad}
}

@book{eiben2015introduction,
title = "Introduction to Evolutionary Computing",
author = "A.E. Eiben and J.E. Smith",
edition = {2nd},
year = "2015",
doi = "10.1007/978-3-662-44874-8",
language = "English",
isbn = "9783662448731",
series = "Natural Computing Series",
publisher = "Springer",
}

@misc{wang2026rethinking,
      title={Rethinking the Evaluation of Harness Evolution for Agents}, 
      author={Yike Wang and Huaisheng Zhu and Zhengyu Hu and Yige Yuan and Zhengyu Chen and Shakti Senthil and Hannaneh Hajishirzi and Yulia Tsvetkov and Noah A. Smith and Pradeep Dasigi and Teng Xiao},
      year={2026},
      eprint={2607.12227},
      archivePrefix={arXiv},
      primaryClass={cs.AI},
      url={https://arxiv.org/abs/2607.12227}, 
}

@misc{xia2026rrsi,
      title={{RRSI}: {Regularized} Recursive Self-Improvement of Agent Harnesses}, 
      author={Peng Xia and Rujun Han and Zifeng Wang and Yanfei Chen and Yufan Zhuang and Yoonho Lee and Chengsong Huang and Han Yu and Zhongying CuiZhu and Yifei Ming and Huaxiu Yao and Burak Gokturk and Tomas Pfister and Chen-Yu Lee},
      year={2026},
      eprint={2609.24972},
      archivePrefix={arXiv},
      primaryClass={cs.LG},
      url={https://arxiv.org/abs/2609.24972}, 
}
\bibliographystyle{icml2027}

\clearpage
\appendix
\onecolumn
\appendixcover

\section{Notation}
\label{app:notation}

Table~\ref{tab:notation} lists every symbol used in the paper, grouped by the object it describes. Scalars and indices are italic, vectors are bold lowercase, matrices and sequences are bold uppercase, and sets are calligraphic. A hat marks a forecast, a bar a task average, and a star an optimum.

\newcommand{\grouphead}[1]{\addlinespace[3pt]\multicolumn{2}{@{}c@{}}{\textbf{#1}} \\*\addlinespace[2pt]\cmidrule{1-2}\addlinespace[2pt]}
\begin{small}
\begin{longtable}{@{}>{\raggedright\arraybackslash}p{0.34\linewidth} >{\raggedright\arraybackslash}p{0.62\linewidth}@{}}
\caption{Notation used in the paper.}\label{tab:notation}\\
\toprule
Symbol & Meaning \\
\midrule
\endfirsthead
\toprule
Symbol & Meaning \\
\midrule
\endhead
\bottomrule
\endlastfoot
\grouphead{Time series}
$\series_{1:T} \in \mathbb{R}^{T \times D}$ & History with context length $T$ and $D$ target variates; $D = 1$ is a univariate series \\
$\series_{T+1:T+H}$ & Future to predict over the horizon $H$ \\
$\fc_{T+1:T+H}$ & Forecast, a set of quantiles with the median as point forecast \\
$\series^{(i)} \in \mathbb{R}^{L \times D}$, $\series^{(i,d)}$ & Full history of item $i$ with last observation $L$; its variate $d$ \\
$\fc^{(i)}$, $\fc^{(i,d)}$ & Forecast of item $i$ by one member; its variate $d$ \\
$I$, $\sset$ & Items per task; the series set of a task after expansion, $|\sset| = I \cdot D$ \\
\midrule
\grouphead{Tasks and benchmarks}
$\tau$, $H_{\tau}$ & Task (dataset, horizon, series, metric); its horizon \\
$\bench$, $|\bench|$ & Benchmark, a finite set of tasks; number of tasks \\
$\bench^{\val}$, $\bench^{\test}$ & Benchmark under the validation split and under the test split \\
\midrule
\grouphead{Generalist and specialists}
$\gen$, $\theta$ & Generalist and its frozen pretrained parameters, from which every specialist is post-trained \\
$\corpus$, $\corpus_k \subseteq \corpus$ & Post-training corpus of datasets; dataset subset of specialist $k$ \\
$\eta_k$, $s_k$ & Learning rate and number of post-training steps of specialist $k$ \\
$\conf{k} = (\corpus_k, \eta_k, s_k)$ & Configuration of specialist $k$ \\
$\theta_k = \FT(\theta;\, \conf{k})$, $\spec{k}$ & Parameters and model of specialist $k$ \\
\midrule
\grouphead{Portfolios and ensembles}
$K$, $K_{\max}$ & Number of specialists in a portfolio; cap on $K$ \\
$P = \{\conf{1}, \dots, \conf{K}\}$, $\port$ & Portfolio (generalist implicit); portfolio space \\
$\hport{freq}$, $\hport{dom}$ & Heuristic portfolios, one specialist per sampling frequency or per domain \\
$\boldsymbol{w}^{\tau}$, $w^{\tau}_k$ & Ensemble weights on task $\tau$, nonnegative and summing to one over the $K + 1$ members; weight of member $k$, which runs at inference only if $w^{\tau}_k > 0$ \\
$\fc_{k,\tau}$, $\fc_{\ens} = \sum_{k=0}^{K} w^{\tau}_k \fc_{k,\tau}$ & Forecast of member $k$ on task $\tau$; ensemble forecast \\
$\wbar_k = \frac{1}{|\bench|} \sum_{\tau} w^{\tau}_k$ & Task-average weight of member $k$ \\
$\route \in \mathbb{R}^{|\bench| \times (K+1)}$ & Routing matrix; row $\tau$ is $\boldsymbol{w}^{\tau}$ \\
\midrule
\grouphead{Rolling windows inside a task}
$n$, $N$ & Window index; number of windows \\
$T_n$ & Cutoff of window $n$; weights are fit on $\series_{T_n-H+1:T_n}$ and tested on $\series_{T_n+1:T_n+H}$ \\
$\boldsymbol{w}^{\tau,n}$, $\fc_{k,\tau,n}$ & Weights and forecast of member $k$ on window $n$, where the weight of member $k$ is the fraction of the first $J^{\star}$ greedy picks that chose it; task values are means over $n$ \\
$e^{\tau,n}_{\val}$, $e^{\tau,n}_{\test}$, $e^{\tau}_{\val}$, $e^{\tau}_{\test}$ & Validation and test error of window $n$; their means over the $N$ windows \\
$j$, $J$, $J^{\star}$, $k_j$ & Greedy step, number of steps, step with the lowest running error, member picked at step $j$ \\
$\varepsilon_j$ & Running error of the greedy average after $j$ picks \\
\midrule
\grouphead{Metrics and skill}
$m$, $\metrics$, $m^{\star}$ & Metric; all metrics of a benchmark; primary metric \\
$e_m(f, \tau)$ & Error of forecaster $f$ on task $\tau$ under $m$ \\
$b$, $\refport$ & Reference forecaster; reference portfolio of the optimization \\
$\skill{m}{f}{b, \bench}$ & Skill score of $f$ over $\bench$ against $b$ under $m$, in percent, higher is better \\
\midrule
\grouphead{Search loop}
$r$, $\rmax$ & Round; budget in rounds \\
$P_r$ & Portfolio proposed in round $r$ \\
$\hist_r$ & State of the search held in the database \\
$\repA_i$, $\repS_i$ & Analyst diagnosis of $P_i$; strategist rationale and predictions for $P_i$ \\
$\pi_{\mathrm{A}}$, $\pi_{\mathrm{S}}$ & Analyst and strategist LLM calls \\
$\beta_m$, $\xi$, $\alpha_r$ & Best accepted skill score under $m$, acceptance margin, and whether $P_r$ passes the acceptance rule \\
$\pi_{\mathrm{greedy}}$, $\pi_{\mathrm{rand}}$, $\pi_{\mathrm{evo}}$ & LLM-free greedy, random, and evolutionary search baselines \\
$\mathcal{Z}$, $\mu$, $p_{\mathrm{c}}$, $\lambda$ & Population of evolutionary search, its maximum size, the crossover probability, and the uniform draw compared with it \\
$P^{a}$, $P^{b}$, $P^{-}$ & Parents of a crossover; member of $\mathcal{Z}$ with the lowest $S(P)$ \\
$\mathcal{V}$, $P_{\mathrm{lead}}$, $Q$ & Set of portfolios already evaluated; accepted candidate with the highest $S(P)$, which greedy search mutates; proposed portfolio before the check that it is not in $\mathcal{V}$ \\
$\mathcal{G}_s$, $\mathcal{G}_\eta$, $u$, $\gamma$ & step grid, learning-rate grid, size of a drawn dataset subset, scaling factor \\$\best = \arg\max_{r \le \rmax} S(P_r)$ & Output of the search \\
\midrule
\grouphead{Portfolio similarity between runs $A$ and $B$}
$\corpus^{A}_i$, $K^{A}$, $\boldsymbol{w}^{A,\tau}$, $\wbar^{A}_i$ & Dataset subset, specialist count, per-task weights, and task-average weight of member $i$ in run $A$ \\
$J(\corpus_i, \corpus_j)$ & Jaccard similarity of two dataset subsets \\
$\mker(i, j)$ & Member kernel \\
$\langle \wbar^{A}, \wbar^{B} \rangle_{\mker}$, $\lVert \wbar^{A} \rVert_{\mker}$ & Kernel-weighted inner product and norm of weight vectors \\
$\mass^{A}_d = \sum_{i : d \in \corpus^{A}_i} \wbar^{A}_i$ & Dataset mass of run $A$ on dataset $d$ \\
$\ovs(A, B)$ & Specialist overlap (cosine of the task-average weights under $\mker$) \\
$\ovd(A, B)$ & Dataset overlap (shared mass divided by combined mass) \\
$\ovt(A, B)$ & Task-routing overlap (mean over tasks of the cosine of the per-task weights under $\mker$) \\
\midrule
\grouphead{Compute estimate (Appendix~\ref{app:cost})}
$|\theta|$, $\ell_{\mathrm{train}}$, $\ell_{\mathrm{inf}}$ & Parameter count of the generalist; tokens per series in post-training and at inference \\
$F$ & Number of validation forecasts of a benchmark \\
\end{longtable}
\end{small}

\section{Ensemble Selection under Rolling-Window Multivariate Evaluation}
\label{app:ensemble}

This appendix specifies how the ensemble weights are fit (Algorithm~\ref{alg:ensemble-val}) and how a portfolio forecasts with fixed weights (Algorithm~\ref{alg:ensemble-test}). Chroma \citep{kayaalp2026testtime} takes both from the \texttt{GreedyEnsemble} of \texttt{AutoGluon} \citep{agtimeseries}, which handles one target series per item and, in its default setting, one evaluation window. We re-implement the same greedy selection \citep{caruana2004ensemble} for the multivariate rolling-window tasks of our benchmarks, with the selection rule and scorers of \texttt{AutoGluon} unchanged, so that it coincides with the stock \texttt{GreedyEnsemble} on a univariate task with one window.

\textbf{Setup.~} Each item of a task is expanded into its $D$ variates, and Algorithm~\ref{alg:forecast} states how a multivariate and a univariate member read an item. The validation block of a window is the temporal holdout of Section~\ref{sec:background}. Every \texttt{CB-II} task has $N = 1$; \texttt{fev-bench-mini} declares $N$ per task.

\begin{algorithm}[!htb]
\caption{\textsc{Forecast}: forecast of one item by one member}
\label{alg:forecast}
\begin{algorithmic}[1]
\Procedure{Forecast}{$f_{\theta}$, $\series^{(i)}_{1:T}$} \Comment{$\series^{(i)}_{1:T} \in \mathbb{R}^{T \times D}$: all $D$ columns of item $i$}
    \If{$f_{\theta}$ is multivariate}
        \State $\fc^{(i)} \gets f_{\theta}(\series^{(i)}_{1:T})$ \Comment{one call reads all $D$ columns and returns all $D$ forecasts}
    \Else
        \State $\fc^{(i,d)} \gets f_{\theta}(\series^{(i,d)}_{1:T})$ for $d = 1, \dots, D$ \Comment{$D$ calls, each reads and returns one column}
    \EndIf
    \State \Return $\fc^{(i)} = [\fc^{(i,1)}, \dots, \fc^{(i,D)}]$
\EndProcedure
\end{algorithmic}
\end{algorithm}

\begin{algorithm}[!htb]
\caption{Greedy ensemble selection on the validation windows of task $\tau$}
\label{alg:ensemble-val}
\begin{algorithmic}[1]
\Require members $f_{\theta_0}, \dots, f_{\theta_K}$; task $\tau$ with $I$ items, $D$ variates, horizon $H$, last observation $L$, $N$ windows, primary metric $m^{\star}$; number of greedy steps $J$
\State $\sset \gets \{\series^{(i,d)} : i = 1, \dots, I,\; d = 1, \dots, D\}$ \Comment{one series per item and variate; $|\sset| = I \cdot D$} \label{ln:expand}
\For{$n = 1, \dots, N$}
    \State $T_n \gets L - (N - n + 1)H$ \Comment{cutoff of window $n$}
    \For{$k = 0, \dots, K$}
        \For{$i = 1, \dots, I$}
            \State $\fc^{(i)}_{k,\tau,n} \gets$ \Call{Forecast}{$f_{\theta_k}$, $\series^{(i)}_{1:T_n-H}$}
        \EndFor
    \EndFor
    \State $\fc_{\ens} \gets \boldsymbol{0}$
    \For{$j = 1, \dots, J$} \Comment{greedy selection with replacement}
        \State $k_j \gets \arg\min_{k} e_{m^{\star}}\big(\tfrac{j-1}{j}\fc_{\ens} + \tfrac{1}{j}\fc_{k,\tau,n},\, \series_{T_n-H+1:T_n}\big)$ \Comment{pooled over series}
        \State $\fc_{\ens} \gets \tfrac{j-1}{j}\fc_{\ens} + \tfrac{1}{j}\fc_{k_j,\tau,n}$ \Comment{running average of the forecasts}
        \State $\varepsilon_j \gets e_{m^{\star}}(\fc_{\ens},\, \series_{T_n-H+1:T_n})$ \Comment{running error after $j$ picks}
    \EndFor
    \State $J^{\star} \gets \arg\min_{j \le J} \varepsilon_j$ \Comment{stop at the lowest running error}
    \State $e^{\tau,n}_{\val} \gets \varepsilon_{J^{\star}}$ \Comment{validation error of window $n$}
    \vspace{2pt}
    \State $w^{\tau,n}_k \gets |\{j \le J^{\star} : k_j = k\}| \,/\, J^{\star}$ for $k = 0, \dots, K$ \Comment{fraction of picks}
\EndFor
\State \Return $\{\boldsymbol{w}^{\tau,n}\}_{n=1}^{N}$, $\; \boldsymbol{w}^{\tau} = \frac{1}{N}\sum_n \boldsymbol{w}^{\tau,n}$, $\; e^{\tau}_{\val} = \frac{1}{N}\sum_n e^{\tau,n}_{\val}$
\end{algorithmic}
\end{algorithm}

\begin{algorithm}[!htb]
\caption{Weighted ensemble forecast on the test windows of task $\tau$}
\label{alg:ensemble-test}
\begin{algorithmic}[1]
\Require members $f_{\theta_0}, \dots, f_{\theta_K}$; task $\tau$ as in Algorithm~\ref{alg:ensemble-val}; metric $m$; weights $\{\boldsymbol{w}^{\tau,n}\}_{n=1}^{N}$ from Algorithm~\ref{alg:ensemble-val}
\State $\sset \gets \{\series^{(i,d)} : i = 1, \dots, I,\; d = 1, \dots, D\}$
\For{$n = 1, \dots, N$}
    \State $T_n \gets L - (N - n + 1)H$ \Comment{cutoff of window $n$}
    \For{$k$ with $w^{\tau,n}_k > 0$} \Comment{only weighted members run}
        \For{$i = 1, \dots, I$}
            \State $\fc^{(i)}_{k,\tau,n} \gets$ \Call{Forecast}{$f_{\theta_k}$, $\series^{(i)}_{1:T_n}$}
        \EndFor
    \EndFor
    \State $e^{\tau,n}_{\test} \gets e_{m}\big(\sum_{k} w^{\tau,n}_k\, \fc_{k,\tau,n},\, \series_{T_n+1:T_n+H}\big)$ \Comment{weights reused}
\EndFor
\State \Return $e^{\tau}_{\test} = \frac{1}{N}\sum_n e^{\tau,n}_{\test}$
\end{algorithmic}
\end{algorithm}

\textbf{Fitting the weights.~} Each window receives its own greedy run on the pooled $I \cdot D$ series of its validation block (Algorithm~\ref{alg:ensemble-val}). Every step adds, with replacement, the member whose inclusion in the running average most reduces the primary error $e_{m^{\star}}$. We use $J = 100$ steps and stop at the step $J^{\star}$ with the lowest running error. The running average after $J^{\star}$ picks equals the weighted sum $\sum_{k} w^{\tau,n}_k \fc_{k,\tau,n}$ with $w^{\tau,n}_k$ the fraction of picks of member $k$, so the weights $\boldsymbol{w}^{\tau,n}$ over the $K + 1$ members are nonnegative, sum to one, and are sparse. The validation error $e^{\tau,n}_{\val}$ scores this sum on the block the weights were fit on.

\textbf{What the search reads.~} During the search, Auto-Chroma evaluates each proposed portfolio $P_r$ with Algorithm~\ref{alg:ensemble-val} on $\bench^{\val}$. The task errors $e^{\tau}_{\val}$ give the objective $S(P_r) = \sum_{m \in \metrics} \skill{m}{P_r}{\refport, \bench^{\val}}$ (Eq.~\ref{eq:objective}). The task weights $\boldsymbol{w}^{\tau}$ form the rows of the routing matrix $\route_r$, which enters the history $\hist_r$ read by the analyst and the strategist. Under multi-window evaluation, $\boldsymbol{w}^{\tau}$ is the mean of the per-window weight vectors and is a descriptive summary of the member contributions on task $\tau$; under single-window evaluation, it coincides with the fitted weights of the task.

\textbf{Forecasting.~} Every portfolio forecasts each test task with Algorithm~\ref{alg:ensemble-test}: window $n$ of each test task is forecast by the members with $w^{\tau,n}_k > 0$ from the full context $\series_{1:T_n}$ and combined with the stored $\boldsymbol{w}^{\tau,n}$ of the same window. The weights are never refit on test data, and only weighted members run, which is what makes the portfolio test-time efficient.

\section{Experiment Details}
\label{app:experiments}\label{app:tables}

This appendix gives the details that the experiments of Section~\ref{sec:experiments} share: the experiment setup (Appendix~\ref{app:setup}) and the formal definitions of the portfolio similarities (Appendix~\ref{app:similarity}).

\subsection{Experiment Setup}
\label{app:setup}

\textbf{Chroma-4M and Chronos-Bolt-Tiny.~} Both univariate models instantiate the Chronos-Bolt architecture \citep{ansari_chronos_2024} at 4.4M \citep{kayaalp2026testtime} and 8.7M parameters, respectively. We use the public checkpoint of Chronos-Bolt-Tiny, whereas no pretrained checkpoint of Chroma-4M is publicly available, so we pretrain it from scratch following \citet{ansari_chronos_2024}. Post-training follows the protocol of \citet{kayaalp2026testtime}: each specialist is initialized from its generalist and differs from the other specialists only in its dataset subset $\corpus_k$, learning rate $\eta_k$, and step count $s_k$. We optimize with AdamW (weight decay $0.1$, $\beta = (0.9, 0.98)$) and gradient clipping at $1.0$, with a batch of 256 series, a context length of 2048, and a prediction length of 64; the learning rate decays linearly from $\eta_k$ to zero over $s_k$ steps without warmup. Each variate of a multivariate item is treated as an independent univariate series, so that no covariates reach the model. The specialists of the heuristic portfolios use $s_k = 1000$ and the default learning rate of the model, $\eta_k = 10^{-3}$ for Chroma-4M and $10^{-4}$ for Chronos-Bolt-Tiny.

\textbf{Chronos-2-Small.~} We use the public checkpoint of the multivariate model (27.9M parameters) of \citet{ansari_chronos-2_2025}. Its specialists share the optimizer, learning-rate schedule, context length, prediction length, and heuristic defaults above ($s_k = 1000$, $\eta_k = 10^{-5}$), but differ in the construction of training samples. A multivariate item forms one sample with all $D$ variates, and the covariate regime of each sample follows the pretraining recipe of Chronos-2 in two draws: with probability $0.5$, all variates remain targets; otherwise, each variate is designated a known-future covariate with probability $0.5$, subject to at most $\lfloor D/2 \rfloor$ covariates, and the remaining variates are the targets of the loss. A batch holds 256 target series.

\textbf{Corpora.~} The original corpus consists of the 44 datasets listed in Appendix~\ref{app:datasets}. It closely follows the training corpus of \citet{kayaalp2026testtime}, with three modifications: we exclude the datasets suspected of overlap with the evaluation benchmarks and those not publicly available, and we add nine multivariate datasets so that the corpus also covers the covariate regime of Chronos-2-Small. The original + downsampled corpus retains all 44 datasets and adds 168 downsampled datasets, derived from 36 of the 44 datasets with 1 to 12 per source dataset, for a total of 212.

\textbf{Heuristic portfolios.~} Following Chroma \citep{kayaalp2026testtime}, the frequency heuristic $\hport{freq}$ assigns one specialist per frequency band (sub-hourly, hourly, daily, weekly, and above weekly), and the domain heuristic $\hport{dom}$ assigns one specialist per domain (energy, retail, transport, weather, web, and various). On the original + downsampled corpus, we construct $\hport{freq}$ and $\hport{dom}$ over all 212 datasets under the same partition rule, where a downsampled dataset is assigned to the frequency band of its new frequency and to the domain of its source dataset. The validation reference $\refport$ is always $\hport{freq}$ on the original corpus, so that skill scores remain comparable across the two corpora.

\textbf{Orchestrator.~} Both agents run in the harness of Appendix~\ref{app:scaffolds}, with each call in a new session. The default orchestrator LLM is DeepSeek V4 Flash, and the LLM ablation uses MiMo v2.5 and Qwen3.5-27B. The former two are served through an API with a context of 1M tokens, whereas Qwen3.5-27B is quantized to FP8 and served locally with vLLM \citep{vllm} with a context of 180k tokens. A run proposes $\rmax = 40$ portfolios of at most $K_{\max} = 10$ specialists. A candidate is accepted if its skill score on at least one metric of $\metrics$ exceeds the best accepted value $\beta_m$ of that metric by more than a margin $\xi = 0.1$ percentage points, which filters improvements within evaluation noise. The leader is the accepted candidate with the highest $S(P)$ and serves as the reference of the next analyst report.

\textbf{Benchmarks and reference models.~} Each benchmark defines two leaderboard metrics $\metrics$, the first of which is the primary metric $m^{\star}$. \texttt{CB-II} comprises 27 tasks scored by the mean absolute scaled error (MASE) for point forecasts and the weighted quantile loss (WQL) for probabilistic forecasts, with one evaluation window per task. \texttt{fev-bench-mini} is the official subset of \texttt{fev-bench} provided by \texttt{fev} and comprises 20 tasks scored by the scaled quantile loss (SQL) and MASE, with several rolling windows per task. We follow the evaluation protocol of \citet{shchur_fev-bench_2025} and take the results of the reference models from the public repository of \texttt{fev}\footnote{\url{https://github.com/autogluon/fev}}, except for Chronos-2, which we re-evaluate with cross-learning disabled for a fair comparison with Chronos-2-Small.

\subsection{Portfolio Similarity}
\label{app:similarity}

This subsection defines the three similarities that compare the portfolios of different orchestrator LLMs in Section~\ref{sec:what-drives} (Figure~\ref{fig:llm-diversity}) and the portfolios of repeated runs in Appendix~\ref{app:repeats} (Figure~\ref{fig:solution-diversity}).

\textbf{Setup.~} Let $A$ and $B$ be the best portfolios of two runs on the same benchmark $\bench$ and the same forecasting model. Portfolio $A$ has members $i = 0, \dots, K^{A}$, where member $0$ is the generalist and member $i \ge 1$ is a specialist with dataset subset $\corpus^{A}_i \subseteq \corpus$. The validation split gives $A$ a routing matrix with rows $\boldsymbol{w}^{A,\tau}$, and we define the task-average weight of member $i$ as $\wbar^{A}_i = \frac{1}{|\bench|} \sum_{\tau \in \bench} w^{A,\tau}_i$, the mean of its ensemble weight over the tasks. Because the weights of every row $\boldsymbol{w}^{A,\tau}$ are nonnegative and sum to $1$, so are the task-average weights: $\wbar^{A}_i \ge 0$ and $\sum_i \wbar^{A}_i = 1$. All similarities see a specialist only through its dataset subset, and not through its learning rate or its step count.

\textbf{Member kernel.~} We compare two members with the kernel
\begin{equation}
\mker(i, j) =
\begin{cases}
J(\corpus_i, \corpus_j) = |\corpus_i \cap \corpus_j| \,/\, |\corpus_i \cup \corpus_j| & \text{if $i$ and $j$ are specialists,} \\
1 & \text{if $i$ and $j$ are the generalist,} \\
0 & \text{otherwise,}
\end{cases}
\label{eq:member-kernel}
\end{equation}
where $J$ is the Jaccard index. The Jaccard index is a positive semidefinite kernel on finite sets \citep{gower1971general}, and thus so is $\mker$.

\textbf{Specialist overlap.~} We compare two portfolios through the kernel-weighted product of their weight vectors,
\begin{equation}
\langle \wbar^{A}, \wbar^{B} \rangle_{\mker} = \sum_{i} \sum_{j} \wbar^{A}_i\, \wbar^{B}_j\, \mker(i, j),
\label{eq:raw-overlap}
\end{equation}
which is the expected kernel value of two members, one drawn from each portfolio with probabilities given by the weights. Because $\mker$ is positive semidefinite, Eq.~\ref{eq:raw-overlap} is an inner product, and $\lVert \wbar^{A} \rVert_{\mker} = \langle \wbar^{A}, \wbar^{A} \rangle_{\mker}^{1/2}$ is its norm. Because $\lVert \wbar^{A} \rVert_{\mker} < 1$ for any portfolio that spreads its weight over members with distinct dataset subsets, we report the cosine normalization, the \emph{specialist overlap}
\begin{equation}
\ovs(A, B) = \frac{\langle \wbar^{A}, \wbar^{B} \rangle_{\mker}}{\lVert \wbar^{A} \rVert_{\mker}\, \lVert \wbar^{B} \rVert_{\mker}} \in [0, 1].
\label{eq:specialist-overlap}
\end{equation}
The Cauchy--Schwarz inequality bounds it by $1$, and the nonnegative kernel values and weights bound it by $0$ from below. It equals $1$ when the two portfolios are the same weighted grouping of the datasets, and $0$ when every pair of weighted specialists has disjoint data and at most one portfolio weights the generalist.

\textbf{Dataset overlap.~} The dataset mass of $A$ on a dataset $d$ is the total weight of the specialists that were post-trained on it,
\begin{equation}
\mass^{A}_d = \sum_{i \,:\, d \in \corpus^{A}_i} \wbar^{A}_i,
\label{eq:dataset-mass}
\end{equation}
and the generalist adds no mass. The \emph{dataset overlap} is the weighted Jaccard index \citep{ioffe2010improved} of the two mass vectors, the mass that the two portfolios share divided by the mass that they cover together,
\begin{equation}
\ovd(A, B) = \frac{\sum_{d \in \corpus} \min\big(\mass^{A}_d,\, \mass^{B}_d\big)}{\sum_{d \in \corpus} \max\big(\mass^{A}_d,\, \mass^{B}_d\big)} \in [0, 1],
\label{eq:dataset-overlap}
\end{equation}
which reduces to the Jaccard index for binary vectors. The two measures are complementary. The dataset overlap depends on a portfolio only through its mass vector, so it does not see how the datasets are grouped into specialists: two portfolios that cover the same datasets with different partitions have $\ovd = 1$. The specialist overlap sees the grouping, but it is less sensitive to a dataset that only one portfolio covers.

\textbf{Task-routing overlap.~} Both measures above use the task-average weights $\wbar^{A}$, which are the mean over tasks of the per-task weights $\boldsymbol{w}^{A,\tau}$. The \emph{task-routing overlap} applies Eq.~\ref{eq:specialist-overlap} to the per-task weights instead and averages the cosine over tasks,
\begin{equation}
\ovt(A, B) = \frac{1}{|\bench|} \sum_{\tau \in \bench} \frac{\langle \boldsymbol{w}^{A,\tau}, \boldsymbol{w}^{B,\tau} \rangle_{\mker}}{\lVert \boldsymbol{w}^{A,\tau} \rVert_{\mker}\, \lVert \boldsymbol{w}^{B,\tau} \rVert_{\mker}} \in [0, 1],
\label{eq:routing-overlap}
\end{equation}
and it equals $1$ only if the two portfolios deploy the same weighted members on every task.

\section{Additional Results for the Experiments}
\label{app:rq-results}

This appendix gives additional results for the experiments of Section~\ref{sec:experiments}.

\subsection{Auto-Chroma against Heuristic Portfolios on Both Corpora}
\label{app:heuristics}

\begin{figure}[!htb]
    \centering
    \includegraphics[width=0.72\linewidth]{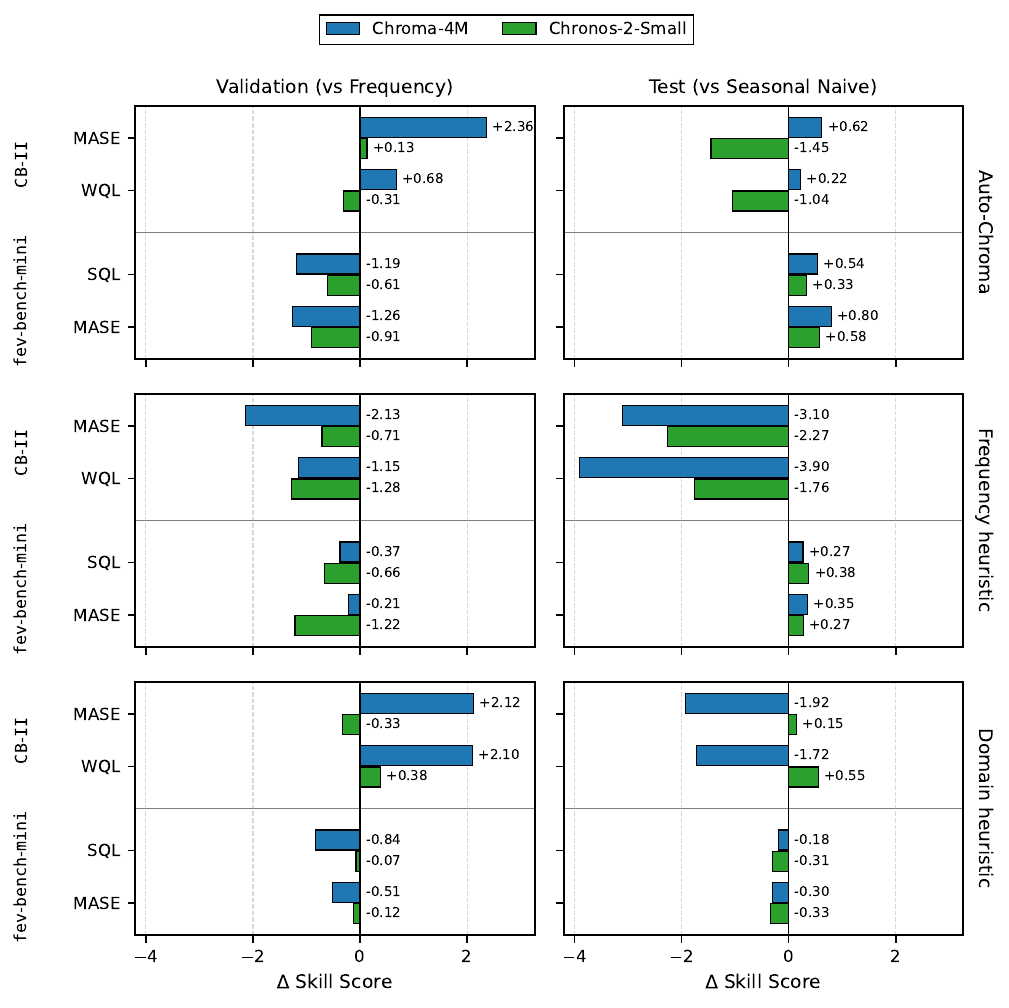}
    \caption{Skill score of a portfolio built on the original + downsampled corpus minus that of the same portfolio built on the original corpus, in validation (left) and on test (right), in percentage points, for the best Auto-Chroma portfolio (top), the frequency heuristic portfolio (middle), and the domain heuristic portfolio (bottom). A positive value means that the added data improved the portfolio.}
    \label{fig:downsample-deltas}
    \end{figure}
    
\begin{figure}[!htb]
    \centering
    \includegraphics[width=0.78\linewidth]{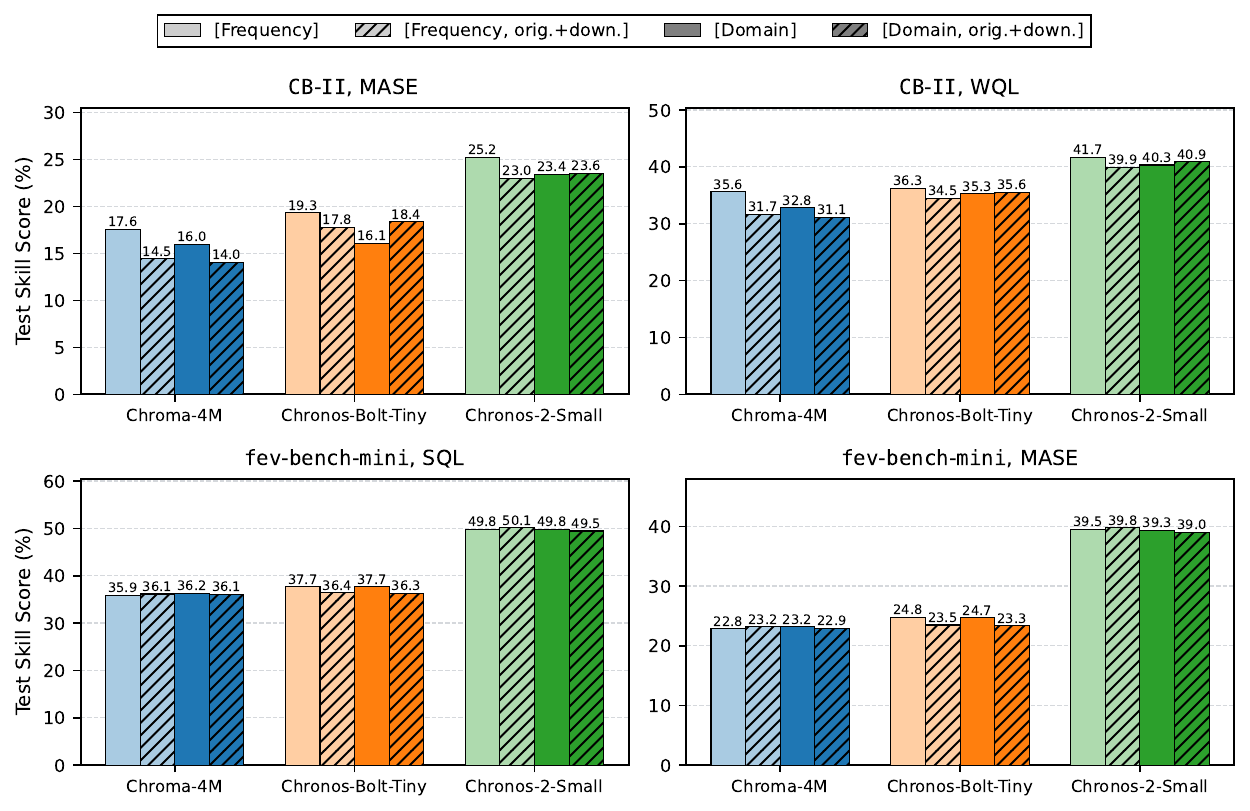}
    \caption{Test skill score against Seasonal Naive, in percent, of the frequency and domain heuristic portfolios of the three forecasting models, on both metrics of each benchmark. Colors mark the forecasting model (\textcolor{colC4M}{Chroma-4M}, \textcolor{colBolt}{Chronos-Bolt-Tiny}, \textcolor{colC2S}{Chronos-2-Small}); within a model, light bars are the frequency heuristic and dark bars the domain heuristic. Hatched bars, tagged orig.+down., are the portfolios built on the original + downsampled corpus; the others are built on the original corpus.}
    \label{fig:downsample-test-abs}
\end{figure}

\begin{figure}[!htb]
\centering
\includegraphics[width=0.85\linewidth]{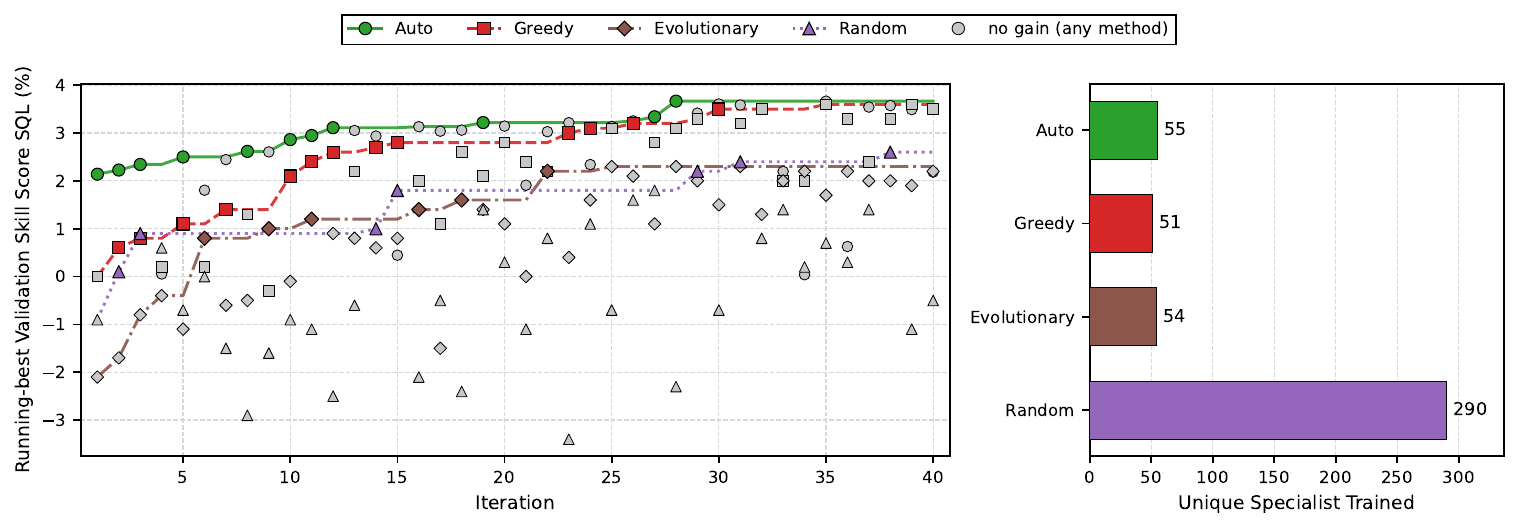}
\caption{Auto-Chroma against greedy, evolutionary, and random search for Chronos-2-Small on \texttt{fev-bench-mini}. Panels and markers follow Figure~\ref{fig:search-chroma}.}
\label{fig:search-c2s}
\end{figure}

This subsection complements Section~\ref{sec:benchmark-results} with the sensitivity of the heuristic portfolios and of the Auto-Chroma portfolio to the post-training corpus, in validation and on test. Specifically, for Chroma-4M and Chronos-2-Small, we construct the heuristic portfolios and run Auto-Chroma on the original + downsampled corpus as described in Appendix~\ref{app:setup}, and we measure how the performance of each portfolio changes when the downsampled data enter the post-training corpus. The goal is to examine how sensitive each kind of portfolio is to the composition of the corpus: a heuristic portfolio keeps its fixed partition rule, so the added data are assigned to its specialists whether or not they help, whereas Auto-Chroma adaptively partitions the post-training data thanks to the evaluation feedback of each round. Figure~\ref{fig:downsample-deltas} reports, for each portfolio and metric, the change in skill score from the original corpus to the original + downsampled corpus, so that a positive value means that the added data improved the portfolio.

\textbf{Heuristic portfolios.~} On the original corpus, the domain heuristic is below the frequency heuristic in validation on every metric of both benchmarks, which is why the frequency heuristic serves as the reference portfolio. Adding the downsampled data mostly degrades the heuristic portfolios (Figure~\ref{fig:downsample-deltas}, middle and bottom). In validation, the frequency heuristic loses in all eight cases and the domain heuristic in five of eight, and no heuristic portfolio on the original + downsampled corpus ends more than a fraction of a point above the reference. On test, the same picture holds, and the benchmark sets the size of the drop (Figure~\ref{fig:downsample-deltas}, right). On \texttt{CB-II}, the frequency heuristic drops by up to $3.90$ points of skill score and the domain heuristic of Chroma-4M by about $2$, whereas on \texttt{fev-bench-mini} no heuristic portfolio moves by more than half a point. Figure~\ref{fig:downsample-test-abs} adds Chronos-Bolt-Tiny to the test comparison. Its heuristic portfolios follow the same trend: the frequency heuristic loses on \texttt{CB-II}, and on \texttt{fev-bench-mini} both heuristics lose about $1.3$ points on both metrics. The few gains in either figure are of two kinds, and neither favors the larger corpus: the frequency heuristic gains under half a point on the test split of \texttt{fev-bench-mini}, and the domain heuristic gains up to about $2$ points on \texttt{CB-II}, which only closes part of its gap to the frequency heuristic. In short, a fixed partition rule loses up to $3.90$ points of skill score from the added data and never gains more than a fraction of a point over the frequency heuristic on the original corpus.

\textbf{Auto-Chroma.~} On either corpus, the Auto-Chroma portfolio ends above all four heuristic portfolios in validation (Figure~\ref{fig:val-trajectories}). The added data changes its validation performance in both directions, by up to $2.36$ points (Figure~\ref{fig:downsample-deltas}, top left), so the search does not consistently gain from the larger corpus. On test, the portfolios of the original corpus are the Auto-Chroma bars of Figures~\ref{fig:leaderboard-cbii-full} and~\ref{fig:leaderboard-fbm-full}. With the added data, test performance improves in six of the eight comparisons, by up to $0.80$ points, and drops in the two comparisons of Chronos-2-Small on \texttt{CB-II}, by up to $1.45$ points (Figure~\ref{fig:downsample-deltas}, top right). Therefore, Auto-Chroma is far less sensitive to the added data than the heuristic portfolios.

\subsection[Random, Greedy, and Evolutionary Search]{Random, Greedy, and Evolutionary Search}
\label{app:search}\label{app:search-c2s}

This subsection describes the three LLM-free search strategies of Section~\ref{sec:search-dynamics} and repeats the comparison of Figure~\ref{fig:search-chroma} for Chronos-2-Small (Figure~\ref{fig:search-c2s}), which shows the same contrast with random and evolutionary search, whereas greedy search matches Auto-Chroma late in the budget. Appendix~\ref{app:val-test-search} reports the test performance of every candidate of the four searches.

\textbf{LLM-free search strategies.~} Random, greedy, and evolutionary search replace the two agents of an Auto-Chroma round by a proposal rule, $\pi_{\mathrm{rand}}$, $\pi_{\mathrm{greedy}}$, or $\pi_{\mathrm{evo}}$ (Algorithms~\ref{alg:pi-rand}, \ref{alg:pi-greedy}, and~\ref{alg:pi-evo}), and leave every other step of the round unchanged: the budget of $\rmax = 40$ candidates, the post-training and evaluation protocol, the objective, and the acceptance rule of Appendix~\ref{app:setup} with margin $\xi$ and reference $\refport = \hport{freq}$ (Algorithm~\ref{alg:llm-free}). The hyperparameter grids are $\mathcal{G}_s = \{250, 500, 1000, 2000\}$ and $\mathcal{G}_\eta = \{0.25, 0.5, 1, 2, 4\} \times$ the default learning rate of the model. Random search samples a new portfolio in every round: 4 to 10 specialists with distinct dataset subsets of 1 to 6 datasets, each with a step count from $\mathcal{G}_s$ and a learning rate from $\mathcal{G}_\eta$. The limit of six datasets is deliberate, since a uniform draw over all subsets concentrates around 22 of the 44 datasets and yields specialists close to the generalist. Greedy search is a hill climb that starts from $\refport$ with the default step count and learning rate. In every round it applies one random mutation to the accepted candidate with the highest $S(P)$: move, add, or remove a dataset; split or merge specialists; add or remove a specialist; or halve or double the step count or the learning rate of a specialist. Evolutionary search is a steady-state $(\mu+1)$ evolutionary algorithm \citep{eiben2015introduction} whose population $\mathcal{Z}$ of at most $\mu = 5$ portfolios starts from $\hport{freq}$ and $\hport{dom}$. In every round, it picks parents by tournaments of size 2, recombines two of them by a uniform crossover over specialists with probability $p_{\mathrm{c}} = 0.5$ or otherwise copies one, and applies one mutation of $\pi_{\mathrm{greedy}}$. The child joins $\mathcal{Z}$ while $|\mathcal{Z}| < \mu$ and afterwards replaces the member with the lowest $S(P)$ if its own $S(P)$ is higher.

\begin{algorithm}[!htb]
\caption{LLM-free search: the loop shared by random, greedy, and evolutionary search}
\label{alg:llm-free}
\small
\begin{algorithmic}[1]
\Require proposal rule $\pi \in \{\pi_{\mathrm{rand}}, \pi_{\mathrm{greedy}}, \pi_{\mathrm{evo}}\}$; corpus $\corpus$; budget $\rmax$; margin $\xi$; reference portfolio $\refport$; set $\mathcal{V}_0$ of the portfolios already evaluated for the forecasting model, with $\refport \in \mathcal{V}_0$
\State $\mathcal{V} \gets \mathcal{V}_0$
\State $P_{\mathrm{lead}} \gets \refport$
\State $\beta_m \gets 0$ for $m \in \metrics$ \Comment{greedy search starts from $\refport$}
\State $\mathcal{Z} \gets \{\hport{freq}, \hport{dom}\}$ \Comment{evolutionary search starts from both heuristics}
\For{$r = 1, \dots, \rmax$}
    \State $P_r \gets \bot$ \Comment{$\bot$: no candidate yet}
    \For{up to $200$ attempts} \Comment{propose a portfolio that was never evaluated}
        \State $Q \gets \pi_{\mathrm{rand}}()$ \ or \ $Q \gets \pi_{\mathrm{greedy}}(P_{\mathrm{lead}})$\ or \ $Q \gets \pi_{\mathrm{evo}}(\mathcal{Z})$ \Comment{Algorithm~\ref{alg:pi-rand}, \ref{alg:pi-greedy}, or~\ref{alg:pi-evo}}
        \If{$Q \notin \mathcal{V}$}
            \State $P_r \gets Q$
            \State \textbf{break}
        \EndIf
    \EndFor
    \If{$P_r = \bot$} \textbf{stop the search} \EndIf
    \State $\mathcal{V} \gets \mathcal{V} \cup \{P_r\}$
    \State $\theta_k \gets \FT(\theta;\, \conf{k})$ for every $\conf{k} \in P_r$
    \State $\skill{m}{P_r}{\refport, \bench^{\val}}$ for $m \in \metrics$ $\gets$ Algorithm~\ref{alg:ensemble-val} on every task of $\bench^{\val}$
    \State $\alpha_r \gets \big(\exists\, m \in \metrics:\ \skill{m}{P_r}{\refport, \bench^{\val}} > \beta_m + \xi\big)$ \Comment{acceptance rule}
    \If{$\alpha_r$}
        \State $\beta_m \gets \max\big(\beta_m,\, \skill{m}{P_r}{\refport, \bench^{\val}}\big)$ for every $m \in \metrics$
        \If{$S(P_r) > S(P_{\mathrm{lead}})$} \Comment{used by greedy search only}
            \State $P_{\mathrm{lead}} \gets P_r$
        \EndIf
    \EndIf
    \If{$\pi = \pi_{\mathrm{evo}}$}
        \State \Call{Survive}{$\mathcal{Z}, P_r, \alpha_r$} \Comment{Algorithm~\ref{alg:pi-evo}}
    \EndIf
    \State record $P_r$, its skill scores, and whether it is accepted
\EndFor
\State \Return the record of all candidates
\end{algorithmic}
\end{algorithm}

\begin{algorithm}[!htb]
\caption{$\pi_{\mathrm{rand}}$: uniform sample of a portfolio}
\label{alg:pi-rand}
\small
\begin{algorithmic}[1]
\Require corpus $\corpus$; step grid $\mathcal{G}_s$; learning-rate grid $\mathcal{G}_\eta$; cap $K_{\max}$
\Procedure{DrawSpecialist}{\,}
    \State $u \sim \mathcal{U}\{1, \dots, \min(6, |\corpus|)\}$ \Comment{size of the dataset subset}
    \State $\corpus' \gets$ uniform subset of $\corpus$ of size $u$
    \State $s \sim \mathcal{U}(\mathcal{G}_s)$;\; $\eta \sim \mathcal{U}(\mathcal{G}_\eta)$
    \State \Return $(\corpus', \eta, s)$
\EndProcedure
\Procedure{$\pi_{\mathrm{rand}}$}{\,}
    \State $K \sim \mathcal{U}\{4, \dots, K_{\max}\}$;\; $P \gets \emptyset$
    \While{$|P| < K$}
        \State $(\corpus', \eta, s) \gets$ \Call{DrawSpecialist}{\,}
        \If{$\corpus' \neq \corpus_k$ for every $\conf{k} \in P$} \Comment{dataset subsets are pairwise distinct}
            \State $P \gets P \cup \{(\corpus', \eta, s)\}$
        \EndIf
    \EndWhile
    \State \Return $P$
\EndProcedure
\end{algorithmic}
\end{algorithm}

\begin{algorithm}[!htb]
\caption{$\pi_{\mathrm{greedy}}$: one random mutation of the leader}
\label{alg:pi-greedy}
\small
\begin{algorithmic}[1]
\Require leader $P$; corpus $\corpus$; step grid $\mathcal{G}_s$; learning-rate grid $\mathcal{G}_\eta$; cap $K_{\max}$
\Procedure{$\pi_{\mathrm{greedy}}$}{$P$}
    \For{each of the nine operators $o$, in a uniformly random order}
        \State $Q \gets P$;\; draw $\conf{k} = (\corpus_k, \eta_k, s_k)$ uniformly from $Q$
        \If{$o = \textsc{MoveDataset}$ \textbf{and} $|Q| \ge 2$ \textbf{and} $|\corpus_k| \ge 2$}
            \State draw $\conf{k'} \in Q \setminus \{\conf{k}\}$ and $d \in \corpus_k$ uniformly
            \State $\corpus_k \gets \corpus_k \setminus \{d\}$;\; $\corpus_{k'} \gets \corpus_{k'} \cup \{d\}$
        \ElsIf{$o = \textsc{AddDataset}$ \textbf{and} $\corpus \setminus \corpus_k \neq \emptyset$}
            \State draw $d \in \corpus \setminus \corpus_k$ uniformly;\; $\corpus_k \gets \corpus_k \cup \{d\}$
        \ElsIf{$o = \textsc{RemoveDataset}$ \textbf{and} $|\corpus_k| \ge 2$}
            \State draw $d \in \corpus_k$ uniformly;\; $\corpus_k \gets \corpus_k \setminus \{d\}$
        \ElsIf{$o = \textsc{Split}$ \textbf{and} $|\corpus_k| \ge 2$ \textbf{and} $|Q| < K_{\max}$}
            \State $u \sim \mathcal{U}\{1, \dots, |\corpus_k| - 1\}$;\; $\corpus' \gets$ uniform subset of $\corpus_k$ of size $u$
            \State $\corpus_k \gets \corpus_k \setminus \corpus'$;\; $Q \gets Q \cup \{(\corpus', \eta_k, s_k)\}$ \Comment{the new specialist inherits $\eta_k$, $s_k$}
        \ElsIf{$o = \textsc{Merge}$ \textbf{and} $|Q| \ge 2$}
            \State draw $\conf{k'} \in Q \setminus \{\conf{k}\}$ uniformly
            \State $\corpus_k \gets \corpus_k \cup \corpus_{k'}$;\; $Q \gets Q \setminus \{\conf{k'}\}$ \Comment{$\conf{k}$ keeps $\eta_k$, $s_k$}
        \ElsIf{$o = \textsc{AddSpecialist}$ \textbf{and} $|Q| < K_{\max}$}
            \State $Q \gets Q \cup \{$\Call{DrawSpecialist}{\,}$\}$ \Comment{Algorithm~\ref{alg:pi-rand}}
        \ElsIf{$o = \textsc{RemoveSpecialist}$ \textbf{and} $|Q| \ge 2$}
            \State $Q \gets Q \setminus \{\conf{k}\}$
        \ElsIf{$o = \textsc{Steps}$}
            \State $\gamma \sim \mathcal{U}\{\tfrac{1}{2}, 2\}$;\; $s_k \gets \max(50, \lfloor \gamma s_k \rfloor)$
        \ElsIf{$o = \textsc{LearningRate}$}
            \State $\gamma \sim \mathcal{U}\{\tfrac{1}{2}, 2\}$;\; $\eta_k \gets \min\big(\max \mathcal{G}_\eta,\, \max(\min \mathcal{G}_\eta,\, \gamma \eta_k)\big)$ \Comment{clip to grid}
        \Else
            \State \textbf{continue} \Comment{the precondition of $o$ fails}
        \EndIf
        \If{$Q \in \port$ \textbf{and} the dataset subsets of $Q$ are pairwise distinct \textbf{and} $Q \neq P$}
            \State \Return $Q$ \Comment{the first operator that yields a valid new portfolio}
        \EndIf
    \EndFor
\EndProcedure
\end{algorithmic}
\end{algorithm}

\clearpage
\begin{algorithm}[!htb]
\caption{$\pi_{\mathrm{evo}}$: one child of the population, and survivor selection}
\label{alg:pi-evo}
\small
\begin{algorithmic}[1]
\Require population $\mathcal{Z}$; population size $\mu$; crossover probability $p_{\mathrm{c}}$; cap $K_{\max}$
\Procedure{Tournament}{$\mathcal{Z}'$}
    \State draw $\min(2, |\mathcal{Z}'|)$ distinct members of $\mathcal{Z}'$ uniformly
    \State \Return the drawn member with the highest $S(P)$
\EndProcedure
\Procedure{Crossover}{$P^{a}, P^{b}$}
    \State $Q \gets \emptyset$
    \For{each $\conf{k} \in P^{a} \cap P^{b}$, then each $\conf{k} \in (P^{a} \cup P^{b}) \setminus (P^{a} \cap P^{b})$ kept with probability $\tfrac{1}{2}$, in a uniformly random order}
        \If{$|Q| < K_{\max}$ \textbf{and} $\corpus_k \neq \corpus_{k'}$ for every $\conf{k'} \in Q$}
            \State $Q \gets Q \cup \{\conf{k}\}$
        \EndIf
    \EndFor
    \If{$Q = \emptyset$}
        \State draw $\conf{k} \in (P^{a} \cup P^{b}) \setminus (P^{a} \cap P^{b})$ uniformly;\; $Q \gets \{\conf{k}\}$
    \EndIf
    \State \Return $Q$
\EndProcedure
\Procedure{$\pi_{\mathrm{evo}}$}{$\mathcal{Z}$}
    \State $\lambda \sim \mathcal{U}(0, 1)$
    \If{$|\mathcal{Z}| \ge 2$ \textbf{and} $\lambda < p_{\mathrm{c}}$}
        \State $P^{a} \gets$ \Call{Tournament}{$\mathcal{Z}$};\; $P^{b} \gets$ \Call{Tournament}{$\mathcal{Z} \setminus \{P^{a}\}$}
        \State $Q \gets$ \Call{Crossover}{$P^{a}, P^{b}$}
    \Else
        \State $Q \gets$ \Call{Tournament}{$\mathcal{Z}$} \Comment{copy of one parent}
    \EndIf
    \State \Return $\pi_{\mathrm{greedy}}(Q)$ \Comment{one mutation, Algorithm~\ref{alg:pi-greedy}}
\EndProcedure
\Procedure{Survive}{$\mathcal{Z}, P_r, \alpha_r$} \Comment{steady-state $(\mu+1)$ replacement}
    \If{$|\mathcal{Z}| < \mu$}
        \State $\mathcal{Z} \gets \mathcal{Z} \cup \{P_r\}$
    \Else
        \State $P^{-} \gets$ the member of $\mathcal{Z}$ with the lowest $S(P)$
        \If{$S(P_r) > S(P^{-})$ \textbf{and} ($S(P^{-}) < \max_{P \in \mathcal{Z}} S(P)$ \textbf{or} $\alpha_r$)}
            \State $\mathcal{Z} \gets (\mathcal{Z} \setminus \{P^{-}\}) \cup \{P_r\}$
        \EndIf
    \EndIf
\EndProcedure
\end{algorithmic}
\end{algorithm}

\begin{table}[H]
\small
\caption{Best portfolios of three orchestrator LLMs on \texttt{fev-bench-mini}. Validation skill score against $\hport{freq}$ and test skill score against Seasonal Naive, in percent.}\label{tab:ablation-llm}
\begin{center}
\begin{tabular}{@{}ll cc cc@{}}
\toprule
 & & \multicolumn{2}{c}{Validation (\%)} & \multicolumn{2}{c}{Test (\%)} \\
\cmidrule(lr){3-4}\cmidrule(lr){5-6}
 &  & SQL & MASE & SQL & MASE \\
\midrule
\multirow{3}{*}{Chroma-4M}
 & DeepSeek V4 Flash (Preview) & 5.41 & 5.24 & 36.16 & 23.16 \\
 & MiMo v2.5 & 3.87 & 3.53 & 37.00 & 24.25 \\
 & Qwen3.5-27B-FP8 & 5.36 & 5.17 & 36.44 & 23.60 \\
\cmidrule{1-6}
\multirow{3}{*}{Chronos-2-Small}
 & DeepSeek V4 Flash (Preview) & 3.67 & 3.74 & 49.24 & 38.63 \\
 & MiMo v2.5 & 3.47 & 3.34 & 49.37 & 38.89 \\
 & Qwen3.5-27B-FP8 & 4.20 & 4.09 & 49.41 & 38.85 \\
\bottomrule
\end{tabular}
\end{center}
\end{table}

\subsection{Sensitivity to the Orchestrator LLM}
\label{app:llm}

Table~\ref{tab:ablation-llm} reports the best portfolio of a full run of 40 rounds with each of the three orchestrator LLMs of Section~\ref{sec:what-drives}, under the same setting. The three LLMs differ in size and in architecture. DeepSeek V4 Flash is a mixture-of-experts (MoE) model with 284B total parameters, of which 13B are active per token \citep{deepseekai2026deepseekv4}. MiMo v2.5 is an MoE model with 310B total parameters, of which 15B are active per token \citep{xiaomimimoteam2026mimov25}. Qwen3.5-27B is a dense model with 27B parameters, all of which are active \citep{qwen3.5}, so the two MoE models have about 10x more total parameters and about half as many active parameters. We observe that all LLMs reach approximately equal performance, except for MiMo v2.5 with Chroma-4M, whose validation skill score is about $1.5$ points below the other two LLMs. Importantly, the partitions of these portfolios differ as discussed in Section~\ref{sec:robustness} (Figure~\ref{fig:llm-diversity}; see Appendix~\ref{app:similarity} for the similarity definitions).

\subsection{Comparison with Reference Models on Both Metrics}
\label{app:leaderboards}

\begin{figure}[!htb]
\centering
\includegraphics[width=0.85\linewidth]{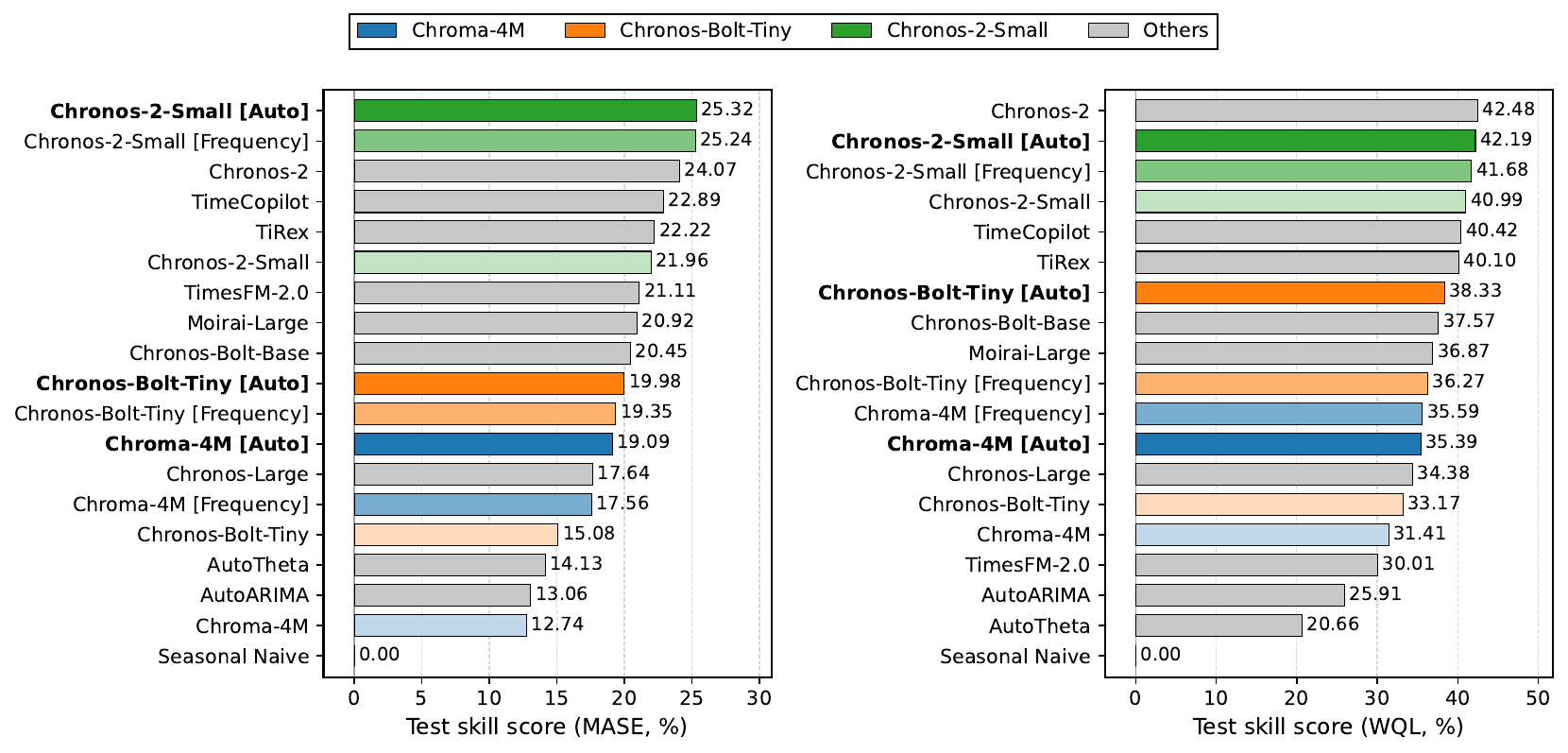}
\caption{Test leaderboards on \texttt{CB-II} on both metrics (higher is better). For each model, [Auto] is the Auto-Chroma portfolio, [Frequency] is the frequency heuristic portfolio, and the bar without a tag is the zero-shot generalist.}
\label{fig:leaderboard-cbii-full}
\end{figure}

\begin{figure}[!htb]
\centering
\includegraphics[width=0.85\linewidth]{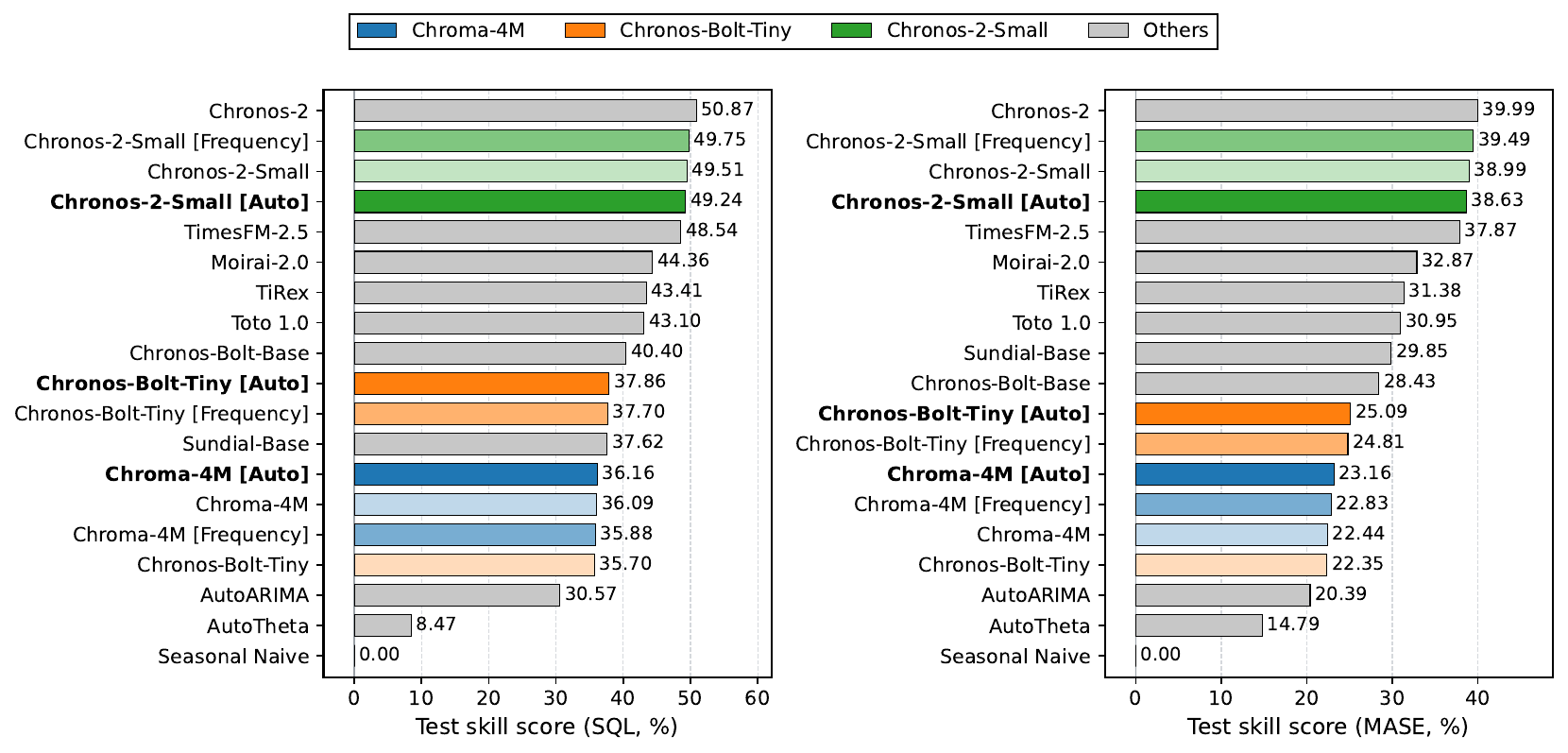}
\caption{Test leaderboards on \texttt{fev-bench-mini} on both metrics (higher is better). For each model, [Auto] is the Auto-Chroma portfolio, [Frequency] is the frequency heuristic portfolio, and the bar without a tag is the zero-shot generalist.}
\label{fig:leaderboard-fbm-full}
\end{figure}

This subsection completes Section~\ref{sec:test-transfer}, which shows one metric per benchmark in Figure~\ref{fig:leaderboard}. Figures~\ref{fig:leaderboard-cbii-full} and~\ref{fig:leaderboard-fbm-full} give the test leaderboards on both metrics of each benchmark, for the three forecasting models, their frequency heuristic portfolios, their zero-shot generalists, and the reference models. Table~\ref{tab:reference-models} lists the reference models of each benchmark. Auto-Chroma portfolios are competitive across models, benchmarks, and metrics. On \texttt{CB-II} (Figure~\ref{fig:leaderboard-cbii-full}), every Auto-Chroma portfolio improves on its generalist on both metrics, and the gain grows as the model shrinks: about $3$ points of MASE skill score for Chronos-2-Small, $5$ for Chronos-Bolt-Tiny, and $6$ for Chroma-4M. Each portfolio also passes reference models that are much larger than its members. Chronos-2-Small with Auto-Chroma is first on MASE, above Chronos-2, and second on WQL. On \texttt{fev-bench-mini} (Figure~\ref{fig:leaderboard-fbm-full}), the differences are smaller. Chronos-Bolt-Tiny with Auto-Chroma gains about $2$ points of SQL and $3$ points of MASE skill score over its generalist, the largest gain on this benchmark, and it is the best of its three bars on both metrics. The three bars of Chroma-4M lie within one point of one another, and Chroma-4M with Auto-Chroma is still the best of them on both metrics. The three bars of Chronos-2-Small also lie within one point of one another, and together with Chronos-2 they form the top group of the leaderboard on both metrics, above TimesFM-2.5. Within this group, however, the Auto-Chroma portfolio is the lowest of the three Chronos-2-Small bars: it falls below both its frequency heuristic portfolio and its generalist, by less than one point of skill score on SQL as well as on MASE, which makes Chronos-2-Small on \texttt{fev-bench-mini} the one exception in Section~\ref{sec:val-to-test}, which examines why the validation gain of this run does not carry over to the test split.

\begin{table}[H]
\small
\caption{Reference models of the test leaderboards on \texttt{CB-II} and \texttt{fev-bench-mini}. The results of the reference models are taken from the public repository of \texttt{fev} \citep{shchur_fev-bench_2025}, with the exception of Chronos-2, which we re-evaluate with cross-learning disabled for a fair comparison with Chronos-2-Small. Seasonal Naive is the reference of the skill score on both benchmarks.}\label{tab:reference-models}
\begin{center}
\begin{tabular}{@{}llcc@{}}
\toprule
Reference model & Type & \texttt{CB-II} & \texttt{fev-bench-mini} \\
\midrule
Chronos-2 \citep{ansari_chronos-2_2025} & TSFM & \checkmark & \checkmark \\
Chronos-Large \citep{ansari_chronos_2024} & TSFM & \checkmark & \\
Chronos-Bolt-Base \citep{ansari_chronos_2024} & TSFM & \checkmark & \checkmark \\
TimesFM-2.0 \citep{das_decoder-only_2024} & TSFM & \checkmark & \\
TimesFM-2.5 \citep{das_decoder-only_2024} & TSFM & & \checkmark \\
Moirai-Large \citep{woo_unified_2024} & TSFM & \checkmark & \\
Moirai-2.0 \citep{liu_moirai_2025} & TSFM & & \checkmark \\
TiRex \citep{auer_tirex_2025} & TSFM & \checkmark & \checkmark \\
Toto 1.0 \citep{cohen_this_2025} & TSFM & & \checkmark \\
Sundial-Base \citep{liu_sundial_2025} & TSFM & & \checkmark \\
TimeCopilot \citep{garza_timecopilot_2025} & LLM router & \checkmark & \\
AutoARIMA \citep{hyndman2008automatic} & Statistical & \checkmark & \checkmark \\
AutoTheta \citep{fiorucci2016models_for_optimising} & Statistical & \checkmark & \checkmark \\
Seasonal Naive \citep{hyndman2021forecasting} & Statistical & \checkmark & \checkmark \\
\bottomrule
\end{tabular}
\end{center}
\end{table}

\textbf{Confidence intervals.~} Table~\ref{tab:bootstrap-ci} reports the test skill score of each Auto-Chroma portfolio against its heuristic portfolios, with 95\% confidence intervals from a paired bootstrap over tasks with 10,000 resamples \citep{shchur_fev-bench_2025}. Against the frequency heuristic, the skill score favors Auto-Chroma in five of the six comparisons. The exception is Chronos-2-Small on \texttt{fev-bench-mini}, which Section~\ref{sec:val-to-test} examines. Against the domain heuristic, Auto-Chroma is better in all three comparisons on \texttt{CB-II}, by about $2.5\%$ to $4.7\%$.

\begin{table}[!htb]
\small
\caption{Test skill score of the Auto-Chroma portfolio against each heuristic portfolio, in percent, with 95\% bootstrap confidence intervals. Bold marks a positive skill score.}\label{tab:bootstrap-ci}
\begin{center}
\begin{tabular}{@{}ll r@{\hspace{0.5em}[}r@{,\hspace{0.35em}}r@{]\hspace{2em}}r@{\hspace{0.5em}[}r@{,\hspace{0.35em}}r@{]}}
\toprule
 & Model & \multicolumn{3}{c@{\hspace{2em}}}{Against $\hport{freq}$} & \multicolumn{3}{c@{}}{Against $\hport{dom}$} \\
\midrule
\multirow{3}{*}{\shortstack[l]{\texttt{CB-II}\\(MASE)}}
 & Chroma-4M & \textbf{1.87} & $0.09$ & $3.73$ & \textbf{3.73} & $1.55$ & $6.02$ \\
 & Chronos-Bolt-Tiny & \textbf{0.78} & $-0.66$ & $2.38$ & \textbf{4.67} & $2.20$ & $7.34$ \\
 & Chronos-2-Small & \textbf{0.10} & $-0.85$ & $0.97$ & \textbf{2.49} & $1.11$ & $4.07$ \\
\cmidrule{1-8}
\multirow{3}{*}{\shortstack[l]{\texttt{fev-bench-mini}\\(SQL)}}
 & Chroma-4M & \textbf{0.44} & $-1.53$ & $2.36$ & $-0.14$ & $-1.68$ & $1.67$ \\
 & Chronos-Bolt-Tiny & \textbf{0.26} & $-1.11$ & $1.75$ & \textbf{0.31} & $-1.23$ & $1.81$ \\
 & Chronos-2-Small & $-1.02$ & $-3.20$ & $1.15$ & $-1.04$ & $-2.78$ & $0.48$ \\
\bottomrule
\end{tabular}
\end{center}
\end{table}

\subsection{Task Size and the Reliability of the Validation Signal}
\label{app:val-test-subsets}

This subsection completes the analysis of Section~\ref{sec:where-gain-goes}, which reads Figure~\ref{fig:val-test-scatter} on the full benchmarks. Here we break both benchmarks down by task size to locate the tasks on which the validation gain of a candidate portfolio carries over to the test split.

\begin{figure}[!htb]
    \centering
    \includegraphics[width=0.88\linewidth]{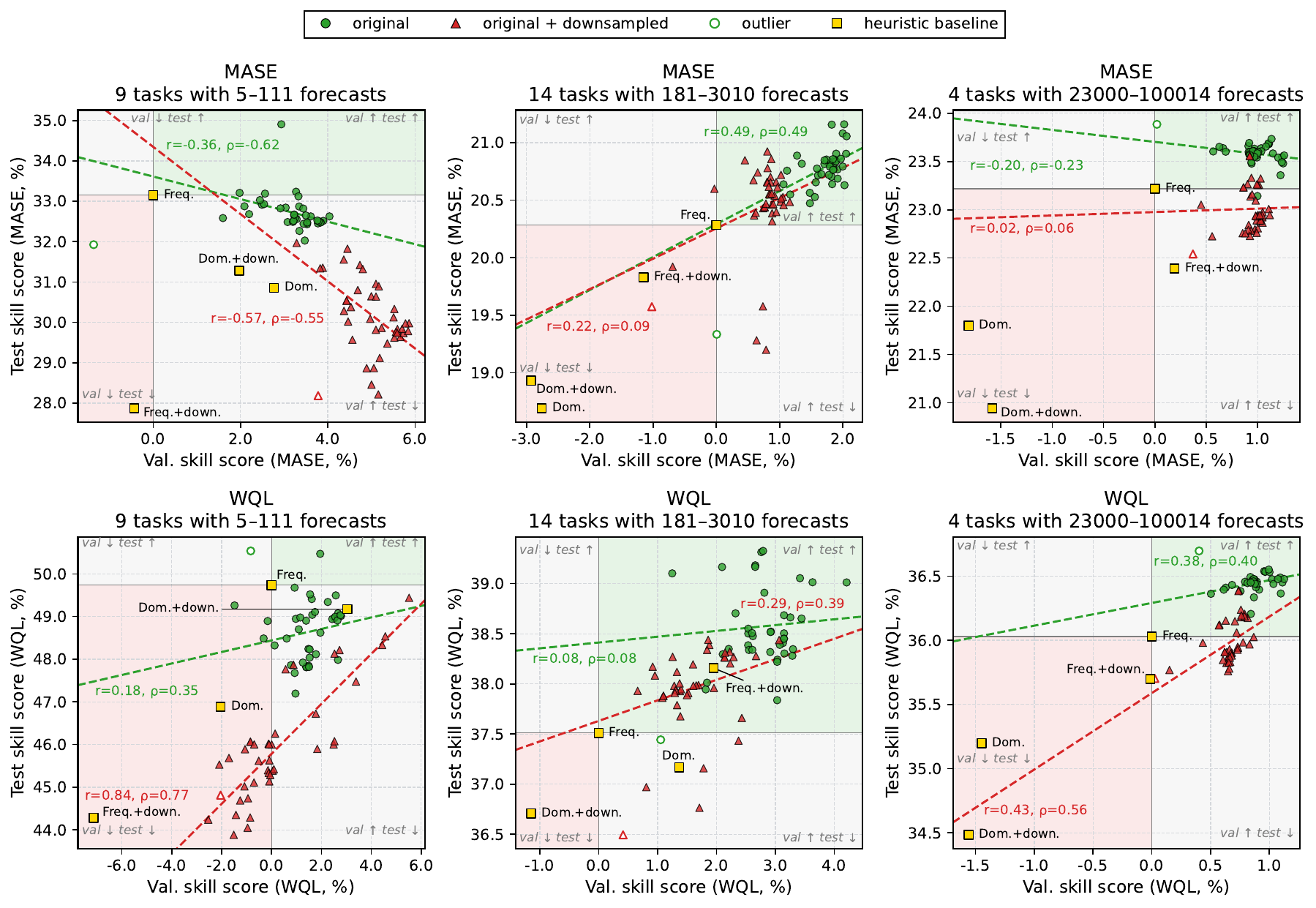}
    \caption{Validation performance against test performance on \texttt{CB-II} by task size, for MASE (top) and WQL (bottom). Columns are groups of tasks, from the fewest forecasts (left) to the most (right). Markers and fits follow Figure~\ref{fig:val-test-scatter}.}
    \label{fig:val-test-subsets-cbii}
    \end{figure}

\begin{figure}[!htb]
    \centering
    \includegraphics[width=0.88\linewidth]{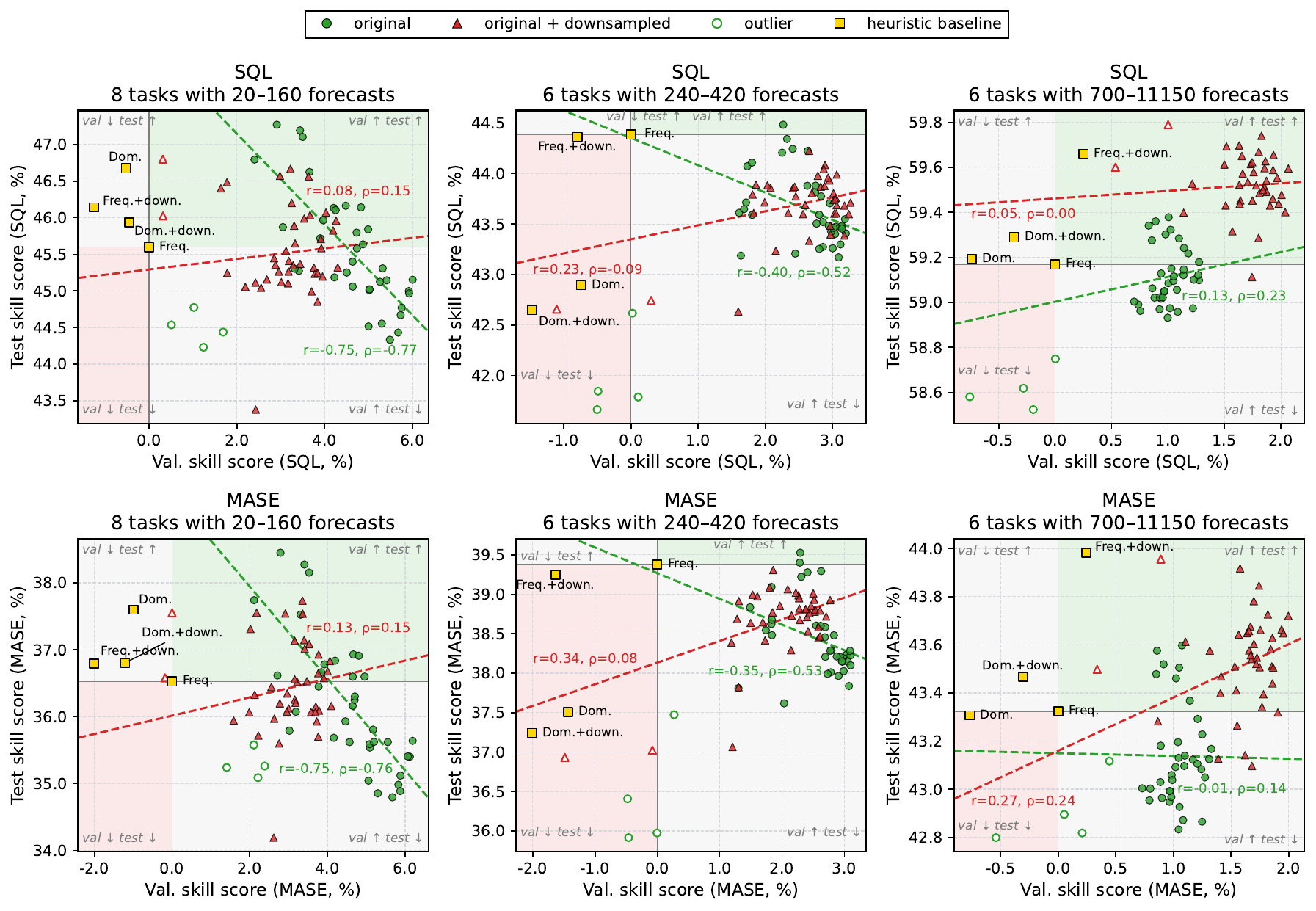}
    \caption{Same as Figure~\ref{fig:val-test-subsets-cbii} for \texttt{fev-bench-mini}, for SQL (top) and MASE (bottom).}
    \label{fig:val-test-subsets-fbm}
\end{figure}

\textbf{Setup.~} A task scores one forecast per series and per evaluation window, so we measure its size by its number of forecasts, the number of series times the number of windows. On \texttt{CB-II}, which has one window per task, this count ranges from 5 to about 100,000; on \texttt{fev-bench-mini}, which has several rolling windows per task, from 20 to about 11,000. We sort the tasks of each benchmark by this count, split them into three groups, and recompute both skill scores on each group, so that each panel of Figures~\ref{fig:val-test-subsets-cbii} and~\ref{fig:val-test-subsets-fbm} is restricted to one group. As in Figure~\ref{fig:val-test-scatter}, the validation skill score is measured against $\hport{freq}$ and the horizontal line marks the test skill score of $\hport{freq}$, so a candidate in the upper-right quadrant (shaded green) outperforms $\hport{freq}$ on both splits. A group on which the validation gain carries over therefore places its candidates in this quadrant, whereas a group on which the validation signal misleads the search places them below the horizontal line, with a negative correlation.

\textbf{\texttt{CB-II}.~} Figure~\ref{fig:val-test-subsets-cbii} shows that the picture changes with the number of forecasts. On the 9 tasks with the fewest forecasts (5 to 111), almost every candidate of the run on the original corpus falls below $\hport{freq}$ on test on both metrics. On the 14 tasks of the middle group (181 to 3,010) and the 4 largest tasks (23,000 to about 100,000), every candidate but one is in the upper-right quadrant on both metrics, with correlations from about zero to moderately positive. The run on the original + downsampled corpus behaves the same way, but its loss on the 9 smallest tasks, 2 to 5 points below $\hport{freq}$ on both metrics, is large enough to drag every candidate below $\hport{freq}$ on the full test split in Figure~\ref{fig:val-test-scatter}.

\textbf{\texttt{fev-bench-mini}.~} Figure~\ref{fig:val-test-subsets-fbm} shows the same dependence, with both metrics in agreement, and what changes from left to right is the spread of the test skill scores. On the 8 tasks with the fewest forecasts (20 to 160), the candidates scatter over more than 3 points on both sides of $\hport{freq}$, with the strongest negative correlation of the breakdown ($r = -0.75$ on both metrics for the run on the original corpus), so whether a candidate gains on this group is inconclusive. On the 6 tasks of the middle group (240 to 420), the spread is smaller but the candidates of both runs settle about one point below $\hport{freq}$, so this group is still far from carrying the validation gain. On the 6 largest tasks (700 to about 11,000), each run forms a tight cluster with a span of less than one point and a correlation about zero, the most stable signal of the breakdown: the run on the original corpus gains about one point in validation and lands within half a point of $\hport{freq}$ on test, whereas the run on the original + downsampled corpus gains more in validation and keeps part of it, with almost every candidate in the upper-right quadrant. The validation gain itself shrinks with the number of forecasts, from a median of about $4.6$ points over $\hport{freq}$ on the smallest tasks to about $1$ point on the largest.

Taken together, on both benchmarks, tasks with few forecasts produce widely spread test skill scores and a negative correlation between validation performance and test performance, whereas tasks with many forecasts produce tightly clustered test skill scores that preserve the validation gain. This is consistent with the view that a single-window evaluation needs enough forecasts to give a stable score, which more series or more rolling windows supply \citep{tashman2000out_of_sample}. Validation reliability therefore depends directly on task size. The noisy benchmark tasks score at most a few hundred forecasts. By contrast, practical deployments evaluate portfolios over thousands of series and many historical windows, where holdout scores stabilize as on the largest tasks.

\subsection[Validation and Test Performance across Search Strategies]{Validation and Test Performance across Search Strategies}
\label{app:val-test-search}

\begin{figure}[!htb]
\centering
\includegraphics[width=0.82\linewidth]{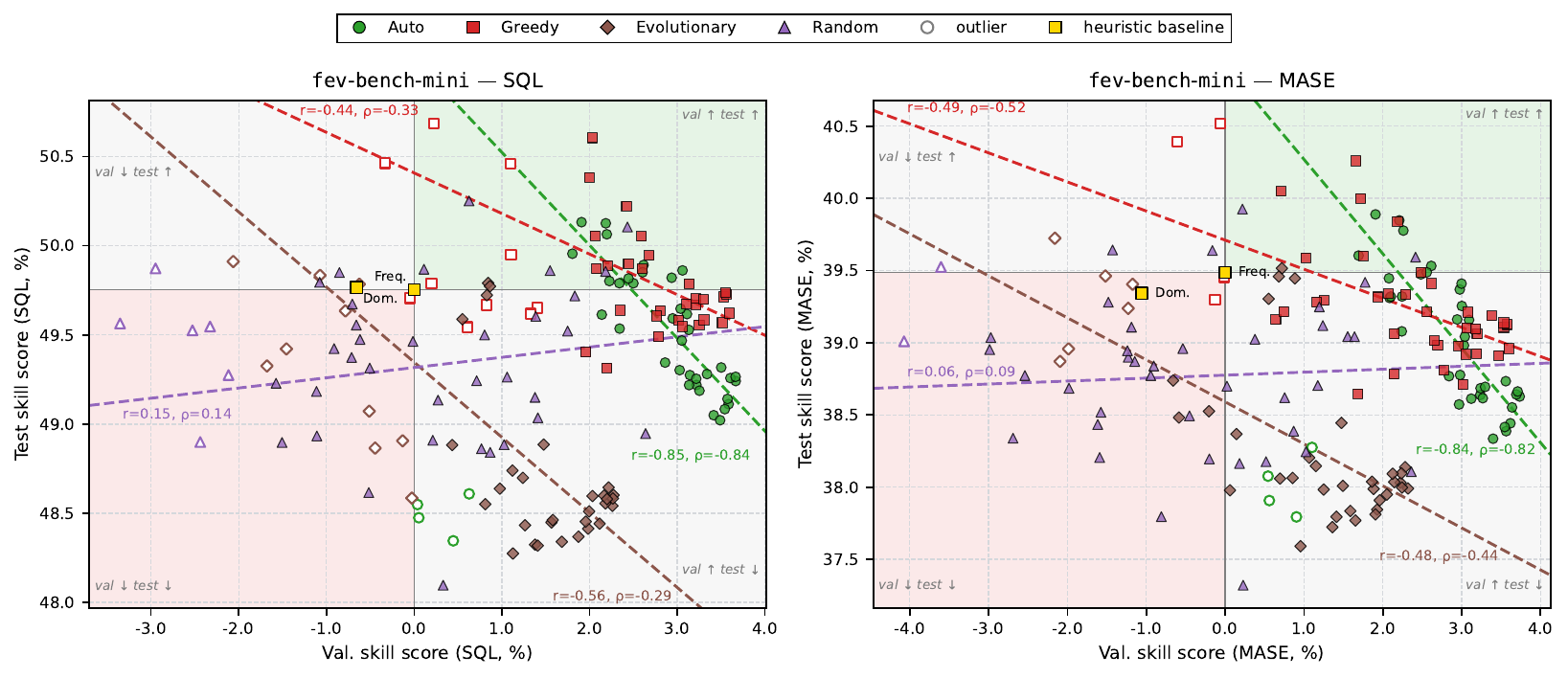}
\caption{Validation performance against test performance for every candidate portfolio of Auto-Chroma and of greedy, evolutionary, and random search, for Chronos-2-Small on \texttt{fev-bench-mini}, for SQL (left) and MASE (right).}
\label{fig:val-test-search}
\end{figure}

This subsection extends the analysis of Section~\ref{sec:where-gain-goes} from Auto-Chroma to the three LLM-free search strategies of Section~\ref{sec:search-dynamics} (Appendix~\ref{app:search}). Here we evaluate on the test split all 160 candidate portfolios of the four searches for Chronos-2-Small on \texttt{fev-bench-mini}, 40 per strategy (Figure~\ref{fig:val-test-search}).

\begin{table}[!htb]
\small
\caption{Test skill score against Seasonal Naive, in percent, of the best portfolio of each search and of $\hport{freq}$, for Chronos-2-Small on \texttt{fev-bench-mini}. Bold marks the best value.}\label{tab:search-test}
\begin{center}
\begin{tabular}{@{}l cc@{}}
\toprule
Portfolio & SQL & MASE \\
\midrule
Auto-Chroma (run 1) & 49.24 & 38.63 \\
Auto-Chroma (run 2) & 49.92 & 39.55 \\
Auto-Chroma (run 3) & \textbf{50.12} & \textbf{39.60} \\
Greedy search & 49.71 & 39.11 \\
Evolutionary search & 48.64 & 38.14 \\
Random search & 48.95 & 38.11 \\
\midrule
Frequency heuristic & 49.75 & 39.49 \\
\bottomrule
\end{tabular}
\end{center}
\end{table}

The weak link between validation performance and test performance is not specific to Auto-Chroma. The three strategies that optimize the validation skill score all show a negative correlation on both metrics: $r$ is about $-0.85$ for Auto-Chroma and about $-0.5$ for greedy and evolutionary search. Random search, which draws its candidates without reading any score, shows a correlation of about zero. For every strategy, most candidates are below $\hport{freq}$ on test, including those that are above it in validation. This result supports the conclusion of Section~\ref{sec:where-gain-goes}. Because the ensemble weights are fit on the same holdout window on which a portfolio is scored, a validation skill score is optimistic by construction, and the tasks of \texttt{fev-bench-mini} with few forecasts cannot correct this optimism (Appendix~\ref{app:val-test-subsets}). Any strategy that selects portfolios on this holdout inherits the problem, and a stronger optimizer is more exposed to it. Auto-Chroma directs each proposal with the reasoning of its agents over the validation results, whereas greedy and evolutionary search apply random mutations. Validation optimism therefore reflects optimizing over a small holdout split rather than a limitation specific to Auto-Chroma. Automated harness optimization for agents shows the same pattern: its gains largely disappear on held-out tasks \citep{wang2026rethinking} and on out-of-distribution benchmarks, where regularizing the search helps \citep{xia2026rrsi}. To our knowledge, this paper gives the first such evidence for ensembles of pretrained forecasting models, and better-aligned validation tasks and regularized searches are promising directions for future work.

\textbf{Test performance of the best portfolios.~} Table~\ref{tab:search-test} reports the test skill score of the best portfolio of each search, with the three repeated runs of Auto-Chroma (Appendix~\ref{app:repeats}). Runs 2 and 3 of Auto-Chroma are above every baseline. However, all rows lie within about $1.5$ points, and the three Auto-Chroma runs alone span about one point. The validation advantage of a search thus carries over to test only to a limited extent on this benchmark, for every strategy.

\FloatBarrier

\section{Supplementary Analyses: Search Stability, Memory Utilization, and Cost}
\label{app:additional}

This appendix presents three supplementary analyses: (i) the stability of the search, assessed by the agreement among the portfolios discovered in independent runs, (ii) how the agents use the memory of past rounds and the full analyst ablation, and (iii) the computational cost of the search.

\subsection{Search Stability across Repeated Runs}
\label{app:repeats}

\begin{figure}[!htb]
\centering
\includegraphics[width=0.82\linewidth]{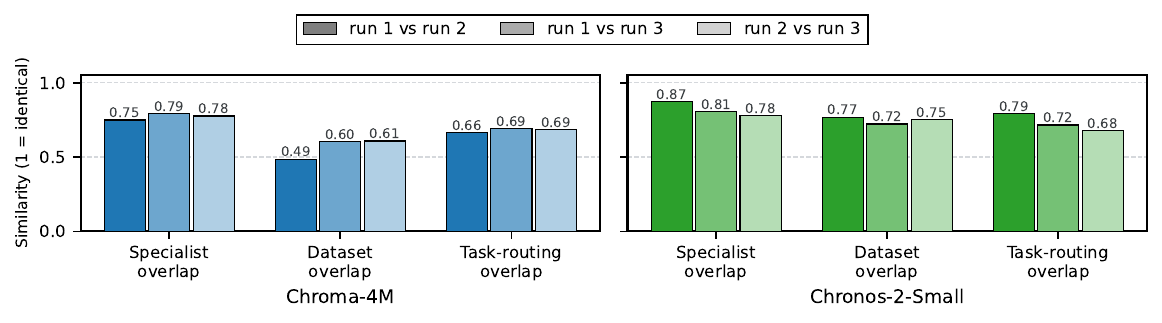}
\caption{Pairwise similarity of the best portfolios of three repeated runs with the same orchestrator LLM on \texttt{fev-bench-mini}, for Chroma-4M (left) and Chronos-2-Small (right), in specialist ($\ovs$), dataset ($\ovd$), and task-routing ($\ovt$) overlap.}
\label{fig:solution-diversity}
\end{figure}

Section~\ref{sec:what-drives} varies the orchestrator LLM; here we hold the LLM fixed and ask how similar the portfolios of repeated runs are. We repeat the default run three times on \texttt{fev-bench-mini}, for Chroma-4M and for Chronos-2-Small, with DeepSeek V4 Flash Preview as the orchestrator LLM and an identical configuration, and we compare the best portfolios of each pair of runs on the three similarity metrics in Figure~\ref{fig:solution-diversity}. Repeated runs find related but distinct portfolios: no pair is identical on any axis, and the overlaps range from $0.49$ to $0.87$. Portfolios found under the same orchestrator LLM tend, however, to be more similar to one another than those found under different orchestrator LLMs, on all three axes and for both models: the specialist overlap between repeated runs is $0.75$ to $0.87$, whereas across LLMs it is $0.60$ to $0.78$ (Figure~\ref{fig:llm-diversity}). The separation is clear for Chronos-2-Small, where every pair of repeated runs exceeds every cross-LLM pair on all three axes, whereas for Chroma-4M the two closest LLMs yield portfolios about as similar as a repetition and the gap is driven by the third LLM. The choice of the orchestrator LLM therefore shifts the discovered portfolio at least as much as the stochasticity of a single run, but neither source of variation dominates the other.

Repeated runs yield consistent test skill scores that remain within one point of $\hport{freq}$ across both models (Table~\ref{tab:repeats-test}). All three Chroma-4M runs outperform $\hport{freq}$, while Chronos-2-Small outperforms it in Runs~2 and~3 and trails by $0.51$ points in Run~1. These narrow margins around $\hport{freq}$ match the weak link between validation and test performance on \texttt{fev-bench-mini} analyzed in Section~\ref{sec:val-to-test}.

\begin{table}[!htb]
\small
\caption{Test skill score (SQL, against Seasonal Naive, in percent) on \texttt{fev-bench-mini} of $\hport{freq}$ and of the best portfolio of three repeated runs. Run 1 is the run of Section~\ref{sec:experiments}.}\label{tab:repeats-test}
\begin{center}
\begin{tabular}{@{}l c ccc c@{}}
\toprule
 & $\hport{freq}$ & Run 1 & Run 2 & Run 3 & Runs above $\hport{freq}$ \\
\midrule
Chroma-4M & 35.88 & 36.16 & 36.10 & 36.58 & 3 of 3 \\
Chronos-2-Small & 49.75 & 49.24 & 49.92 & 50.12 & 2 of 3 \\
\bottomrule
\end{tabular}
\end{center}
\end{table}

\subsection{Memory Utilization and Analyst Ablation}
\label{app:memory}

\begin{figure}[!htb]
\centering
\includegraphics[width=0.80\linewidth]{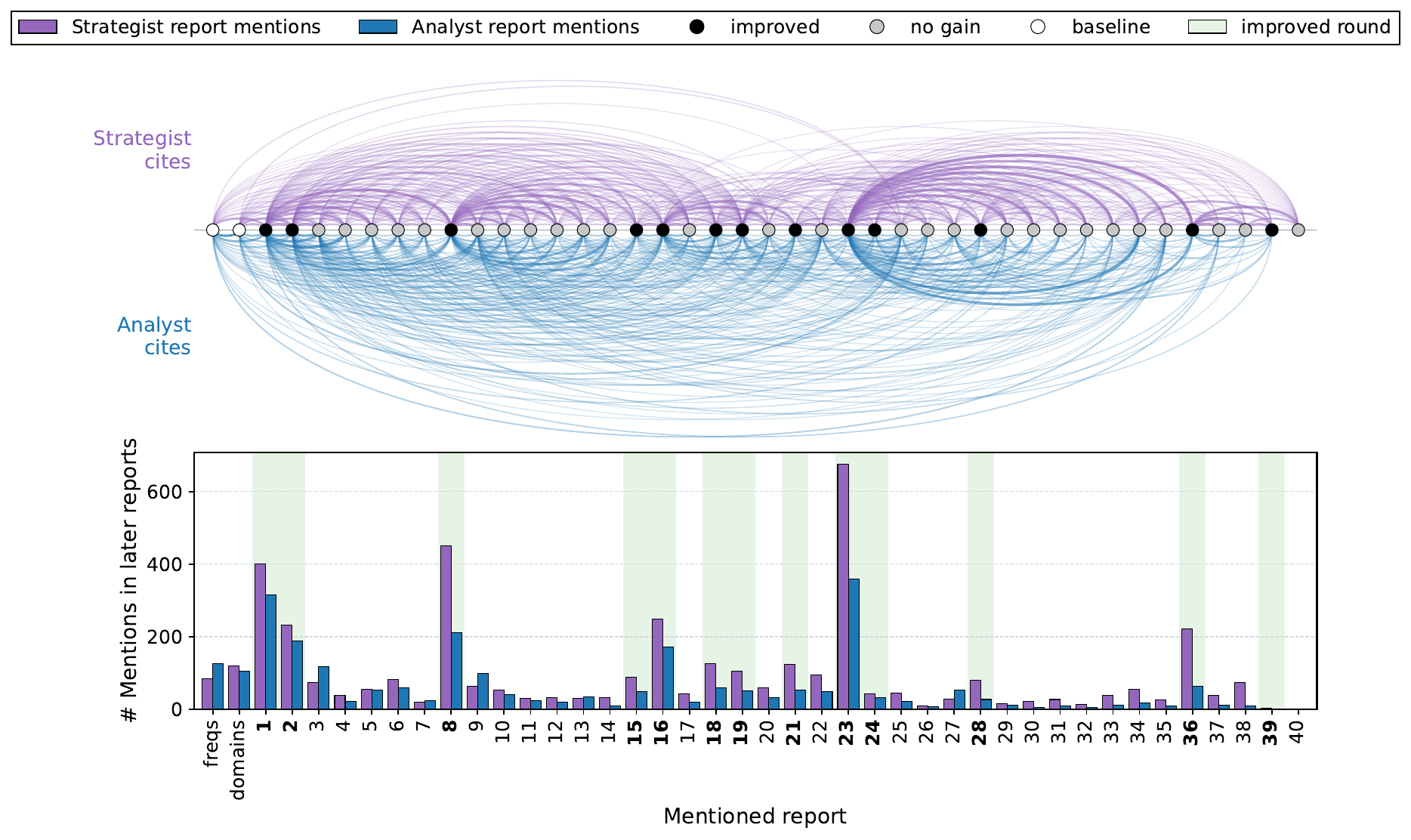}
\caption{Mentions of earlier candidates in the reports of the Chroma-4M run on \texttt{CB-II}. Top: candidates in round order, with an arc from a candidate to every later report that mentions it, by the strategist (above) or the analyst (below); arc width and opacity grow with the number of mentions. Bottom: the number of mentions of each candidate in all later reports, by agent. Filled markers and shaded columns mark accepted candidates.}
\label{fig:report-refs}
\end{figure}

\textbf{Memory utilization.~} We examine whether the agents draw on the memory of past rounds (Section~\ref{sec:memory}) or only on the latest outcome. Figure~\ref{fig:report-refs} traces every mention of an earlier candidate in the reports of the Chroma-4M run on \texttt{CB-II}. Both agents draw on the reports of earlier rounds throughout the run, and accepted candidates are cited far more often than rejected ones: they receive about 70\% of all strategist mentions of earlier candidates although they account for 13 of the 40 rounds. This suggests that the agents use the memory selectively and build their proposals on the portfolios that improved the objective.

\textbf{Analyst ablation.~} Keeping or removing the analyst stage yields comparable search performance across models, benchmarks, and splits. Table~\ref{tab:ablation-analyst} extends the analyst ablation of Section~\ref{sec:what-drives} to both benchmarks and metrics. Neither variant consistently dominates across settings, and validation and test differences remain small overall, with each variant edging ahead on a different benchmark. We retain the analyst because its reports verify each strategist hypothesis against measured outcomes, feed the memory cited in Figure~\ref{fig:report-refs}, and add little overhead since most input tokens are served from cache. An example analyst report and the token cost breakdown appear in Box~\ref{box:analyst-report} and Appendix~\ref{app:cost}.

\begin{table}[t]
\small
\caption{Auto-Chroma with and without the analyst stage. Validation skill score against $\hport{freq}$ and test skill score against Seasonal Naive, in percent.}\label{tab:ablation-analyst}
\begin{center}
\begin{tabular}{@{}ll cc cc@{}}
\toprule
 & Analyst & \multicolumn{2}{c}{Validation (\%)} & \multicolumn{2}{c}{Test (\%)} \\
\cmidrule(lr){3-4}\cmidrule(lr){5-6}
\multicolumn{2}{@{}l}{\texttt{CB-II}} & MASE & WQL & MASE & WQL \\
\midrule
\multirow{2}{*}{Chroma-4M}
 & With & 4.54 & 5.34 & 19.09 & 35.39 \\
 & Without & 5.99 & 5.31 & 20.06 & 37.40 \\
\cmidrule{1-6}
\multirow{2}{*}{Chronos-2-Small}
 & With & 2.06 & 3.17 & 25.32 & 42.19 \\
 & Without & 2.33 & 3.61 & 24.95 & 42.74 \\
\midrule
\multicolumn{2}{@{}l}{\texttt{fev-bench-mini}} & SQL & MASE & SQL & MASE \\
\midrule
\multirow{2}{*}{Chroma-4M}
 & With & 5.41 & 5.24 & 36.16 & 23.16 \\
 & Without & 4.29 & 4.12 & 35.85 & 22.64 \\
\cmidrule{1-6}
\multirow{2}{*}{Chronos-2-Small}
 & With & 3.67 & 3.74 & 49.24 & 38.63 \\
 & Without & 3.86 & 3.85 & 49.04 & 38.36 \\
\bottomrule
\end{tabular}
\end{center}
\end{table}

\subsection{Computational Cost and Token Usage}
\label{app:cost}

\begin{figure}[!htb]
\centering
\includegraphics[width=0.72\linewidth]{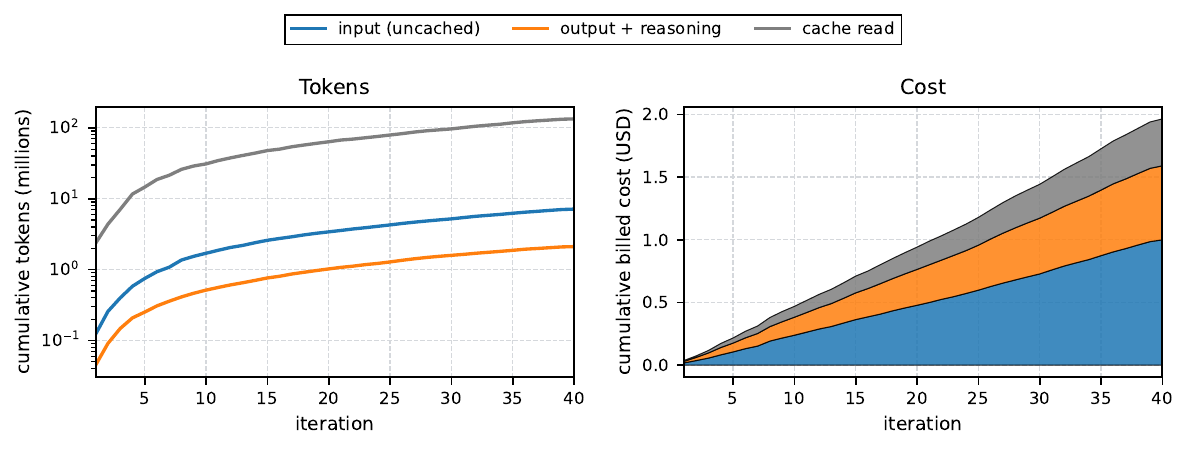}
\caption{Cumulative LLM tokens by field (left, in millions, log scale) and cumulative billed cost in USD (right) of the Chroma-4M run on \texttt{CB-II}.}
\label{fig:cost-breakdown-m01}
\end{figure}

Figure~\ref{fig:cost-breakdown-m01} shows how the LLM tokens and the billed cost accumulate over the 40 rounds of the Chroma-4M run on \texttt{CB-II}, where output tokens include reasoning tokens. The run uses $7.1$M input, $2.1$M output, and $133.8$M cache-read tokens, and it costs USD $1.96$ at the list rate of DeepSeek V4 Flash Preview: $\$0.14$ per million uncached input tokens, $\$0.28$ per million output tokens, and $\$0.0028$ per million cache-read tokens. The cost grows almost linearly with the number of rounds, which indicates that the agents read a bounded set of reports in each round rather than the full history.

Beyond the LLM cost, Table~\ref{tab:flops} estimates the floating-point operations (FLOPs) of one Auto-Chroma search of 40 rounds as
\begin{equation}
\mathrm{FLOPs}_{\mathrm{train}} = 6\,|\theta| \cdot 256 \cdot \ell_{\mathrm{train}} \sum_{k} s_k, \qquad
\mathrm{FLOPs}_{\mathrm{inf}} = 2\,|\theta| \cdot \ell_{\mathrm{inf}} \cdot F \sum_{r=1}^{\rmax} (K_r + 1),
\label{eq:flops}
\end{equation}
where $|\theta|$ is the parameter count of the generalist, $256$ is the batch size, $\ell_{\mathrm{train}}$ and $\ell_{\mathrm{inf}}$ are the tokens per series, the first sum counts the post-training steps $s_k$ of each unique specialist once, $F$ is the number of validation forecasts of the benchmark, and $K_r + 1$ is the number of members of $P_r$. The factors $6\,|\theta|$ and $2\,|\theta|$ approximate the operations per token of a training step and of a forward pass, and the inference values assume that no forecast is reused between rounds. Table~\ref{tab:wallclock} gives the wall-clock time per round on \texttt{CB-II}.

\begin{table}[!htb]
\small
\caption{Estimated compute of one Auto-Chroma search of 40 rounds (Eq.~\ref{eq:flops}): total post-training steps, and FLOPs of post-training and of inference on the validation split.}\label{tab:flops}
\begin{center}
\begin{tabular}{@{}ll ccc@{}}
\toprule
 & & & \multicolumn{2}{c}{FLOPs} \\
\cmidrule(l){4-5}
 & Model & Post-training steps & Training & Inference \\
\midrule
\multirow{3}{*}{\texttt{CB-II}}
 & Chroma-4M & 36,500 & $3.18 \times 10^{16}$ & $9.42 \times 10^{16}$ \\
 & Chronos-Bolt-Tiny & 79,000 & $1.34 \times 10^{17}$ & $1.85 \times 10^{17}$ \\
 & Chronos-2-Small & 80,000 & $4.39 \times 10^{17}$ & $2.39 \times 10^{18}$ \\
\cmidrule{1-5}
\multirow{3}{*}{\texttt{fev-bench-mini}}
 & Chroma-4M & 75,100 & $6.53 \times 10^{16}$ & $1.35 \times 10^{16}$ \\
 & Chronos-Bolt-Tiny & 61,800 & $1.05 \times 10^{17}$ & $2.77 \times 10^{16}$ \\
 & Chronos-2-Small & 70,000 & $3.84 \times 10^{17}$ & $3.52 \times 10^{17}$ \\
\bottomrule
\end{tabular}
\end{center}
\end{table}

\begin{table}[!htb]
\small
\caption{Wall-clock time per round of Auto-Chroma on \texttt{CB-II}, in minutes (mean $\pm$ standard deviation over the rounds).}\label{tab:wallclock}
\begin{center}
\begin{tabular}{@{}l cccc@{}}
\toprule
 & Training & Inference & \shortstack{LLM agents\\and overhead} & Full round \\
\midrule
Chroma-4M & $1.1 \pm 1.5$ & $8.6 \pm 1.5$ & $9.1 \pm 1.4$ & $18.8 \pm 2.6$ \\
Chronos-Bolt-Tiny & $2.4 \pm 2.2$ & $8.0 \pm 2.0$ & $9.2 \pm 1.4$ & $19.6 \pm 3.5$ \\
Chronos-2-Small & $13.6 \pm 8.4$ & $9.5 \pm 2.1$ & $10.0 \pm 2.2$ & $33.1 \pm 9.6$ \\
\bottomrule
\end{tabular}
\end{center}
\end{table}

\FloatBarrier

\section{Training Datasets}
\label{app:datasets}
Table~\ref{tab:train-datasets} lists the 44 datasets of the original corpus $\corpus$. Chroma \citep[Appendix~C]{kayaalp2026testtime} post-trains its specialists on the Chronos training corpus \citep{ansari_chronos_2024} together with additional datasets from the Monash Time Series Forecasting Archive \citep{godahewa2021monash} and the UCI Machine Learning Repository \citep{kelly2023uci}. The first three groups of the table reuse these sources, after we exclude the datasets suspected of overlap with the evaluation benchmarks and those not publicly available. We download the Monash datasets from their original Zenodo records and re-derive the two UCI retail datasets from the original files. We additionally add the nine multivariate datasets that we introduce for the covariate regime of Chronos-2-Small.
\clearpage
\providecommand{\dsgrouphead}[1]{\addlinespace[1.5pt]\multicolumn{3}{@{}c@{}}{\footnotesize\textbf{#1}} \\*\addlinespace[1pt]\cmidrule{1-3}\addlinespace[1pt]}
{\renewcommand{\arraystretch}{0.94}
\begin{longtable}{@{}>{\footnotesize}p{0.60\linewidth} >{\footnotesize}p{0.21\linewidth} >{\footnotesize}p{0.13\linewidth}@{}}
\caption{Training datasets of the original corpus, grouped by the repository from which we obtain them.}\label{tab:train-datasets}\\
\toprule
Dataset & Domain & Frequency \\
\midrule
\endfirsthead
\toprule
Dataset & Domain & Frequency \\
\midrule
\endhead
\bottomrule
\endlastfoot
\dsgrouphead{Chronos training corpus \citep{ansari_chronos_2024}}
\texttt{m4\_\allowbreak{}daily} & various & 1D \\
\texttt{ushcn\_\allowbreak{}daily} & weather & 1D \\
\texttt{weatherbench\_\allowbreak{}daily} & weather & 1D \\
\texttt{wiki\_\allowbreak{}daily\_\allowbreak{}100k} & web & 1D \\
\texttt{m4\_\allowbreak{}hourly} & various & 1H \\
\texttt{mexico\_\allowbreak{}city\_\allowbreak{}bikes} & transport & 1H \\
\texttt{solar\_\allowbreak{}1h} & energy & 1H \\
\texttt{taxi\_\allowbreak{}1h} & transport & 1H \\
\texttt{uber\_\allowbreak{}tlc\_\allowbreak{}hourly} & transport & 1H \\
\texttt{electricity\_\allowbreak{}15min} & energy & 15min \\
\texttt{solar} & energy & 5min \\
\texttt{taxi\_\allowbreak{}30min} & transport & 30min \\
\texttt{m4\_\allowbreak{}monthly} & various & 1M \\
\texttt{m4\_\allowbreak{}weekly} & various & 1W \\
\midrule
\dsgrouphead{Monash Time Series Forecasting Archive \citep{godahewa2021monash}}
\texttt{bitcoin} & various & 1D \\
\texttt{bitcoin\_\allowbreak{}without\_\allowbreak{}missing\_\allowbreak{}values} & various & 1D \\
\texttt{covid\_\allowbreak{}mobility} & transport & 1D \\
\texttt{covid\_\allowbreak{}mobility\_\allowbreak{}without\_\allowbreak{}missing\_\allowbreak{}values} & transport & 1D \\
\texttt{sunspot} & weather & 1D \\
\texttt{sunspot\_\allowbreak{}without\_\allowbreak{}missing\_\allowbreak{}values} & weather & 1D \\
\texttt{temperature\_\allowbreak{}rain} & weather & 1D \\
\texttt{us\_\allowbreak{}births} & various & 1D \\
\texttt{electricity\_\allowbreak{}hourly} & energy & 1H \\
\texttt{kdd\_\allowbreak{}cup\_\allowbreak{}2018} & weather & 1H \\
\texttt{kdd\_\allowbreak{}cup\_\allowbreak{}2018\_\allowbreak{}without\_\allowbreak{}missing\_\allowbreak{}values} & weather & 1H \\
\texttt{pedestrian\_\allowbreak{}counts} & transport & 1H \\
\texttt{rideshare} & transport & 1H \\
\texttt{aus\_\allowbreak{}wind\_\allowbreak{}1min} & energy & 1min \\
\texttt{london\_\allowbreak{}smart\_\allowbreak{}meters} & energy & 30min \\
\texttt{solar\_\allowbreak{}10\_\allowbreak{}minutes} & energy & 10min \\
\texttt{solar\_\allowbreak{}4\_\allowbreak{}seconds} & energy & 4s \\
\texttt{wind\_\allowbreak{}4\_\allowbreak{}seconds} & weather & 4s \\
\midrule
\dsgrouphead{UCI Machine Learning Repository \citep{kelly2023uci}}
\texttt{online\_\allowbreak{}retail\_\allowbreak{}I} & retail & 1D \\
\texttt{online\_\allowbreak{}retail\_\allowbreak{}II} & retail & 1D \\
\midrule
\dsgrouphead{Kaggle}
\texttt{heart\_\allowbreak{}rate} \citep{goldberger1991heartrate} & various & 0.\allowbreak{}5s \\
\texttt{bdg2} \citep{miller2020bdg2} & energy & 1H \\
\midrule
\dsgrouphead{Other public repositories (Zenodo, GitHub, Harvard Dataverse, Dryad)}
\texttt{smd} \citep{su2019omnianomaly} & various & 1min \\
\texttt{camels} \citep{newman2015camels,addor2017camels} & weather & 1D \\
\texttt{tep} \citep{rieth2017tep} & various & 3min \\
\texttt{french\_\allowbreak{}piezo} \citep{mbouopda2023groundwater} & weather & 1D \\
\texttt{hill\_\allowbreak{}of\_\allowbreak{}towie} \citep{clerc2026towie} & energy & 10min \\
\texttt{greek\_\allowbreak{}wind\_\allowbreak{}farm} \citep{ntafalias2024greekwind} & energy & 10min \\
\texttt{smarteole} \citep{duc2022smarteole} & energy & 1min \\
\texttt{mesa\_\allowbreak{}del\_\allowbreak{}sol} \citep{bashir2023mesadelsol} & energy & 10s \\
\end{longtable}}

\clearpage

\section{Implementation Details}
\label{app:scaffolds}

This appendix gives further details on the implementation of Auto-Chroma: the harness that runs the loop of Section~\ref{sec:loop}, the report scaffolds that the harness fills before each agent call, and excerpts of the agent instructions and of the reports they produce.

\paragraph{Harness.}
The objective in Eq.~\ref{eq:objective} is a search over dataset partitions, and every object the search manipulates is a file: a specialist is a configuration file, a portfolio is a directory of such files, and the database of Section~\ref{sec:memory} is a directory of reports and result tables. Consequently, an agent needs no capability beyond reading, writing, and creating files on persistent storage. We therefore build on OpenCode\footnote{\url{https://opencode.ai}}, an open-source agent harness that already provides file tools, per-path permissions, and isolated multi-agent sessions, and we add only a thin layer on top of it, which is the orchestrator of Section~\ref{sec:method}. The orchestrator is a small deterministic Python script that drives the three phases of each round: it prepares the scaffold of a report, starts a fresh OpenCode session with the corresponding instruction, and, once the session returns, checks the output before the next phase may start. For the analyst, the check verifies that every required section of the report is filled. For the strategist, it verifies that exactly one portfolio was written, that its size respects $K_{\max}$, that every dataset name exists in $\corpus$ and does not appear in the benchmark, that the training command is well formed, and that the hyperparameters in the command match those stated in the report. A failed check re-prompts the same session with the specific violation, up to a fixed number of attempts, after which the round is aborted. Write access is scoped per phase: the analyst may edit only its own report, and the strategist only its own report and the configuration of its new portfolio. When a phase succeeds, the orchestrator sets these files to read-only, so that past entries of the database can be read but never modified, as stated in Section~\ref{sec:memory}; the specialist checkpoints, the evaluation caches, the raw data, and the source code are inaccessible to both agents throughout.

\paragraph{Report scaffolds.}
In addition to validation, the orchestrator pre-fills the report of each agent with every quantity that can be computed from the database. Specifically, before the analyst call, it assembles the leaderboard, the per-task differences of the latest portfolio against the strongest competing portfolio on both metrics, the worst and best tasks with the competing portfolios and ensemble weights on those tasks, and a summary of every specialist of the latest portfolio; before the strategist call, it assembles the leaderboard. The scaffold thus fixes a uniform report structure across rounds and runs, and it separates the two sources of content: the orchestrator supplies every number, and the LLM supplies only the words, namely the annotations of the pre-filled tables, the diagnosis, the hypotheses, and the design rationale. Consequently, every number in a report is computed by the evaluation code rather than transcribed by the LLM, and the agent devotes its context to reasoning over the evidence and to writing the report. Table~\ref{tab:scaffolds} lists the sections of the two reports and who fills each one.

\begin{table}[!htb]
\small
\setlength{\tabcolsep}{8pt}
\renewcommand{\arraystretch}{1.25}
\caption{Sections of the analyst and strategist reports and who fills each one. The leaderboard and the task diff cover both metrics; the LLM adds a \texttt{notes} column to every pre-filled table of a numbered section. A dash marks no contribution.}
\label{tab:scaffolds}
\begin{center}
\begin{tabular}{@{}>{\raggedright\arraybackslash}p{0.20\linewidth} >{\raggedright\arraybackslash}p{0.33\linewidth} >{\raggedright\arraybackslash}p{0.37\linewidth}@{}}
\toprule
\textbf{Section} & \textbf{Pre-filled by the orchestrator} & \textbf{Written by the LLM} \\
\midrule
\addlinespace[3pt]
\multicolumn{3}{@{}c@{}}{\textbf{Analyst report}} \\
\addlinespace[2pt]
\cmidrule{1-3}
\addlinespace[2pt]
1. Leaderboard & top-10 portfolios: win rate, skill score & notes \\
2. Task diff & per-task deltas vs.\ the strongest competing portfolio, split by sign & notes \\
3. Worst tasks & best 5 portfolios on each of the 5 largest regressions & notes \\
4. Best tasks & routing row $\boldsymbol{w}^{\tau}$ and average $\wbar_k$ on the 5 largest improvements & which member carries the gain \\
Specialist summary & hash, $\corpus_k$, $s_k$, $\eta_k$ per member & --- \\
5. Training diagnostics & --- & final loss and convergence of each specialist \\
6. Pattern analysis & --- & win/loss patterns by task frequency, domain, and partitioning \\
7. Opportunity map & --- & which portfolios solve each regression; which member carries each gain \\
8. Hypothesis validation & --- & each strategist claim: confirmed, partial, or refuted \\
Conclusion & --- & strengths, weaknesses, key specialists, hypothesis outcomes \\
\midrule
\addlinespace[3pt]
\multicolumn{3}{@{}c@{}}{\textbf{Strategist report}} \\
\addlinespace[2pt]
\cmidrule{1-3}
\addlinespace[2pt]
Leaderboard & top-10 portfolios: win rate, skill score & notes \\
1. Lessons & --- & one bullet per analyst report read \\
2. Design rationale & --- & one design change with cited evidence; target tasks; specialist outline \\
3. Specialist definitions & specialist hashes & $\corpus_k$, $s_k$, $\eta_k$ with reasons; training command \\
4. Predicted outcome & --- & per-task gains tied to specialists \\
\bottomrule
\end{tabular}
\end{center}
\end{table}

\paragraph{Excerpts.}
Boxes~\ref{box:analyst-instr} to~\ref{box:strategist-report} give excerpts of the two instruction files and of the two reports of round 3 of the Chroma-4M run on \texttt{CB-II}, each report placed after the instruction that produced it. The text is verbatim, with omissions marked $[\ldots]$. The complete instructions are included in the code release.

\clearpage
\begin{scaffoldbox}[label={box:analyst-instr}, prompt=analystcol]{Analyst instruction ($\pi_{\mathrm{A}}$)\boxtag{instruction}}
You are a diagnostic analyst for a time series forecasting portfolio optimization project.

Your job is to examine evaluation results and produce a factual diagnosis: what happened, why, and where the opportunities are. You do NOT create portfolios, run training, or prescribe what to build next -- you only diagnose.

\elision
\textbf{Your primary reference point is the reference portfolio (A)} -- the best-scoring portfolio excluding the one being analyzed \elin{}

\boxheading{Mandatory procedure}
\elision
\boxsubheading{Step 1: Annotate the pre-filled tables}
\elin{} fill in the \boxtt{notes} column for every row in the \textbf{Leaderboard}, \textbf{Task Diff}, \textbf{Worst Tasks}, and \textbf{Best Tasks -- Specialist Importance} sections \elin{}

\boxsubheading{Step 2: Inspect training logs $\rightarrow$ write Section 5}
\elin{} \textbf{Immediately edit Section 5 (Training Diagnostics)} in the report with per-specialist loss curve observations. For each specialist, record \elin{}

\begin{itemize}[nosep,leftmargin=1.2em]
\item the final loss value;
\item the loss trajectory at the end of training: \emph{plateaued}, \emph{still decreasing}, \emph{unstable}, or \emph{spiked / NaN};
\item a rough \textbf{headroom estimate} -- the relative loss drop over the last \textasciitilde{}10 \% of training \elin{}
\end{itemize}
\boxsubheading{Step 3: Synthesize fleet-wide patterns $\rightarrow$ write Section 6}
\elin{} \textbf{Scope discipline for this section: fleet-wide regularities only -- what the leaderboard as a whole says about how to win.} \elin{}

\textbf{Frequency-based patterns:} Which dataset frequencies correlate with wins or losses \emph{across the fleet}? Cite portfolios and frequency groups from the Leaderboard and Worst Tasks tables.

\textbf{Domain-based patterns:} Which domains show consistent wins or losses? Cross-reference with specialist training data via the Specialist Summary. Again, aggregate across tasks -- do not list each task individually.

\textbf{Grouping approach comparison:} How do the grouping strategies visible on the Leaderboard (e.g. frequency-grouped, domain-grouped, mixed, baseline) compare? Which strategy is currently winning overall, and on what kinds of tasks does each strategy tend to do better or worse? \elin{}

\boxsubheading{Step 4: Map per-task opportunities and strengths $\rightarrow$ write Section 7}
\elin{} Scope discipline: this is the analyst's \emph{map of possibilities}, not a plan. Every bullet is an observation, not a recommendation. Do not write "should", "try", "add a specialist with \ldots{}", or rank candidate designs -- only lay out opportunities and constraints that are visible in the data already in this report. The strategist decides what to do about them. \elin{}

\boxsubheading{Step 5: Validate strategist hypotheses $\rightarrow$ write Section 8}
\elin{} you \textbf{must} read that file. Focus on two sections:

\begin{itemize}[nosep,leftmargin=1.2em]
\item \textbf{Section 2 (Design Rationale)} -- the hypotheses motivating the design.
\item \textbf{Section 4 (Predicted Outcome)} -- the per-task / per-specialist predictions made before training.
\end{itemize}
Compare each claim against the actual results you have already written. \elin{} Then write \textbf{Hypothesis Validation} with the following sub-sections:

\begin{itemize}[nosep,leftmargin=1.2em]
\item \textbf{Per-specialist outcomes.} \elin{}
\item \textbf{Design Rationale and Predicted Outcome.} \elin{}
\end{itemize}
\boxsubheading{Step 6: Synthesize $\rightarrow$ write Conclusion}
Write the \textbf{Conclusion} section at the very end of the report. This section is the single most-consumed piece of the analyst's output -- future iterations may see \emph{only} this section (rather than the full report) when reviewing past experiments. Write it with that in mind. \elin{}

\boxheading{Constraints}
\begin{itemize}[nosep,leftmargin=1.2em]
\item \elin{} \textbf{Never speculate about data you haven't read. Every factual claim must point to a specific source you actually read} -- a file path, table, or row reference. \elin{}
\end{itemize}

\end{scaffoldbox}

\clearpage
\begin{scaffoldbox}[label={box:analyst-report}, report=analystcol]{Analyst report excerpt\boxtag{report}}
\boxheading{1. Leaderboard Summary}
\boxsubheading{MASE}
{\setlength{\tabcolsep}{3pt}
\begin{tabularx}{\linewidth}{@{}l l l >{\raggedright\arraybackslash}X@{}}
\toprule
\boxtt{model\_name} & \boxtt{win\_rate} & \boxtt{skill\_score} & notes \\
\midrule
\boxtt{chroma\_4m/exp\_003} & 0.750 & 0.027 & current best on MASE -- new leader (+0.001 vs \boxtt{exp\_002}) \\
\boxtt{chroma\_4m/exp\_002} & 0.685 & 0.026 & close second, +0.001 behind leader \\
\bottomrule
\end{tabularx}}
\vspace{1pt}

\elision
\boxheading{2. Task Diff}
\elision
\boxsubheading{Regressions}
{\setlength{\tabcolsep}{3pt}
\begin{tabularx}{\linewidth}{@{}l l l >{\raggedright\arraybackslash}X@{}}
\toprule
\boxtt{task\_name} & \boxtt{MASE\_delta} & \boxtt{WQL\_delta} & notes \\
\midrule
ercot & 0.028 & 0.002 & biggest regression -- hourly task; same hourly specialist as \boxtt{exp\_001}, ensemble shift \\
\boxtt{monash\_cif\_2016} & 0.015 & 0.011 & monthly task; also WQL regressed; monthly specialist weight may have shifted \\
\bottomrule
\end{tabularx}}
\vspace{1pt}

\elision
\boxheading{4. Best Tasks -- Specialist Importance}
\elision
{\setlength{\tabcolsep}{3pt}
\begin{tabularx}{\linewidth}{@{}l l l l l l >{\raggedright\arraybackslash}X@{}}
\toprule
task & generalist & \boxtt{d9540512} & \boxtt{0f24241b} & \boxtt{31050a4d} & \elin{} & notes \\
\midrule
\multicolumn{7}{@{}l@{}}{[\ldots]} \\
\boxtt{exchange\_rate} & 0.000 & 0.660 & 0.010 & 0.330 & \elin{} & \boxtt{d9540512} (weather) 0.660 + \boxtt{31050a4d} (web) 0.330 -- matches predicted split exactly \\
\boxtt{monash\_m1\_yearly} & 0.000 & 0.000 & 1.000 & 0.000 & \elin{} & \boxtt{0f24241b} (various) carries solo at 1.000 \\
average & 0.139 & 0.051 & 0.163 & 0.026 & \elin{} & highest avg: \boxtt{625322f7} (monthly) 0.247, \boxtt{0e53cf87} (energy) 0.178, \boxtt{0f24241b} (various) 0.163 \\
\bottomrule
\end{tabularx}}
\vspace{1pt}

\elision
\boxheading{Conclusion}
\begin{itemize}[nosep,leftmargin=1.2em]
\item \textbf{Strengths:} \boxtt{exp\_003} achieves the highest MASE skill in the fleet (0.027, +0.001 over \boxtt{exp\_002}, +0.011 over \boxtt{exp\_001}, \S{}1 Leaderboard). The largest improvements over \boxtt{exp\_001} are on yearly tasks: \boxtt{monash\_m1\_yearly} ($-$0.414 MASE), \boxtt{exchange\_rate} ($-$0.396), and \boxtt{monash\_m3\_yearly} ($-$0.103) -- driven by the various (\boxtt{0f24241b}) and weather+web (\boxtt{d9540512}+\boxtt{31050a4d}) specialists (\S{}2 Improvements, \S{}7.2). MASE win rate reaches 0.750, also the fleet's highest.
\item \textbf{Weaknesses:} WQL skill (0.015) partially recovers from \boxtt{exp\_002}'s 0.011 but remains 0.013 below \boxtt{exp\_001}'s 0.028, failing the strategist's primary target (\S{}1). The 1500-step monthly specialist change recovered only 0.004 of the 0.017 WQL gap. 6 tasks regressed from \boxtt{exp\_001} (\S{}2 Regressions), with ercot ($-$0.028) and \boxtt{monash\_cif\_2016} ($-$0.015) the largest -- same specialists as \boxtt{exp\_001} but ensemble composition shifted. The various specialist (\boxtt{0f24241b}) shows catastrophic training instability (318.95 spike, \S{}5) vs the stable version in \boxtt{exp\_002} -- the data refinement may have backfired.
\item \textbf{Key specialists:}
\begin{itemize}[nosep,leftmargin=1.2em]
\item \boxtt{0f24241b} (\boxtt{06\_various.yaml}) -- strong on \boxtt{monash\_m1\_yearly} (1.000), \boxtt{monash\_m3\_yearly} (0.762), \boxtt{m4\_yearly} (0.519), \boxtt{monash\_m1\_quarterly} (0.500); training: 1000 steps @ 0.001; loss catastrophically unstable -- spike to 318.95 at step 925, final 28.83.
\item \boxtt{625322f7} (\boxtt{05\_monthly.yaml}) -- strong on \boxtt{monash\_tourism\_monthly} (0.953), \boxtt{monash\_tourism\_quarterly} (0.826), \boxtt{monash\_m1\_monthly} (0.950); training: 1500 steps @ 0.001 on \boxtt{m4\_monthly}; loss noisy plateaued at 35.31 no headroom.
\item \boxtt{0e53cf87} (\boxtt{07\_energy\_crossfreq.yaml}) -- strong on \boxtt{monash\_australian\_electricity} (0.989), \boxtt{ETTm} (0.616), \boxtt{monash\_cif\_2016} (0.529); training: 1500 steps @ 0.0005; loss unstable -- spike to 120.29 at step 1450, final 24.35.
\item \boxtt{d9540512} (\boxtt{09\_weather.yaml}) + \boxtt{31050a4d} (\boxtt{10\_web.yaml}) -- strong on \boxtt{exchange\_rate} (0.660 + 0.330); training: both 1000 steps @ 0.001; both fully plateaued (25.63 and 27.85).
\end{itemize}
\item \textbf{Hypothesis outcomes:} confirmed: daily, weekly, retail, weather, web specialists preserved performance, various specialist met task-level predictions for yearly tasks, MASE skill within predicted range; partially confirmed: hourly specialist mixed (ETTh improved, ercot regressed), energy specialist lost some yearly proxy role, various specialist refinement may have caused training instability; refuted: WQL skill below predicted range (0.015 vs 0.020--0.032), 1500-step monthly failed to recover predicted \boxtt{tourism\_yearly} gain ($-$0.004 actual vs $-$0.05 to $-$0.10 predicted), monthly specialist weight diluted (0.247 vs \boxtt{exp\_001}'s 0.310), \boxtt{tourism\_quarterly} lost \boxtt{exp\_002}'s gain, ercot \boxtt{cif\_2016} \boxtt{m3\_monthly} hospital regressed instead of improving, "low risk of regression" assumption refuted for third consecutive portfolio.
\end{itemize}

\end{scaffoldbox}

\clearpage
\begin{scaffoldbox}[label={box:strategist-instr}, prompt=strategistcol]{Strategist instruction ($\pi_{\mathrm{S}}$)\boxtag{instruction}}
You are a portfolio designer for a time series forecasting portfolio optimization project.

\boxheading{Objective}
Design a portfolio that \textbf{improves either skill score by more than 0.001} over the current leader (highest sum of the two skill scores \elin{}). Either axis is a valid win. Gains below 0.001 on \textbf{both} axes are evaluation noise (\boxtt{no\_gain}). Design ambitiously: broad coverage across all benchmark tasks, not narrow wins. \elin{}

\boxheading{Your role}
Translate the analyst's diagnostic findings into a concrete portfolio design: dataset groupings, YAML files, and hyperparameters. You own all design decisions. \elin{}

\boxheading{Mandatory procedure}
\elin{} \textbf{CRITICAL: Think before you build.} Steps 1--4 are the \emph{design phase} -- you must complete them (read all data, review experiments, write Sections 1 and 2 of the report) \textbf{before} creating any YAML files or portfolio artifacts. \elin{}

\boxsubheading{Step 1: Read foundational state}
\elision
\boxsubheading{Step 2: Review past experiments + form design hypothesis}
\begin{itemize}[nosep,leftmargin=1.2em]
\item \elin{} Read the analyst reports for the strongest portfolios you noted in step 1. \elin{}
\end{itemize}
\boxsubheading{Step 3: Annotate leaderboard + write Section 1 (Lessons)}
\begin{itemize}[nosep,leftmargin=1.2em]
\item \elin{} \textbf{Write Section 1 (Lessons from Past Experiments).} Write \textbf{one bullet per analyst report you read} in Step 2 -- not a curated subset. \elin{} Each bullet must contain: portfolio name (backticked), what it tried (one phrase), the outcome (\boxtt{improved} / \boxtt{no\_gain} / failed status \elin{}), and the design takeaway you are carrying into this iteration. \elin{}
\end{itemize}
\boxsubheading{Step 4: Write Section 2 (Design Rationale) -- the portfolio blueprint}
\elin{} \textbf{Primary axis decision.} Before writing, choose \textbf{one} primary axis for this iteration. This is the single most impactful lever given the current state of evidence. \elin{}

\begin{itemize}[nosep,leftmargin=1.2em]
\item \textbf{First line} immediately after \boxtt{\#\# 2. Design Rationale} MUST be a single-sentence summary prefixed with \boxtt{Rationale:} \elin{}. This line is parsed automatically \elin{}
\end{itemize}
\boxsubheading{Step 5: Create portfolio, validate}
Implement the blueprint you wrote in Section 2.

\elision
\begin{itemize}[nosep,leftmargin=1.2em]
\item Ensure the portfolio has \textbf{no more than 10 YAML files} (10 specialists). \elin{}
\item Choose \boxtt{--max-steps} and \boxtt{--learning-rate} for each specialist. \elin{} Consider: smaller datasets may need fewer steps to avoid overfitting, while larger or more complex datasets may benefit from more steps. \elin{}
\end{itemize}
\boxsubheading{Step 6: Write Section 3 (Specialist Definitions)}
A specialist is uniquely defined by the triple (datasets, \boxtt{learning\_rate}, \boxtt{max\_steps}). \elin{}

\boxsubheading{Step 7: Write Section 4 (Predicted Outcome)}
Which specific tasks should improve and by roughly how much. Tie each prediction to a specialist from Section 3 \elin{}. Both evaluation metrics are valid win axes. \elin{}

\boxheading{Constraints}
\begin{itemize}[nosep,leftmargin=1.2em]
\item \elin{} \textbf{Maximum 10 specialists per portfolio.} Each portfolio may contain at most 10 YAML files (i.e. 10 specialists). \elin{}
\item \textbf{Never modify existing portfolios.} Only create and edit the new portfolio you are proposing. \elin{}
\end{itemize}
\boxheading{Design moves}
Pick \textbf{one} primary move per iteration. \elin{}

\boxsubheading{Group composition}
Restructure which datasets are grouped together into specialists. Cherry-pick strong specialists from \emph{any} past portfolio (not just the leader) and combine them with new groupings targeting weak tasks. \elin{}

\boxsubheading{Per-specialist hyperparameter sweep}
Vary \boxtt{max\_steps} \boxtt{and/or} \boxtt{learning\_rate} on specialists from a chosen base portfolio (any \boxtt{improved} portfolio, not necessarily the leader). \elin{}

\boxsubheading{Specialist refinement}
Take a load-bearing specialist \elin{} and either (a) extend its training, (b) narrow its dataset mix to drop the noisiest contributors, or (c) split it into two more focused specialists. \elin{}

\boxsubheading{Creative grouping seeds}
Unconventional groupings that break away from the patterns established by prior experiments. \elin{}

\end{scaffoldbox}

\clearpage
\begin{scaffoldbox}[label={box:strategist-report}, report=strategistcol]{Strategist report excerpt\boxtag{report}}
\boxheading{1. Lessons from Past Experiments}
\begin{itemize}[nosep,leftmargin=1.2em]
\item \textbf{\boxtt{base\_freqs}} (baseline): Frequency-grouped specialists (daily, hourly, subhourly, weekly, monthly) beat domain grouping by +0.041 MASE / +0.040 WQL (\S{}1). \textbf{Takeaway:} Frequency alignment is the dominant axis; carry forward all frequency specialists unchanged.
\item \textbf{\boxtt{base\_domains}} (\boxtt{no\_gain}): Domain grouping lost broadly ($-$0.041 MASE, $-$0.040 WQL) but won selectively on \boxtt{exchange\_rate} (weather+web combo at 1.0 weight, \S{}4) and \boxtt{m1\_yearly} (various specialist at 1.0 weight, \S{}4). \textbf{Takeaway:} These two specialist designs (weather+web, various) are proven winners for specific tasks -- borrow them.
\item \textbf{\boxtt{exp\_001}} (improved, sum=0.044, leader): Added energy cross-freq (+0.028 WQL, strongest single-task gain on \boxtt{australian\_electricity} $-$0.251), multi-freq (failed -- 0.000 weight on most tasks due to training spike to 96.6, \S{}5), monthly at 1500 steps (carried \boxtt{tourism\_yearly} at 0.830 weight, \S{}4). Regressed on \boxtt{exchange\_rate} (+0.271), \boxtt{tourism\_quarterly} (+0.214), \boxtt{tourism\_monthly} (+0.071), \boxtt{m1\_yearly} (+0.070). \textbf{Takeaway:} Energy cross-freq and 1500-step monthly are key to WQL; multi-freq design is stable only at 1000 steps (\boxtt{5bb7d3c3} config). \elin{}
\end{itemize}
\boxheading{2. Design Rationale}
Rationale: Combine \boxtt{exp\_001}'s 1500-step monthly (key WQL driver for \boxtt{tourism\_yearly}) with \boxtt{exp\_002}'s various+weather+web fixes (key MASE drivers) -- the single change is restoring the 1500-step monthly to recover WQL while preserving all \boxtt{exp\_002} MASE gains.

\textbf{Primary axis and evidence:} Specialist design -- specifically, restoring the 1500-step monthly specialist (\boxtt{625322f7}) that was the main WQL carrier in \boxtt{exp\_001}. Evidence: (a) \boxtt{exp\_002} \S{}2 Regressions shows \boxtt{monash\_tourism\_yearly} regressed +0.155 MASE after reversion to 1000 steps; (b) \boxtt{exp\_001} \S{}4 shows monthly specialist carried \boxtt{tourism\_yearly} at 0.830 weight and \boxtt{tourism\_quarterly} at 0.228; (c) \boxtt{exp\_002} \S{}7.1 confirms "the winning portfolios (\boxtt{exp\_001}) share the trait of higher-step monthly specialist (1500) + energy cross-freq combination." All other specialists from \boxtt{exp\_002} are proven winners -- daily, hourly, subhourly, weekly, various, energy, retail, weather, web -- and are carried forward unchanged. This is a targeted recovery of the single design variable that caused \boxtt{exp\_002}'s WQL regression, not an incremental tweak. \elin{}

\boxheading{3. Specialist Definitions}
\elision
\boxsubheading{\boxtt{05\_monthly.yaml} (\boxtt{625322f7})}
\begin{itemize}[nosep,leftmargin=1.2em]
\item \textbf{Datasets:} \boxtt{m4\_monthly}
\item \textbf{\boxtt{max\_steps}:} 1500 -- \textbf{KEY CHANGE from \boxtt{exp\_002} (1000 steps).} Restored to \boxtt{exp\_001}'s config per analyst finding: 1500-step monthly (\boxtt{625322f7}) carried \boxtt{tourism\_yearly} at 0.830 weight (\boxtt{exp\_001} \S{}4) vs 1000-step version (\boxtt{8d98d6ae}) which lost $-$0.155 MASE on the same task (\boxtt{exp\_002} \S{}2 Regressions).
\item \textbf{\boxtt{learning\_rate}:} 0.001 -- \boxtt{exp\_001}'s proven config
\item \textbf{Rationale:} The single highest-impact portfolio-wide specialist (avg weight 0.310 in \boxtt{exp\_001} \S{}4, 0.284 in \boxtt{exp\_002} \S{}4). The 1500-step version is critical for \boxtt{tourism\_yearly}, \boxtt{m4\_yearly}, and as quarterly proxy. This is the targeted fix to recover \boxtt{exp\_002}'s WQL regression.
\end{itemize}
\elision
\begin{lstlisting}[style=cmdstyle]
chroma train-portfolio config/portfolios/exp_003 --model-id pretrained_generalists/chroma_4m/checkpoint-final --max-steps 1000 --max-steps 1000 --max-steps 1500 --max-steps 1000 --max-steps 1500 --max-steps 1000 --max-steps 1500 --max-steps 1000 --max-steps 1000 --max-steps 1000 --learning-rate 0.001 --learning-rate 0.001 --learning-rate 0.0005 --learning-rate 0.001 --learning-rate 0.001 --learning-rate 0.001 --learning-rate 0.0005 --learning-rate 0.001 --learning-rate 0.001 --learning-rate 0.001
\end{lstlisting}
\boxheading{4. Predicted Outcome}
\elin{} \textbf{Predicted WQL skill: 0.020--0.032} (recovery of the $-$0.017 WQL loss from \boxtt{exp\_002}, potentially matching \boxtt{exp\_001}'s 0.028). The 1500-step monthly specialist is the proven carrier of \boxtt{tourism\_yearly} at 0.830 weight per \boxtt{exp\_001} \S{}4 -- restoring it should recover the +0.155 MASE regression on this task and improve WQL distributional forecasts.

\elision
{\setlength{\tabcolsep}{3pt}
\begin{tabularx}{\linewidth}{@{}>{\raggedright\arraybackslash}X >{\raggedright\arraybackslash}p{0.15\linewidth} >{\raggedright\arraybackslash}p{0.15\linewidth} >{\raggedright\arraybackslash}X@{}}
\toprule
Task & Current \boxtt{exp\_002} \boxtt{MASE\_delta} vs \boxtt{exp\_001} & Predicted \boxtt{exp\_003} \boxtt{MASE\_delta} & Rationale \\
\midrule
\boxtt{monash\_tourism\_yearly} & +0.155 & \textbf{$-$0.05 to $-$0.10} & 1500-step monthly (\boxtt{625322f7}) carried at 0.830 weight in \boxtt{exp\_001} \S{}4; restoring it directly recovers this task's carry \\
\multicolumn{4}{@{}l@{}}{[\ldots]} \\
\boxtt{monash\_cif\_2016} & +0.016 & \textbf{$-$0.01 to $-$0.02} & Same dynamic -- 1500-step monthly had 0.228 weight on this task in \boxtt{exp\_001} \S{}4 \\
\bottomrule
\end{tabularx}}
\vspace{1pt}

\end{scaffoldbox}

\end{document}